%% file: main.tex
\documentclass[letterpaper,journal]{IEEEtran}
\usepackage{amsmath,amsfonts}
\usepackage{algorithmic}
\usepackage{algorithm}
\usepackage{float}
\usepackage{array}
\usepackage{booktabs}
\usepackage{tabularx}
\usepackage[caption=false,font=normalsize,labelfont=sf,textfont=sf]{subfig}
\usepackage{textcomp}
\usepackage{stfloats}
\usepackage{placeins}
\usepackage{capt-of}
\usepackage{url}
\usepackage{verbatim}
\usepackage{graphicx}
\usepackage{cite}

\ExplSyntaxOn
\NewDocumentCommand{\formatbibauthor}{m}
  {
    \group_begin:
    \tl_set:Nn \l_tmpa_tl {#1}
    \regex_replace_once:nnN
      { \A ([A-Z]\.) - ([A-Z]\.) }
      { \1\c{nobreakspace}\2 }
      \l_tmpa_tl
    \tl_use:N \l_tmpa_tl
    \group_end:
  }
\ExplSyntaxOff
\begin{document}
\bstctlcite{revision-bibliography-names}

\title{Hyperspectral Image Restoration with Co-Regularization of Frequency-Specialized Diffusion and Adaptive Graph Group Sparsity}

\author{Yifan Cai,
	Ting Hu \(^*\), \IEEEmembership{Member,~IEEE}, Zhe Li, \IEEEmembership{Member,~IEEE},
	Jinchao Feng,~\IEEEmembership{Senior~Member,~IEEE},

	Xiaobin Zhao,~\IEEEmembership{Member,~IEEE},
	Nanrun Zhou,
	and Ran Tao,~\IEEEmembership{Fellow,~IEEE}
	\thanks{Yifan Cai, Ting Hu, Zhe Li, and Jinchao Feng are with Beijing Key Laboratory of Computational Intelligence and Intelligent System, School of Information Science and Technology, Beijing University of Technology, Beijing, 100124, China (corresponding author: Ting Hu; email: hut455@bjut.edu.cn).}
	\thanks{Xiaobin Zhao is with the University of Science and Technology Beijing, Beijing 100083, China (e-mail: xiaobinzhao@ustb.edu.cn).}
	\thanks{Nanrun Zhou is with the School of Electronic and Electrical Engineering,
	Shanghai University of Engineering Science, Shanghai 201620, China
	(e-mail: nrzhou@sues.edu.cn).}
	\thanks{Ran Tao is with the School of Information and Electronics and the National
	Key Laboratory of Science and Technology on Space-Born Intelligent
	Information Processing, Beijing Institute of Technology, Beijing 100081,
	China, and also with Beijing Institute of Technology, Zhuhai, Guangdong
	519088, China (e-mail: rantao@bit.edu.cn).}
	\thanks{The work was supported by the National Natural Science Foundation of China (No. 62301012).}}

\makeatletter
\def\ps@IEEEtitlepagestyle{%
  \def\@oddhead{\hfil\smash{\parbox[b]{\textwidth}{\centering\footnotesize
    This work has been submitted to the IEEE for possible publication. Copyright may be transferred without notice,\\
    after which this version may no longer be accessible.}}\hfil}%
  \let\@evenhead\@oddhead\let\@oddfoot\@empty\let\@evenfoot\@empty}
\makeatother
\markboth{}{}
\maketitle

\begin{abstract}
	Combining handcrafted priors with diffusion models has shown promise for restoring hyperspectral images (HSIs) corrupted by mixed noises, such as Gaussian, stripe, and impulse noise. However, image loss and noise residue remain a challenge. For better noise removal and image preservation, a frequency-specialized diffusion and adaptive graph group sparsity co-regularized HSI restoration method (FSD-AG\textsuperscript{2}S) is proposed under subspace decomposition. Specifically, an efficient frequency-specialized diffusion strategy is proposed by performing frequency-specialized diffusion on all wavelet components of the coefficient tensor of an HSI. In addition, an adaptive graph group sparsity regularizer is designed to characterize spectral continuity inherent in the corresponding subspace matrix, where the $\ell_{2, log}$ penalty is imposed, for the first time, on a skillfully constructed adaptive graph. Once the parallel diffusion model, as a plug-and-play prior, is integrated into the adaptive group sparsity-regularized denoising model, our FSD-AG\textsuperscript{2}S is established. Inspired by the alternating direction method of multipliers (ADMM) framework, a fast algorithm guided by the parallel pre-diffused prior is schemed to optimize the proposed FSD-AG\textsuperscript{2}S. Extensive experiments on simulated and real-world datasets show that FSD-AG\textsuperscript{2}S achieves superior image restoration and noise removal to state-of-the-art methods.
\end{abstract}

\begin{IEEEkeywords}
Hyperspectral image, mixed noise removal, frequency-specialized diffusion, graph regularization.
\end{IEEEkeywords}

\section{Introduction}

\begin{figure*}[t]
    \centering
    \includegraphics[width=0.95\textwidth]{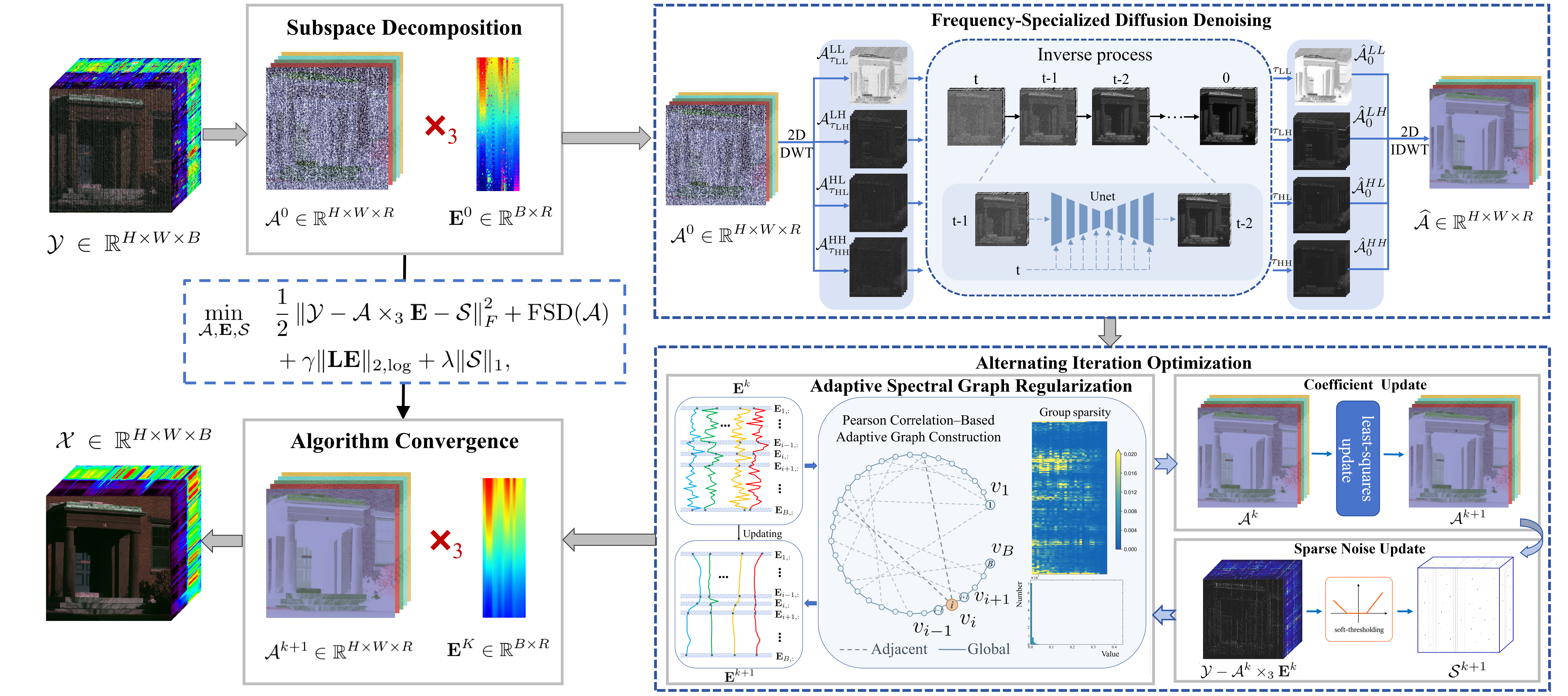}
    \caption{Overall framework of the proposed FSD-AG\textsuperscript{2}S.}
    \label{fig:model}
\end{figure*}

\IEEEPARstart{H}{yperspectral} images (HSIs) provide rich spectral information for material characterization and various remote-sensing tasks, including land-cover classification~\cite{7034491}, target detection~\cite{6678247}, and spectral unmixing. However, HSIs are often degraded by mixed noise, such as Gaussian and sparse noise~\cite{11554255}, so that their subsequent analysis is severely degraded. Therefore, it is quite important to develop effective HSI denoising methods.

Existing HSI denoising methods can be broadly grouped into modeling-based, deep learning-based, and model-learning-based approaches~\cite{11345127}. Modeling-based methods mainly rely on handcrafted priors, including sparsity~\cite{article1}, low-rank structure~\cite{article2,7780556}, and spatial--spectral smoothness~\cite{11719471,zhang2012hyperspectral}. However, residual artifacts and over-smoothed results are often generated because complex priors of image and noise might be characterized insufficiently. Deep learning-based methods~\cite{8454887,Li_Fu_Zhang_2023,11658630} offer superior denoising due to their strong nonlinear representation, but unstable generalization and weak interpretability are still remain. By combining explicit models with learning methods, model-learning-based methods~\cite{7744574,LAI2022281,10896742} have been proposed to balance interpretability and representation capability. Recently, diffusion models~\cite{NEURIPS2022_95504595,10656884}, especially, diffusion under subspace decomposition, have shown considerable potential for denoising tasks. Inter-frequency difference has been revealed~\cite{8575273} between image and noise, but which has yet sufficiently explored in existing subspace-based diffusion denoising. In addition, the subspace matrix among previous subspace-based denoising methods, is usually fixed~\cite{9552462, 10658145} or coarsely processed by a simple smoothing strategy~\cite{9989343}. However, its restoration is of significance for bolstering the denoising performance.

In this paper, a frequency-specialized diffusion and adaptive graph group sparsity co-regularized restoration method (FSD-AG\textsuperscript{2}S) is proposed under subspace decomposition to remove mixed noises from HSIs. Due to the high spectral redundancy, an HSI can be decomposed as a subspace matrix and corresponding coefficient tensor. Considering the inter-frequency difference for both coefficients of image and noise, a frequency-specialized diffusion model is investigated through performing frequency-specialized diffusion denoising on all wavelet components of the coefficient tensor in parallel. Such frequency-specialized diffusion is achieved by training specialised diffusion model on corresponding wavelet component and then performing inverse diffusion with a specialised step, allowing denoising of flexible intensity for different-frequency components. Given the similar spectral continuity inherent in an HSI and its subspace, an adaptive graph group sparsity regularizer is schemed to denoise subspace. To preserve important spectrum with big value along with characterizing group sparse, $\ell_{2, log}$ penalty~\cite{9893196} is introduced to constrain a row-wise graph which is adaptively updated with the Pearson coefficients of subspace. By incorporating the frequency-specialized diffusion result that is used as a plug-and-play (PnP) generative prior, and the adaptive graph group sparsity into a noise sparsity regularized denoising model, the final FSD-AG\textsuperscript{2}S is established. Furthermore, an effective optimization algorithm is developed to solve the proposed FSD-AG\textsuperscript{2}S inspired by the alternating direction method of multipliers (ADMM).

The main contributions are summarized as follows:
\begin{itemize}
    \item A frequency-specialized diffusion model is proposed, in which a parallel frequency-specialized diffusion is performed on wavelet components of coefficient tensor of an HSI, with the aim of flexible frequency-specialised denoising.
    \item An adaptive graph group sparsity regularizer is proposed to denoise subspace matrix, where a Pearson-based adaptive graph is constructed when introducing the $\ell_{2, log}$ penalty, further improving image preservation.
    \item The frequency-specialized diffusion model and the adaptive graph group sparsity regularizer are incorporated into a unified subspace denoising model, which is an attempt to insert a generative model to a handcrafted prior-regularized denoising framework in a PnP way.
    \item An optimization algorithm inspired by ADMM is schemed to solve the proposed FSD-AG\textsuperscript{2}S; in addition, a series of experiments are executed to demonstrate not only improvements upon parallel frequency-specialized diffusion and adaptive graph group sparsity constraint but also superior denoising compared to state-of-the-art studies.
\end{itemize}

\section{Related Work}

\subsection{Modeling-Based Methods}
HSI denoising is an ill-posed inverse problem that has traditionally been addressed by imposing explicit priors. BM3D~\cite{4271520} and BM4D~\cite{6253256} exploit nonlocal self-similarity through spatial and spatio-spectral filtering, respectively. KBR~\cite{8000407} characterizes the intrinsic sparsity of an HSI tensor through a Kronecker-basis-representation measure, thereby capturing its multidimensional structure. Total-variation-based methods, including SSTV~\cite{6165657} and LRTDTV~\cite{8233403}, promote spatial-spectral smoothness. Some approaches combining multiple priors have been reported; for example, NG-Meet~\cite{8954159} exploits global spectral low-rank structure together with nonlocal spatial self-similarity. Although these methods can effectively suppress several types of noise, handcrafted priors could provide incomplete capture for complex texture and heterogeneous degradations.

\subsection{Deep Learning-Based Methods}
Supervised deep learning methods learn implicit features with clean/noisy image pairs for denoising. Early approaches, such as HSID-CNN~\cite{8454887} and HSI-DeNet~\cite{8435923}, use convolutional neural networks (CNNs) to extract local spatial-spectral features. Due to the limited receptive fields, CNNs are difficult to represent long-range dependencies across spectral bands~\cite{9046853, 10203433}. QRNN3D~\cite{9046853} combines 3D convolution with a quasi-recurrent neural network to model spatial-spectral correlations, whereas SERT~\cite{10203433} proposes a spectral-enhanced rectangular Transformer to capture nonlocal features to recover image details. Despite their outstanding capability of feature representation, the dependent image truth is hard to capture, and their black-box mappings is of weak interpretability. Diffusion models provide an alternative generative prior for image denoising~\cite{NEURIPS2022_95504595,NEURIPS2020_4c5bcfec}, but it is still a big challenge to achieve stable generalization to diverse real-world noise.

\subsection{Model-Learning-Based Methods}
Model-learning-based approaches integrate optimization models with deep models to retain physical interpretability while improving prior representation. FastHyMix~\cite{9552462} applies a trained CNN denoiser, in a PnP way~\cite{LAI2022281}, to coefficient tensors obtained by subspace decomposition of HSIs for efficient denoising, whereas Flex-DLD~\cite{10423584} combines a deep low-rank decomposition network with a sparsity-low-rank restoration model. Diffusion models, as a popular study, have been introduced into model-guided HSI restoration. DDS2M~\cite{10376560} performs self-supervised diffusion on low-dimensional representations of HSI, but requires image-specific training and repeated sampling. HIR-DIFF~\cite{10658145} employs a unified diffusion process to restore the low-dimension component of an image while proposing a speedup strategy of exponential noise schedule with slight performance sacrifice. Recently, diffusion models have been combined with wavelet transform for better image generation and enhancement, such as diffusion on concatenation of wavelet subbands~\cite{10204642} and wavelet refinements conditional diffusion~\cite{10655245}. Subsequently, WaveDM~\cite{10420512} executes a diffusion denoising for the low-frequency wavelet subband of a degraded RGB image under the condition of its high-frequency restoration with $\ell_1$ supervision loss. Both the denoising efficiency and performance have been improved through performing diffusion denoising under subspace~\cite{10658145} and even in the wavelet domain~\cite{10420512}. However, the inter-frequency difference between image and noise, which has been revealed with positive denoising modification~\cite{8575273}, have been insufficiently considered. In order to explore the inter-frequency difference along with further computation reduction, a frequency-specialized diffusion model is proposed by imposing frequency-division diffusions with frequency-specialised steps on all wavelet subbands of coefficient tensor of HSI in parallel.

In addition, although denoising under subspace achieves outstanding performance among model-learning-based methods, the noisy subspace is usually fixed~\cite{9552462, 10658145} or updated via simple variation smoothness~\cite{9989343}. Equipped with superior characterization for intrinsic geometry structure of high-dimension data, graph regularizers have been demonstrated with better smoothness than variation strategies. Generally, only vertexes of neighbor indices are assigned non-zero edge weights in a graph~\cite{9548671, 9834326, 10115319, 10298622}, but similarity among vertexes is difficult to be accurately explored. Therefore, PCC-GLR~\cite{liu2026pccglr} constructs the spectral graph via Pearson coefficient instead of index difference. Nevertheless, adjacent relationship among vertexes in above graphs is fixed during denoising, which is theoretically changed with the updation of image. Furthermore, it could suffer from the risk of over-smoothing to directly impose existing $\ell_1$~\cite{9548671, 9834326}/$\ell_2$~\cite{10115319, 10298622, liu2026pccglr} loss-based graph regularizers on the subspace matrix of an HSI because of their identical shrinkage for each subspace element. In order to better characterize the spectral continuity of subspace matrix, an adaptive graph group sparsity regularization is designed to denoise subspace matrix while preserving image information. Specifically, a row-wise graph is adaptively constructed with the updation of Pearson coefficients of subspace. Simultaneously, $\ell_{2, log}$~\cite{9893196} rather than common $\ell_1$/$\ell_2$ penalty is imposed on the adaptive graph. Through inserting the generative prior from our frequency-specialized diffusion model, in a PnP way, into the proposed adaptive graph group sparsity-regularized subspace denoising, a novel FSD-AG\textsuperscript{2}S is proposed for HSI restoration.

\section{Proposed Method}

Let $\mathcal{Y}, \mathcal{X}, \mathcal{S}, \mathcal{N} \in \mathbb{R}^{H \times W \times B}$ denote the observed HSI, clean HSI, sparse noise (including stripes, dead lines, dead pixels, and impulse noise), and Gaussian noise, respectively. The mixed-noise degradation is modeled as
\begin{equation}
    \mathcal{Y} = \mathcal{X} + \mathcal{S} + \mathcal{N}.
    \label{eq:degradation_model}
\end{equation}
Because adjacent spectral bands are strongly correlated, the clean HSI can be represented in a low-dimensional subspace as $\mathcal{X}=\mathcal{A}\times_3\mathbf{E}$, where $\mathcal{A}\in\mathbb{R}^{H\times W\times R}$ is the coefficient tensor, $\mathbf{E}\in\mathbb{R}^{B\times R}$ is the subspace matrix, $\times_3$ is the mode-3 product with $\mathcal{X}_{(3)}=\mathbf{E}\mathcal{A}_{(3)}$, the subscript $(3)$ expresses the mode-3 unfolding operation with $\mathcal{X}_{(3)}\in\mathbb{R}^{B\times HW}$, and $R\ll B$. Generally, $\mathcal{A}$ and $\mathbf{E}$ are initialized by the singular value decomposition (SVD). Specifically, $\mathbf{E} = \mathbf{U}(:, 1:R)$, $\mathcal{A} = \mathcal{Y}\times_{3}\mathbf{E}^{\top}$, where $\mathcal{Y}_{(3)} = \mathbf{U}\mathbf{\Sigma}\mathbf{V}^\mathsf{T}$ with $\mathcal{Y}_{(3)}\in\mathbb{R}^{B \times HW}$, $\mathbf{U} \in \mathbb{R}^{B \times B}$, $\mathbf{V} \in \mathbb{R}^{HW \times HW}$, and $\mathbf{\Sigma}\in\mathbb{R}^{B \times HW}$. Under a maximum a posteriori (MAP), HSI denoising can be expressed as
\begin{equation}
	\begin{aligned}
		\min_{\mathcal{A},\mathbf{E},\mathcal{S}}\quad
		&\frac{1}{2}\left\|\mathcal{Y}
		-\mathcal{A}\times_3\mathbf{E}
		-\mathcal{S}\right\|_F^2
		+J(\mathcal{A}) \\
		&+\mathcal{R}(\mathbf{E})
		+\lambda\|\mathcal{S}\|_1,
	\end{aligned}
	\label{eq:map_subspace_model}
\end{equation}
where $J(\mathcal{A})$ denotes a prior on the coefficient tensor, such as sparsity, smoothness, and low rankness, $\mathcal{R}(\mathbf{E})$ is a regularizer for the subspace matrix, for example, the common total variation (TV) regularization, the $\ell_1$ penalty equipped with regularization parameter $\lambda>0$, is used to estimate sparse noise. In the proposed FSD-AG\textsuperscript{2}S, the coefficient prior is provided by a frequency-specialized diffusion model, whereas the subspace matrix is characterized by an adaptive graph group sparsity regularizer. Inspired by the ADMM framework, the frequency-specialized diffusion, as a PnP prior, is used to alternately and iteratively optimize the proposed FSD-AG\textsuperscript{2}S, as shown in Fig.~\ref{fig:model}.

\subsection{Frequency-Specialized Diffusion}
In this paper, a novel frequency-specialized diffusion model is proposed to achieve parallel frequency-specialized diffusion. After the 2D discrete wavelet transform (2D-DWT), a coefficient tensor $\mathcal{A}\in\mathbb{R}^{H\times W\times R}$ can be decomposed into four different-frequency components $\mathcal{A}^{q}\in\mathbb{R}^{H/2\times W/2\times R}$ with $q \in \{\mathrm{LL}, \mathrm{LH}, \mathrm{HL}, \mathrm{HH}\}$.

Just like general diffusion models, our frequency-specialized diffusion model consists of a forward and a reverse process. The forward process is a fixed Markov chain that gradually injects Gaussian noise into the clean wavelet components $\mathcal{A}^{q}_0\in\mathbb{R}^{H/2\times W/2\times R}$ according to a variance schedule $\{\beta_t\}_{t=1}^{T}$. At an arbitrary timestep $t\in\{1,2,\ldots,T\}$, noisy wavelet components $\mathcal{A}^{q}_t$ can be obtained via the reparameterization trick:
\begin{equation}
\mathcal{A}^{q}_t = \sqrt{\bar{\alpha}_t} \mathcal{A}^{q}_0 + \sqrt{1 - \bar{\alpha}_t} \boldsymbol{\epsilon}, \quad \boldsymbol{\epsilon} \sim \mathcal{N}(\mathbf{0}, \mathcal{I}),
\label{eq:forward}
\end{equation}
where $T$ denotes the maximum diffusion timestep, $\alpha_t=1-\beta_t$ and $\bar{\alpha}_{t}=\prod_{s=1}^{t}\alpha_s$. For each wavelet subband $q$, a dedicated U-Net $\mathrm{U}_\theta^q(\cdot)$ is trained to predict the noise. The four networks are trained in parallel, each with the following mean squared error (MSE) objective
\begin{equation}
\mathcal{L} = \mathbb{E}_{t, \mathcal{A}_0^q, \boldsymbol{\epsilon}} \left[ \| \boldsymbol{\epsilon} - \mathrm{U}_\theta^q(\mathcal{A}_t^q, t) \|_2^2 \right].
\label{eq:loss}
\end{equation}

Next, diffused results $\hat{\mathcal{A}}_0^q$ can be calculated in parallel using the trained frequency-specialised U-Nets $\hat{\mathrm{U}}_\theta^q(\cdot)$ step-by-step
\begin{equation}
\begin{aligned}
\mathcal{A}_{\tau_q-1}^q
={}&\frac{1}{\sqrt{\alpha_{\tau_q}}}
\left[
\mathcal{A}_{\tau_q}^q
-\frac{\beta_{\tau_q}}{\sqrt{1-\bar{\alpha}_{\tau_q}}}
\hat{\mathrm{U}}_\theta^q(\mathcal{A}_{\tau_q}^q,\tau_q)
\right] \\
&+\sigma_{\tau_q}\mathbf{z},
\end{aligned}
\label{eq:reverse}
\end{equation}
where $\mathbf{z} \sim \mathcal{N}(\mathbf{0}, \mathcal{I})$ but $\mathbf{z}=0$ when $\tau_{q}=1$, $\sigma_{\tau_q}$ denotes the preset scale of the random perturbation in the reverse process~\cite{NEURIPS2020_4c5bcfec}. As Eq.~\eqref{eq:reverse} shown, each noisy component $\mathcal{A}_{\tau_q}^{q}$ are diffused using the frequency-specialised U-Net $\hat{\mathrm{U}}_\theta^q(\cdot)$ at the frequency-specialised timestep $\tau_q$ to correspondingly generate the clean one $\hat{\mathcal{A}}_{0}^{q}$. Thus, better noise suppression in high-frequency while stronger image preservation in the low-frequency could be achieved. The estimated coefficient $\widehat{\mathcal{A}}_0\in\mathbb{R}^{H\times W\times R}$ is the inverse 2D-DWT of the diffused components $\hat{\mathcal{A}}_0^q$.

\subsection{Adaptive Graph Group Sparsity}
Since subspace inherits the similar spectrum smoothness as corresponding complete HSI, it is represented as an undirected graph in row-wise way, and an adaptive graph group sparsity regularizer is further proposed. The graph is denoted by $\mathcal{G}=(\mathcal{V},\mathcal{E}_{\mathrm{g}},\mathbf{W})$, where $\mathcal{V}=\{v_1, v_2,\ldots,v_B\}$ is the vertex set with the $i$th vertex $v_i$ referring to the $i$th row $e_{i:}$ of the subspace matrix $\mathbf{E}$, $\mathcal{E}_{\mathrm{g}}$ is the edge set, $\mathbf{W}\in\mathbb{R}^{B\times B}$ is the adjacency matrix with symmetry, i.e., $w_{ij}=w_{ji}$, $w_{ij}\geq 0$ is the edge weight between $i$th and $j$th vertex. The diagonal degree matrix is given by $\mathbf{D}=\operatorname{diag}(d_1, d_2,\ldots,d_B)$, where the degree $d_i$ of vertex $v_i$ is defined as the sum of the weights of its incident edges. The Laplacian matrix is defined as $\mathbf{L}=\mathbf{D}-\mathbf{W}$.

For an adaptive graph construction, the adjacency matrix $\mathbf{W}$ is determined by the Pearson coefficient which is used to characterize the correlation among vertex set $\mathcal{V}$. Let $\rho_{ij}$ denote the Pearson coefficient between $v_i$ and $v_j$; then, there is
\begin{equation}
\rho_{ij}=
\frac{\displaystyle\sum_{r=1}^{R}
	(e_{ir}-\bar{e}_i)(e_{jr}-\bar{e}_j)}
{\displaystyle\sqrt{\sum_{r=1}^{R}(e_{ir}-\bar{e}_i)^2}
	\sqrt{\sum_{r=1}^{R}(e_{jr}-\bar{e}_j)^2}},
\label{eq:aggs_pearson_correlation}
\end{equation}
where $\bar{e}_i=\sum_{r=1}^{R}e_{ir}/ R$ is the mean of $e_{i:}$, $e_{ir}$ is the $(i, r)$th element of $\mathbf{E}$. The Pearson coefficient $\rho_{ij}$ lies in $[-1,1]$. Bigger $\rho_{ij}$ corresponds to larger similarity between $v_i$ and $v_j$. To ensure positive edge weights, some values that are exponentially positive proportion to the $L$ largest Pearson coefficients of one vertex rather than the Pearson coefficients themselves~\cite{liu2026pccglr}, are defined as its edge weights. Then, adjacent structure of a graph can be established over the global vertex set instead of several vertices with neighbor indices~\cite{9548671, 9834326, 10115319, 10298622}. In order to further ensure the nature continuity between neighbors, an edge weight of 1 is assigned to one with the nearest index for the given vertex. Consequently,
\begin{equation}
    w_{ij}=\begin{cases}
        \eta\exp\!\left[-(1-\rho_{ij})\right],   &j\in\mathcal{N}_1 \setminus\mathcal{N}_2,\\[3pt]
        1,      &j\in\mathcal{N}_2 \setminus  \mathcal{N}_1,\\[3pt]
        1+\eta\exp\!\left[-(1-\rho_{ij})\right],   &j\in\mathcal{N}_1 \cap  \mathcal{N}_2 ,\\[3pt]
        0,      &\text{otherwise},
    \end{cases}
    \label{eq:aggs_initial_graph_weight}
\end{equation}
where $\mathcal{N}_1=\{j\in \{1,2,\cdots, B\}\ |\ \rho_{ij}\  \text{conforms to the}\  L \allowbreak \text{largest coefficients}\}$, $\mathcal{N}_2=\{j\in \{1,2,\cdots, B\}\ |\ |i-j|=1\}$, $\eta>0$ is used to balance edge weights of local and global adjacency vertices. As Eq.~\eqref{eq:aggs_initial_graph_weight} presented, the adjacency matrix $\mathbf{W}$ is determined with the Pearson coefficient of $\mathbf{E}$, meaning that the undirected graph $\mathcal{G}$ can be adaptively updated with the subspace.

Among previous studies for graph regularization~\cite{10115319,10298622,liu2026pccglr, 9548671,9834326}, $\ell_1$ and $\ell_2$ penalties are used to characterize smoothing and low-rank properties, respectively. Identical shrinkage is imposed on each element when minimizing both penalties, which might be detrimental to preservation for important spectrum contained in bigger element of subspace. Mathematically, $\mathbf{L}\mathbf{E}$ captures differences between similar rows of $\mathbf{E}$. Due to the spectral smoothness of the subspace, i.e., high similarity among its rows, $\mathbf{L}\mathbf{E}$ is possibly with row sparsity, as the part of subspace updation in Fig.~\ref{fig:model} illustrated. For better image preservation and group sparsity characterization, the $\ell_{2,\log}$ penalty~\cite{9893196} is further introduced to design the following adaptive graph group sparsity regularizer
\begin{equation}
\|\mathbf{L}\mathbf{E}\|_{2,\log}
=\sum_{i=1}^{B}\log\!\left(1+\|q_{i:}\|_2\right),
\label{eq:aggs_group_log_penalty}
\end{equation}
where $q_{i:}$ is the $i$th row of $\mathbf{L}\mathbf{E}$. The applied logarithmic penalty $\log(1+x)$ has been demonstrated with smaller shrinkage for bigger $x$~\cite{candes2008enhancing}; thus, important image information contained in bigger elements of the subspace matrix could be better preserved during noise smoothing.

\subsection{FSD-AG\textsuperscript{2}S and Its Optimization}
Then, the final FSD-AG\textsuperscript{2}S model is established by integrating the frequency-specialized diffusion model and the adaptive graph group sparsity regularizer into the subspace-based optimization problem~\eqref{eq:map_subspace_model}
\begin{equation}
    \begin{aligned}
        \min_{\mathcal{A},\mathbf{E},\mathcal{S}}\quad
        &\frac{1}{2}\left\|\mathcal{Y}
        -\mathcal{A}\times_3\mathbf{E}-\mathcal{S}\right\|_F^2 +\mathrm{FSD}(\mathcal{A})\\
        &+\gamma\|\mathbf{L}\mathbf{E}\|_{2,\log}
        +\lambda\|\mathcal{S}\|_1,
    \end{aligned}
    \label{eq:wd_aggl_model}
\end{equation}
where $\mathrm{FSD}(\cdot)$ denotes the frequency-specialized diffusion prior, $\gamma>0$ is a regularization parameter. Inspired by the ADMM framework, the FSD-AG\textsuperscript{2}S model is simplified as several single-variable subproblems. First, auxiliary variables $\mathcal{B}\in\mathbb{R}^{H\times W\times R}$ and $\mathbf{C}\in\mathbb{R}^{B\times R}$ are introduced to reformulate Eq.~\eqref{eq:wd_aggl_model} as the following constrained problem
\begin{equation}
	\begin{aligned}
		&\min_{\mathcal{A},\mathbf{E},\mathcal{S},\mathcal{B},\mathbf{C}}
		\frac{1}{2}\left\|\mathcal{Y}
		-\mathcal{A}\times_3\mathbf{E}-\mathcal{S}\right\|_F^2
		+\mathrm{FSD}(\mathcal{B})\\
		&+\gamma\|\mathbf{C}\|_{2,\log}+\lambda\|\mathcal{S}\|_1,
        \\ &\text{s.t.}\quad \mathcal{A}=\mathcal{B},\quad \mathbf{C}=\mathbf{L}\mathbf{E},
	\end{aligned}
	\label{eq:revised_constrained_model}
\end{equation}
of which the augmented Lagrangian function is
\begin{equation}
	\begin{aligned}
		\mathcal{L}={}&
		\frac{1}{2}\left\|\mathcal{Y}
		-\mathcal{A}\times_3\mathbf{E}-\mathcal{S}\right\|_F^2
		+\mathrm{FSD}(\mathcal{B})+\lambda\|\mathcal{S}\|_1\\
		&+\gamma\|\mathbf{C}\|_{2,\log} +\langle \mathcal{P}_1, \mathcal{B}-\mathcal{A} \rangle +\frac{\mu_1}{2}\left\|\mathcal{B}-\mathcal{A}\right\|_F^2 \\
		&+\langle \mathbf{P}_2, \mathbf{C}-\mathbf{L}\mathbf{E} \rangle+\frac{\mu_2}{2}\left\|\mathbf{C}-\mathbf{L}\mathbf{E}\right\|_F^2,
	\end{aligned}
	\label{eq:revised_augmented_lagrangian}
\end{equation}
where $\mu_1$ and $\mu_2$ are positive penalty parameters, $\mathcal{P}_1$ and $\mathbf{P}_2$ are Lagrangian multipliers. After initializing $\mathcal{A}^0$ and $\mathbf{E}^0$ as $\mathcal{Y}=\mathcal{A}^0_{\times_{3}}\mathbf{E}^0$, $\mathbf{W}^0$ is generated by imposing Eqs.~\eqref{eq:aggs_pearson_correlation}--\eqref{eq:aggs_initial_graph_weight} on $\mathbf{E}^0$, $\mathbf{L}^0$ is calculated as $\mathbf{L}^0=\mathbf{D}^0-\mathbf{W}^0$, and $\mathbf{C}^0=\mathbf{L}^0\mathbf{E}^0$. In addition, $\mathcal{S}^0$, $\mathcal{P}_1^0$ and $\mathbf{P}_2^0$ are initialized to zero. Next, the following subproblems are iteratively solved.

\subsubsection{$\mathcal{B}$-Subproblem}
When fixing the other variables, the subproblem with respect to $\mathcal{B}$ is given by
\begin{equation}
\mathcal{B}
=\arg\min_{\mathcal{B}} \frac{\mu_1}{2}\left\|\mathcal{B}-\mathcal{A}+\frac{\mathcal{P}_1}{\mu_1}\right\|_F^2+\mathrm{FSD}(\mathcal{B}).
\label{eq:revised_b_subproblem}
\end{equation}
Let $\mathcal{A}_\tau= \mathcal{A}^0-\frac{\mathcal{P}_1^0}{\mu_1}$; then, Eq.~\eqref{eq:revised_b_subproblem} can be solved by imposing the proposed frequency-specialized diffusion on the wavelet components of $\mathcal{A}_\tau$ in parallel, as Eq.~\eqref{eq:reverse} presented. Then, the solution $\hat{\mathcal{B}}$ is obtained by the inverse 2D-DWT of these parallel diffusion results, which is fixed to promote the following alternate optimization.

\subsubsection{$\mathcal{A}$-Subproblem}
The subproblem with respect to $\mathcal{A}$ is given by
\begin{equation}
	\begin{aligned}
		\mathcal{A}
		=\arg\min_{\mathcal{A}}
		&\frac{1}{2}\left\|\mathcal{Y}
		-\mathcal{A}\times_3\mathbf{E}
		-\mathcal{S}\right\|_F^2\\
		&+\frac{\mu_1}{2}
		\left\|\mathcal{B}-\mathcal{A} +\frac{\mathcal{P}_1}{\mu_1}\right\|_F^2.
	\end{aligned}
	\label{eq:revised_a_subproblem}
\end{equation}
There is a closed-form solution~\cite{Boyd_Vandenberghe_2004} for the above quadratic optimization problem as
\begin{equation}
	\begin{aligned}
		\mathcal{A}^{k+1}
		={}&\left[
		(\mathcal{Y}-\mathcal{S}^{k})
		\times_3(\mathbf{E}^{k})^{\mathsf T}
		+\mu_1(\hat{\mathcal{B}}+\frac{\mathcal{P}_1^{k}}{\mu_1})
		\right]\\
		&\times_3\left[
		(\mathbf{E}^{k})^{\mathsf T}\mathbf{E}^{k}
		+\mu_1\mathbf{I}
		\right]^{-1},
	\end{aligned}
	\label{eq:revised_a_update}
\end{equation}
where the superscript $k$ refers to the iteration times.

\subsubsection{$\mathbf{E}$-Subproblem}
The subspace matrix $\mathbf{E}$ is updated via
\begin{equation}
	\begin{aligned}
		\mathbf{E}
		=\arg\min_{\mathbf{E}}
		&\frac{1}{2}\left\|\mathcal{Y}
		-\mathcal{A}\times_3\mathbf{E}
		-\mathcal{S}\right\|_F^2\\
		&+\frac{\mu_2}{2}
		\left\|\mathbf{C}-\mathbf{L}\mathbf{E}
		+\frac{\mathbf{P}_2}{\mu_2}\right\|_F^2.
	\end{aligned}
	\label{eq:revised_e_subproblem}
\end{equation}
Due to the unitarity of $\mathbf{E}$, it can be solved by solving the following Sylvester equation~\cite{7163298}:
\begin{equation}
\mathbf{M}\mathbf{E}^{k+1}
+\mathbf{E}^{k+1}\mathbf{N}=\mathbf{F},
\label{eq:revised_e_sylvester}
\end{equation}
where
\begin{equation}
\begin{aligned}
\mathbf{M}
&=\mu_2(\mathbf{L}^{k})^{\mathsf T}
\mathbf{L}^{k},\\
\mathbf{N}
&=\mathcal{A}_{(3)}^{k}
(\mathcal{A}_{(3)}^{k})^{\mathsf T},\\
\mathbf{F}
&=(\mathcal{Y}-\mathcal{S}^{k})_{(3)}
(\mathcal{A}_{(3)}^{k})^{\mathsf T}+\mu_2(\mathbf{L}^{k})^{\mathsf T}
(\mathbf{C}^{k}+\frac{\mathbf{P}_2^{k}}{\mu}).
\end{aligned}
\label{eq:e_sylvester_coefficients}
\end{equation}
Since $\mathbf{M}$ and $\mathbf{N}$ are symmetric positive semidefinite, there are $\mathbf{M}=\mathbf{Q}_L\boldsymbol{\Lambda}\mathbf{Q}_L^{\mathsf T}$ and $\mathbf{N}=\mathbf{Q}_A\boldsymbol{\Gamma}\mathbf{Q}_A^{\mathsf T}$. $\mathbf{Q}_L$ and $\mathbf{Q}_A$ are orthogonal eigenvector matrices, while $\boldsymbol{\Lambda}$ and $\boldsymbol{\Gamma}$ contain the corresponding eigenvalues. Accordingly, the updated subspace matrix is obtained as
\begin{equation}
\mathbf{E}^{k+1}
=\mathbf{Q}_L\mathbf{Z}\mathbf{Q}_A^{\mathsf T},
\label{eq:e_sylvester_reconstruction}
\end{equation}
where $\mathbf{Z}$ is computed element-wise via
\begin{equation}
z_{ij}=\frac{\widetilde{f}_{ij}}{m_i+n_j},
\label{eq:e_sylvester_elementwise}
\end{equation}
with $\widetilde{\mathbf{F}}=\mathbf{Q}_L^{\mathsf T}\mathbf{F}\mathbf{Q}_A$, $\widetilde{f}_{ij}$ denoting its $(i,j)$th entry, $m_i$ and $n_j$ being the $i$th eigenvalue of $\mathbf{M}$ and $\mathbf{N}$, respectively.

\subsubsection{$\mathbf{C}$-Subproblem}
The auxiliary matrix $\mathbf{C}$ is calculated as
\begin{equation}
	\mathbf{C}
	=
	\arg\min_{\mathbf{C}}
	\frac{\mu_2}{2}\|\mathbf{C}-\mathbf{L}\mathbf{E}+\frac{\mathbf{P}_2}{\mu_2}\|_F^2+\frac{\gamma}{\mu_2}
	\sum_{i=1}^{B}\log(1+\|c_{i:}\|_2),
	\label{eq:revised_c_subproblem}
\end{equation}
where $c_{i:}$ is the $i$th rows of $\mathbf{C}$. According to Theorem~1 in~\cite{9893196}, a closed-form solution is obtained by
{\small
\begin{equation}
c_{i:}^{k+1}
=
\begin{cases}
\frac{\zeta_i}{\|v_{i:}\|_2}v_{i:},\hspace{-5pt} &f(\zeta_i)\leq \frac{1}{2}\|v_{i:}\|_2^2,\frac{(1+\|v_{i:}\|_2)^2}{4}>\frac{\tau}{\mu_2}, \zeta_i>0,\\
0,&\text{otherwise},
\end{cases}
\label{eq:aggs_group_log_proximal_update}
\end{equation}}
\begin{equation}
\zeta_i
=
\frac{\|v_{i:}\|_2-1}{2}
+
\sqrt{
	\frac{(1+\|v_{i:}\|_2)^2}{4}
	-\frac{\gamma}{\mu_2}
},
\label{eq:revised_log_radius}
\end{equation}
where $v_{i:}$ is the $i$th row of $\mathbf{V}$, $\mathbf{V}=\mathbf{L}^{k}\mathbf{E}^{k}-\frac{\mathbf{P}_2^{k}}{\mu_2}$, $f(\zeta_i)=\frac{1}{2}(\zeta_i-\|v_{i:}\|_2)^2+\frac{\gamma}{\mu_2}\log(1+\zeta_i)$.

\subsubsection{$\mathcal{S}$-Subproblem}
The sparse-noise subproblem is
\begin{equation}
		\mathcal{S}
		=\arg\min_{\mathcal{S}}
		\frac{1}{2}\left\|\mathcal{Y}
		-\mathcal{A}\times_3\mathbf{E}
		-\mathcal{S}\right\|_F^2
		+\lambda\|\mathcal{S}\|_1.
	\label{eq:revised_s_subproblem}
\end{equation}
It is solved by soft thresholding operation~\cite{382009}
\begin{equation}
	\mathcal{S}^{k+1}
	=
	\operatorname{Soft}
	\left(
	\mathcal{Y}-\mathcal{A}^{k}\times_3\mathbf{E}^{k},
	\lambda
	\right),
	\label{eq:revised_s_update}
\end{equation}
where $\operatorname{Soft}(x,\lambda)=
\operatorname{sign}(x)\max(|x|-\lambda,0)$.

\subsubsection{Multipliers subproblem}
Two Lagrangian multipliers are updated as
\begin{equation}
	\begin{aligned}
		\mathcal{P}_1^{k+1}
		&=\mathcal{P}_1^{k}+\mu_1(\hat{\mathcal{B}}-\mathcal{A}^{k+1}),\\
		\mathbf{P}_2^{k+1}
		&=\mathbf{P}_2^{k}+\mu_2(\mathbf{C}^{k+1}-\mathbf{L}^{k+1}\mathbf{E}^{k+1}).
	\end{aligned}
	\label{eq:revised_dual_updates}
\end{equation}

These subproblems are alternately solved until the convergence condition $\|\mathcal{A}^{k+1}-\mathcal{A}^{k}\|_F^2/\|\mathcal{A}^{k}\|_F^2\leq10^{-7}$ is satisfied, or the maximum number of iterations $K$ is reached. Finally, the denoised HSI $\mathcal{X}$ is reconstructed as
\begin{equation}
	\hat{\mathcal{X}}
	=\mathcal{A}^{K}\times_3\mathbf{E}^{K}.
	\label{eq:revised_final_reconstruction}
\end{equation}
The complete optimization procedure is summarized in Algorithm~\ref{alg:pnp_wd3s_admm}.
\begin{algorithm}[!t]
	\caption{Optimization for FSD-AG\textsuperscript{2}S}
	\label{alg:pnp_wd3s_admm}
	\begin{algorithmic}[1]
		\REQUIRE Observed HSI $\mathcal{Y}$;
		trained U-Nets $\hat{\mathrm{U}}_\theta^q(\cdot)$;
		parameters $\{L, \eta, \lambda, \gamma, \mu_1, \mu_2\}$.
		\STATE Initialization
		$\mathcal{Y}=\mathcal{A}^{0}\times_{3}\mathbf{E}^{0}$, calculate $\mathbf{W}^{0}$ using Eq.~\eqref{eq:aggs_initial_graph_weight} with $\mathbf{E}^{0}$,
		$\mathbf{L}^0=\mathbf{D}^0-\mathbf{W}^0$, $\mathbf{C}^0=\mathbf{L}^0\mathbf{E}^0$, $\mathcal{S}^{0}, \mathcal{P}_{1}^{0}, \mathbf{P}_{2}^{0}=0$.

		\FOR{$\tau_q$ \textbf{to} $0$}
		\STATE Compute $\hat{\mathcal{B}}$ via Eq.~\eqref{eq:reverse} in parallel.
		\ENDFOR

		\FOR{$k=1$ \textbf{to} $K$}

		\STATE Update $\mathcal{A}^{k}$ via Eq.~\eqref{eq:revised_a_update}.

		\STATE Update $\mathbf{E}^{k}$ via Eqs.~\eqref{eq:revised_e_sylvester}--\eqref{eq:e_sylvester_elementwise}.

		\STATE Update $\mathbf{C}^{k}$ via Eqs.~\eqref{eq:aggs_group_log_proximal_update} and \eqref{eq:revised_log_radius}.

		\STATE Update $\mathcal{S}^{k}$ via Eq.~\eqref{eq:revised_s_update}.

		\STATE Update $\mathcal{P}_{1}^{k}$ and $\mathbf{P}_{2}^{k}$ via Eq.~\eqref{eq:revised_dual_updates}.

		\STATE Update $\mathbf{W}^{k}$ using Eq.~\eqref{eq:aggs_initial_graph_weight} with the Pearson correlation coefficients of $\mathbf{E}^{k}$.

		\STATE Update $\mathbf{L}^{k}$ as: $\mathbf{L}^{k}=\mathbf{D}^{k}-\mathbf{W}^{k}$.

		\IF{$\|\mathcal{A}^{k}-\mathcal{A}^{k-1}\|_F^2/\|\mathcal{A}^{k-1}\|_F^2\leq10^{-7}$}
		\STATE \textbf{break}.
		\ENDIF
		\ENDFOR

		\STATE \textbf{return} $\mathcal{A}^{K}$ and $\mathbf{E}^{K}$.

		\ENSURE Restored HSI $\widehat{\mathcal{X}}=\mathcal{A}^{K}\times_{3}\mathbf{E}^{K}$.
	\end{algorithmic}
\end{algorithm}

\setlength{\textfloatsep}{1.15\baselineskip plus 0.2\baselineskip minus 0.3\baselineskip}
\setlength{\dbltextfloatsep}{1.15\baselineskip plus 0.2\baselineskip minus 0.3\baselineskip}
\section{Experiments and Analysis}

\subsection{Implementation Details}

\subsubsection{Datasets}
Experiments for synthetic noise removal are conducted on Houston~\cite{8328995} and Harvard~\cite{5995660} datasets, while ones for real noise removal are executed on Urban dataset. The Houston dataset is an HSI of size $210 \times 954 \times 48$. To prevent information leakage between training and testing samples, the image is horizontally partitioned into two non-overlapping regions: the left 70\% is used for training and the remaining 30\% for testing. Patches of size $128 \times 128 \times 48$ are extracted separately from the two regions using a sliding window of stride 16 pixels. The Harvard dataset contains 50 HSIs of size $1040 \times 1392 \times 31$, which is randomly split into 40 training images and 10 test images. Patches of size $256 \times 256 \times 31$ are then extracted separately from the two subsets, yielding approximately 1000 patches in total. The Urban dataset is a real-world noisy HSI of size $307 \times 307 \times 210$.

\subsubsection{Experimental settings}
To evaluate denoising robustness under different mixed degradations, six cases are simulated. All HSIs are normalized to $[0,1]$ before adding noise,  where \noindent\textbf{Case 0} adds i.i.d. Gaussian noise with $\sigma=0.15$; \noindent\textbf{Case 1} adds non-i.i.d. Gaussian noise with $\sigma_i \sim \mathrm{uniform}(0,0.2)$; \noindent\textbf{Cases 2--5} further add stripes, impulse noise, dead lines, and dead pixels on Case 1, respectively. 

\begin{figure}[!t]
	\centering
	\begingroup
	\setlength{\tabcolsep}{0pt}
	\begin{tabular}{@{}cc@{}}
		\includegraphics[width=0.49\columnwidth]{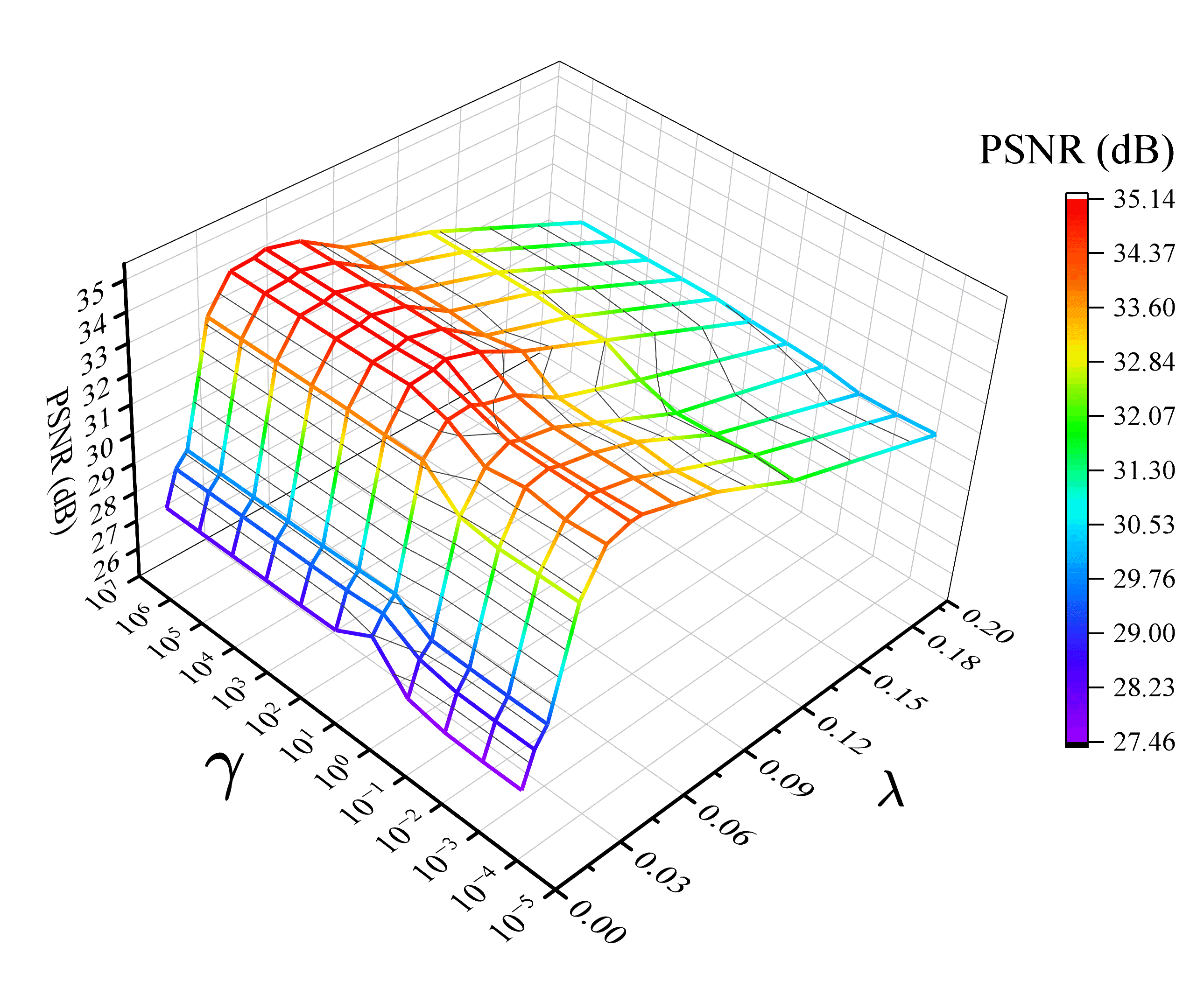} &
		\includegraphics[width=0.49\columnwidth]{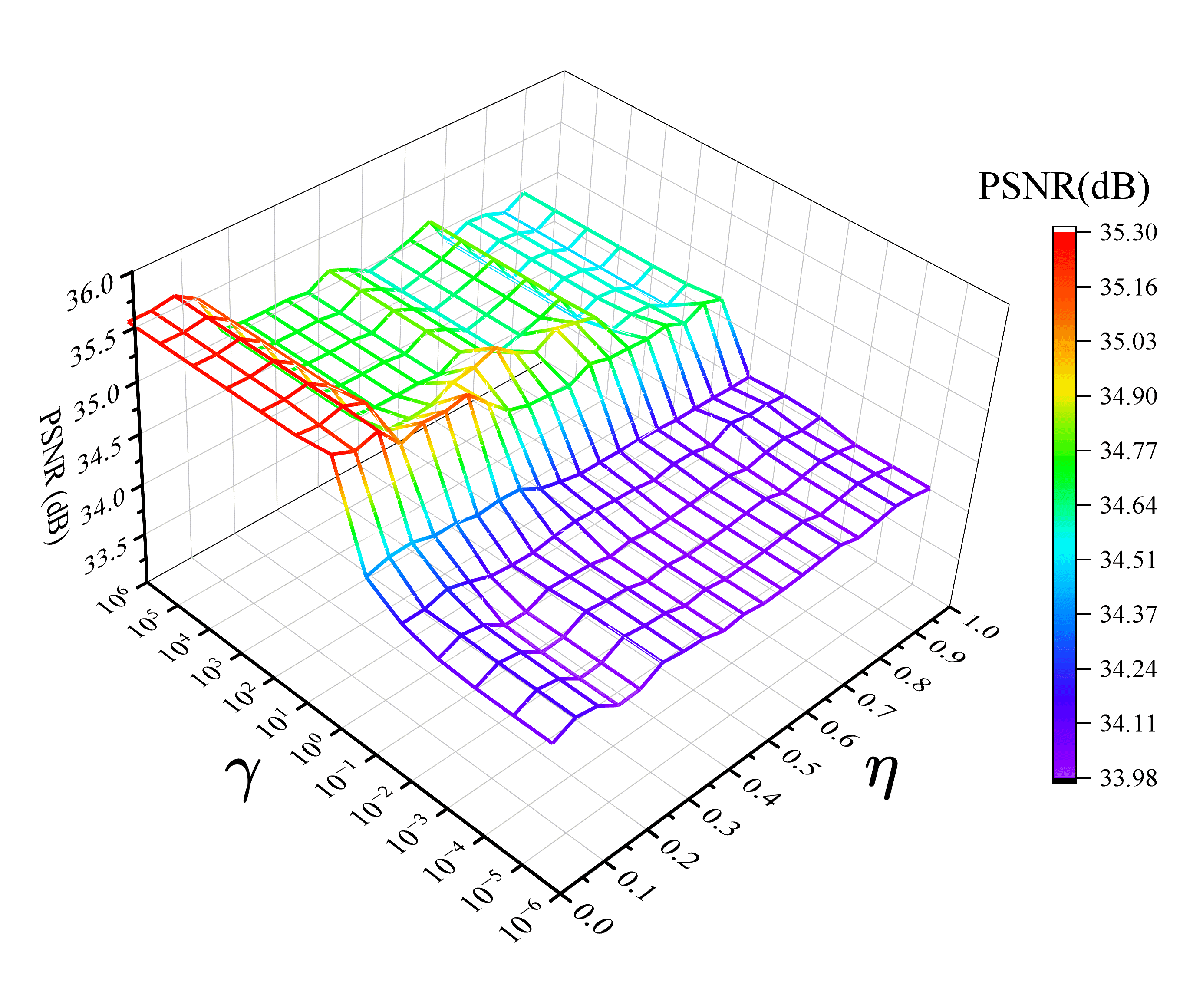} \\[-10pt]
	\end{tabular}
	\endgroup
	\caption{Study for parameter sensitivity and algorithm convergence on Houston Case~5.}
	\label{fig:parameter_settings}
\end{figure}

Empirically, $R$ is set as $10$ and $12$ for Harvard and Houston, respectively. For training four frequency-specialist U-Nets, the 2D-DWT is imposed on coefficient tensors generated from training HSIs via SVD to produce clean components $\mathcal{A}_0^{q}$. During training, the maximum diffusion timesteps $T$ is set as $1000$, and $\beta_t$ is uniformly chosen from $10^{-4}$ to $0.02$. Each U-Net is trained for 4000 epochs using the Adam optimizer with a fixed learning rate of $2\times10^{-5}$ and a batch size of 16. During the reverse diffusion, the starting timesteps are experientially selected, with $\tau_{\mathrm{LL}}\in\{4, 5,\ldots,9\}$, $\tau_{\mathrm{LH}}=\tau_{\mathrm{HL}}\in\{8, 9,\ldots,15\}$, and $\tau_{\mathrm{HH}}\in\{10, 11,\ldots,30\}$. Under experience from parameter tuning, $L=2$, $\mu_1$, $\mu_2$, and $\gamma$ which are of low sensitivity, are fixed 2, 2, 100, respectively. $\lambda$ and $\eta$ are chosen from $[0, 0.2]$ and $[0.1,0.3]$, respectively, according to noise case. Corresponding study is illustrated in Fig.~\ref{fig:parameter_settings} for parameter sensitivity; furthermore, where the convergence curve is given to show the rapid and stable optimization of the proposed Alg.~\ref{alg:pnp_wd3s_admm}. All experiments are implemented in PyTorch and MATLAB on a workstation with an AMD Ryzen 9 9950X3D CPU, an NVIDIA GeForce RTX 5090 GPU, and 64 GB RAM.

\subsubsection{Performance metrics and compared methods}
We evaluate denoising using peak signal-to-noise ratio (PSNR), structural similarity index (SSIM), and spectral angle mapper (SAM). PSNR and SSIM are averaged across spectral bands, with higher values indicating better restoration. Lower SAM indicates better spectral fidelity.

To comprehensively evaluate FSD-AG\textsuperscript{2}S, 11 state-of-the-art methods are considered for comparison, including modeling-based methods (BM4D, LRTDTV, KBR, NG-Meet, and PCC-GLR~\cite{liu2026pccglr}), deep learning-based methods (QRNN3D and SERT), and model-learning-based methods (FastHyMix, Flex-DLD, DDS2M, and HIR-DIFF). All compared methods are carefully tuned according to their recommended settings for fair evaluation.

\subsection{Hyperspectral Image Denoising}

\subsubsection{Experiments on simulated datasets}

\begin{table*}[!t]
\centering
\caption{Quantitative comparison on Harvard. The best and second-best results are highlighted in bold and underlined, respectively.}
\label{tab:harvard_cases_0_5}
\footnotesize
\setlength{\tabcolsep}{2pt}
\begin{tabular}{@{}l*{18}{w{c}{21pt}}@{}}
\toprule
Method & \multicolumn{3}{c}{Case~0} & \multicolumn{3}{c}{Case~1} &
\multicolumn{3}{c}{Case~2} & \multicolumn{3}{c}{Case~3} &
\multicolumn{3}{c}{Case~4} & \multicolumn{3}{c}{Case~5} \\
\cmidrule(lr){2-4}\cmidrule(lr){5-7}\cmidrule(lr){8-10}
\cmidrule(lr){11-13}\cmidrule(lr){14-16}\cmidrule(lr){17-19}
 & PSNR & SSIM & SAM & PSNR & SSIM & SAM & PSNR & SSIM & SAM
 & PSNR & SSIM & SAM & PSNR & SSIM & SAM & PSNR & SSIM & SAM \\
\midrule
Noisy & 16.48 & 0.11 & 50.55 & 22.63 & 0.24 & 45.06 & 21.94 & 0.23 & 45.35 & 15.56 & 0.14 & 49.22 & 15.48 & 0.14 & 49.48 & 15.45 & 0.14 & 49.57 \\
BM4D & 32.57 & 0.58 & 27.93 & 31.25 & 0.57 & 33.49 & 30.86 & 0.53 & 28.45 & 29.28 & 0.44 & 23.96 & 31.45 & 0.50 & 13.39 & 31.36 & 0.45 & 21.44 \\
LRTDTV & 30.95 & 0.58 & 8.82 & 33.06 & 0.67 & 8.13 & 32.94 & 0.67 & 8.28 & 32.64 & 0.66 & 8.91 & 32.51 & 0.65 & 9.08 & 32.46 & 0.65 & 9.12 \\
KBR & 38.39 & 0.75 & 5.38 & 37.11 & 0.67 & 7.14 & 36.98 & 0.66 & 7.21 & 33.54 & 0.63 & 6.49 & 31.81 & 0.60 & 7.16 & 31.85 & 0.60 & 7.15 \\
NG-Meet & \underline{39.42} & \underline{0.79} & \underline{4.09} & 33.08 & 0.57 & 26.96 & 33.05 & 0.57 & 26.78 & 30.34 & 0.58 & 15.73 & 30.29 & 0.58 & 15.60 & 30.31 & 0.58 & 15.53 \\
PCC-GLR & 30.57 & 0.57 & 14.61 & 31.25 & 0.56 & 11.34 & 31.16 & 0.56 & 11.17 & 31.00 & 0.56 & 11.08 & 30.77 & 0.55 & 10.93 & 30.75 & 0.55 & 10.93 \\
QRNN3D & 28.61 & 0.51 & 35.54 & 30.38 & 0.57 & 26.86 & 30.27 & 0.57 & 26.95 & 28.13 & 0.48 & 38.34 & 27.99 & 0.48 & 38.69 & 27.97 & 0.47 & 38.76 \\
SERT & 38.45 & 0.77 & 4.70 & 39.32 & \underline{0.82} & 4.26 & \underline{39.09} & \underline{0.82} & \underline{4.33} & \underline{37.58} & \underline{0.77} & \underline{5.20} & \underline{37.45} & \underline{0.77} & \underline{5.28} & \underline{37.49} & 0.71 & \underline{5.28} \\
DDS2M & 32.88 & 0.58 & 11.16 & 34.80 & 0.62 & 10.93 & 34.60 & 0.65 & 12.30 & 30.10 & 0.49 & 12.55 & 29.84 & 0.48 & 12.58 & 29.87 & 0.47 & 12.65 \\
HIR-DIFF & 32.12 & 0.69 & 7.79 & 32.98 & 0.74 & 8.17 & 32.93 & 0.72 & 8.11 & 30.41 & 0.62 & 11.22 & 30.22 & 0.61 & 11.60 & 30.20 & 0.61 & 11.53 \\
Flex-DLD & 33.69 & 0.45 & 17.08 & 36.28 & 0.65 & 17.49 & 36.49 & 0.66 & 17.13 & 35.21 & 0.65 & 18.05 & 35.80 & 0.67 & 17.23 & 34.64 & 0.56 & 16.96 \\
FastHyMix & 38.27 & 0.72 & 4.40 & \underline{39.58} & 0.79 & \underline{3.92} & 38.72 & 0.72 & 5.46 & 37.37 & 0.74 & 7.59 & 36.50 & 0.72 & 7.87 & 36.48 & \underline{0.72} & 7.88 \\
\midrule
FSD-AG\textsuperscript{2}S & \textbf{39.67} & \textbf{0.80} & \textbf{3.96} & \textbf{39.67} & \textbf{0.83} & \textbf{3.55} & \textbf{39.21} & \textbf{0.85} & \textbf{3.70} & \textbf{38.10} & \textbf{0.80} & \textbf{4.05} & \textbf{37.96} & \textbf{0.79} & \textbf{4.64} & \textbf{37.66} & \textbf{0.74} & \textbf{5.19} \\
\bottomrule
\end{tabular}
\end{table*}

\begin{figure*}[!t]
\centering
\begingroup
\setlength{\tabcolsep}{1pt}
\begin{tabular}{@{}*{7}{c}@{}}
\includegraphics[width=0.132\textwidth]{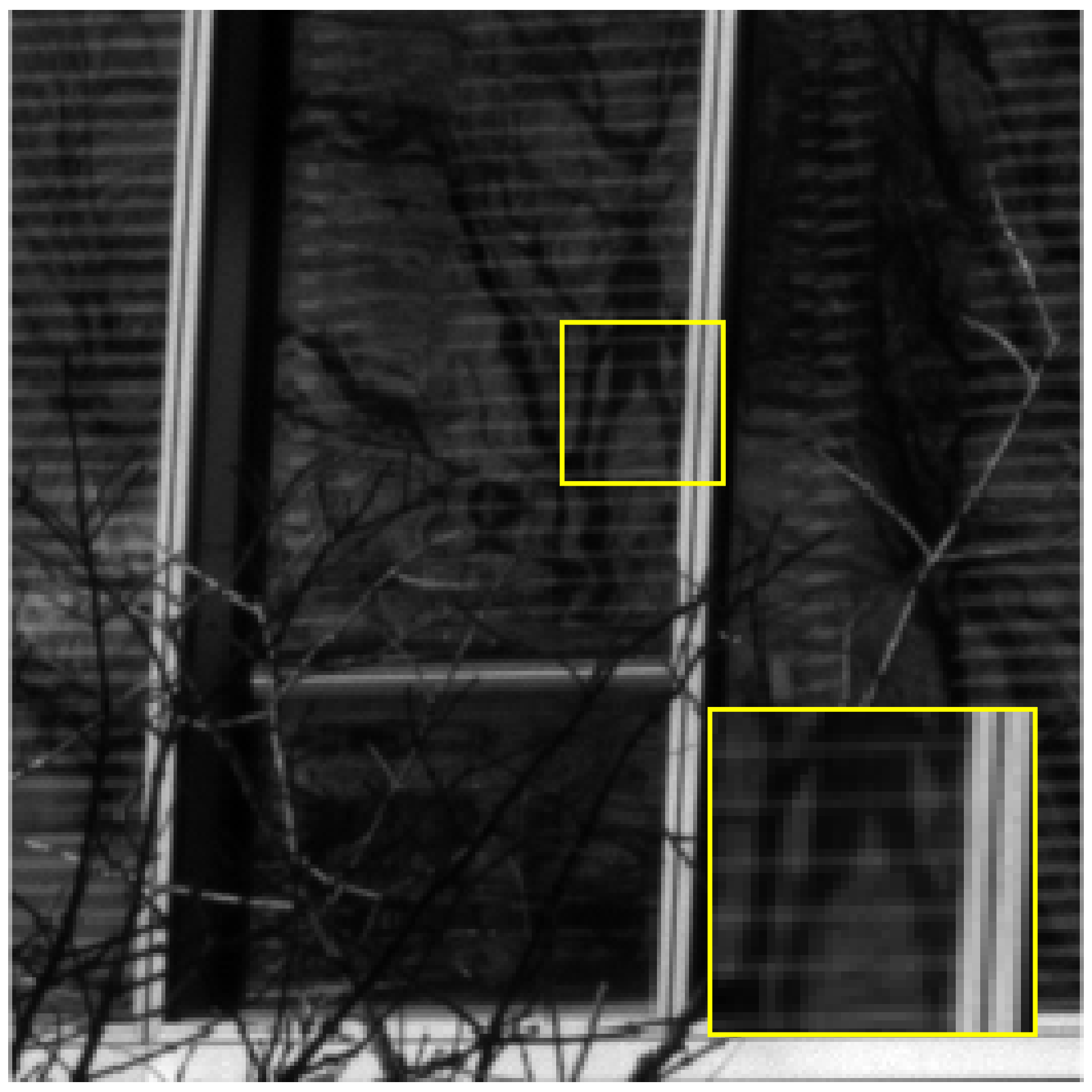} &
\includegraphics[width=0.132\textwidth]{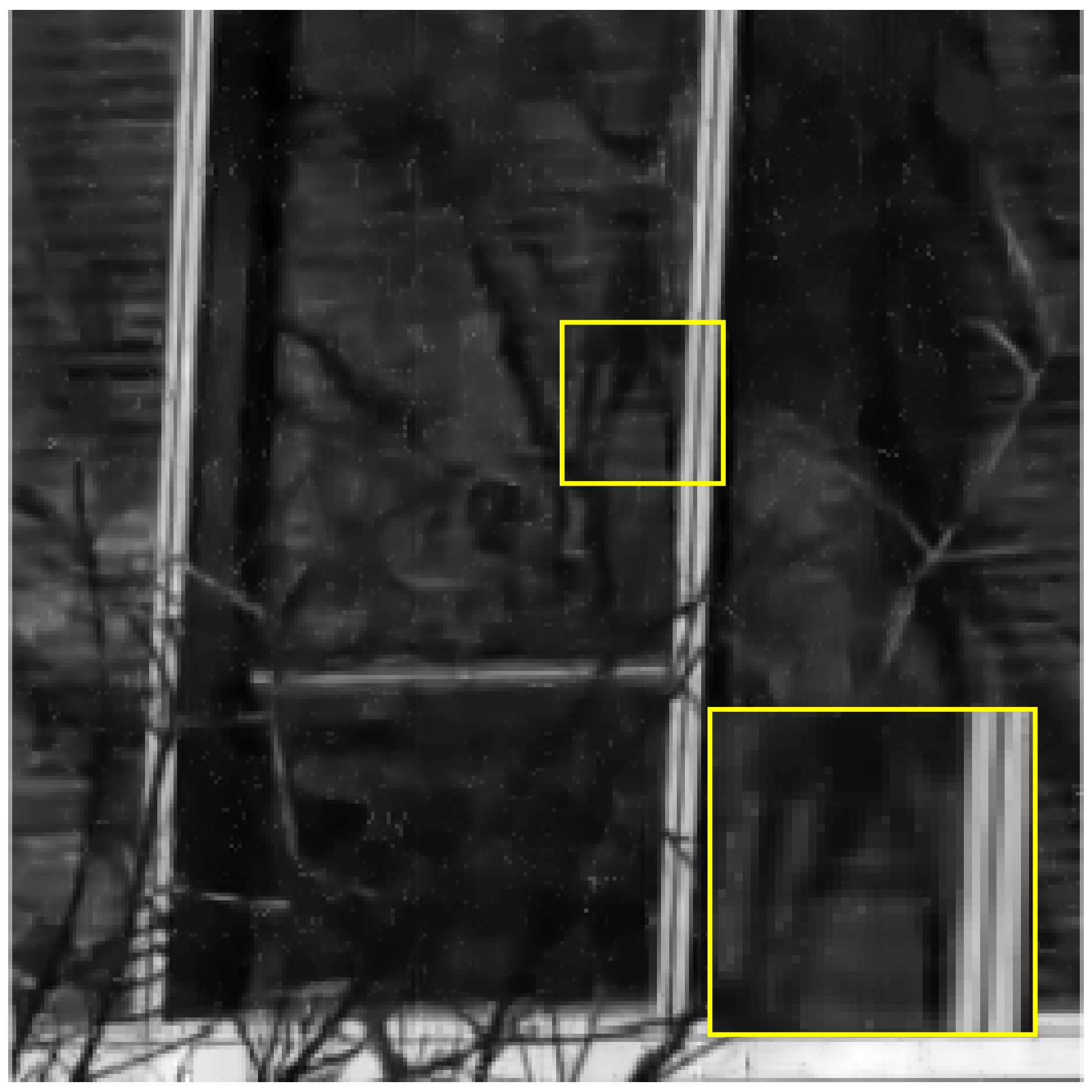} &
\includegraphics[width=0.132\textwidth]{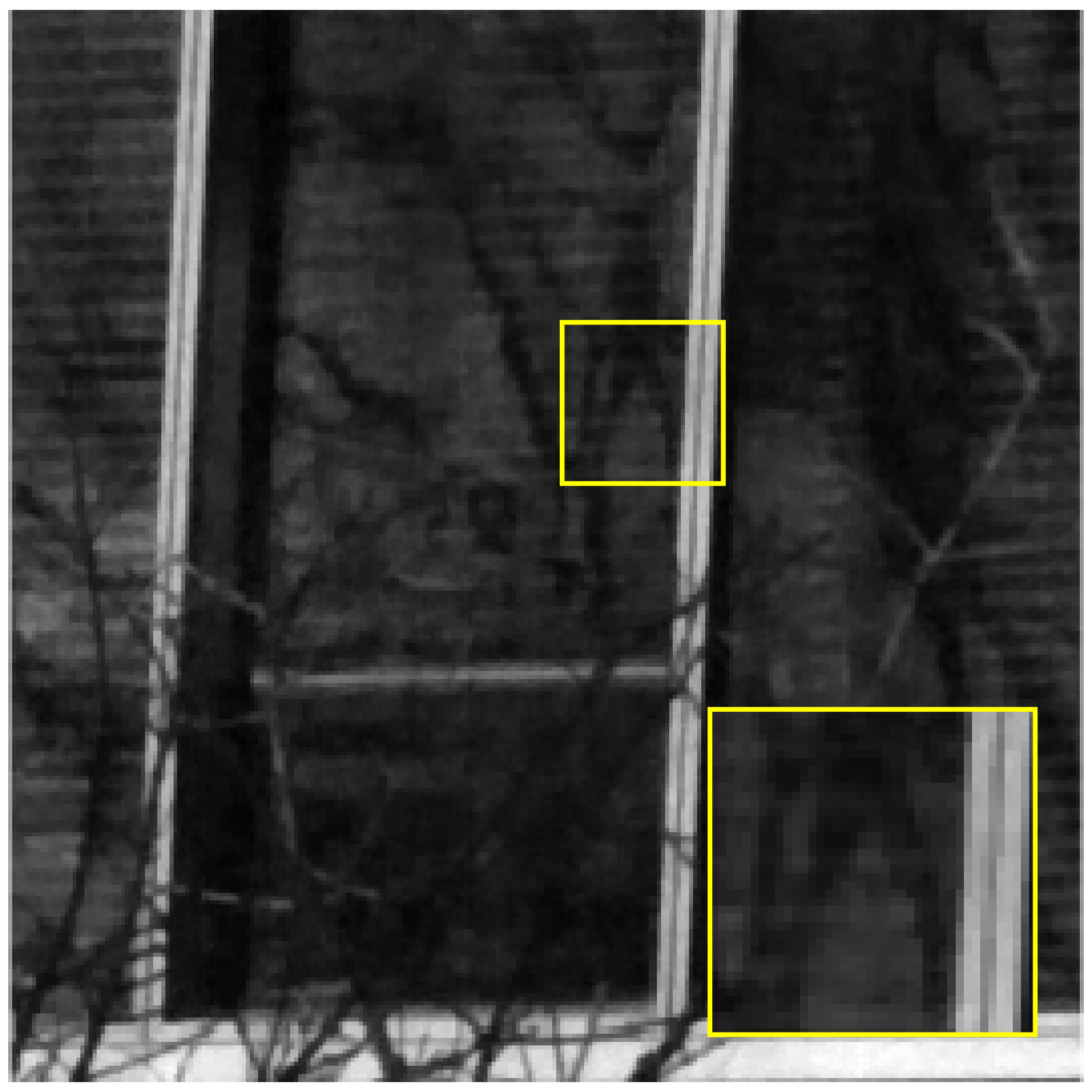} &
\includegraphics[width=0.132\textwidth]{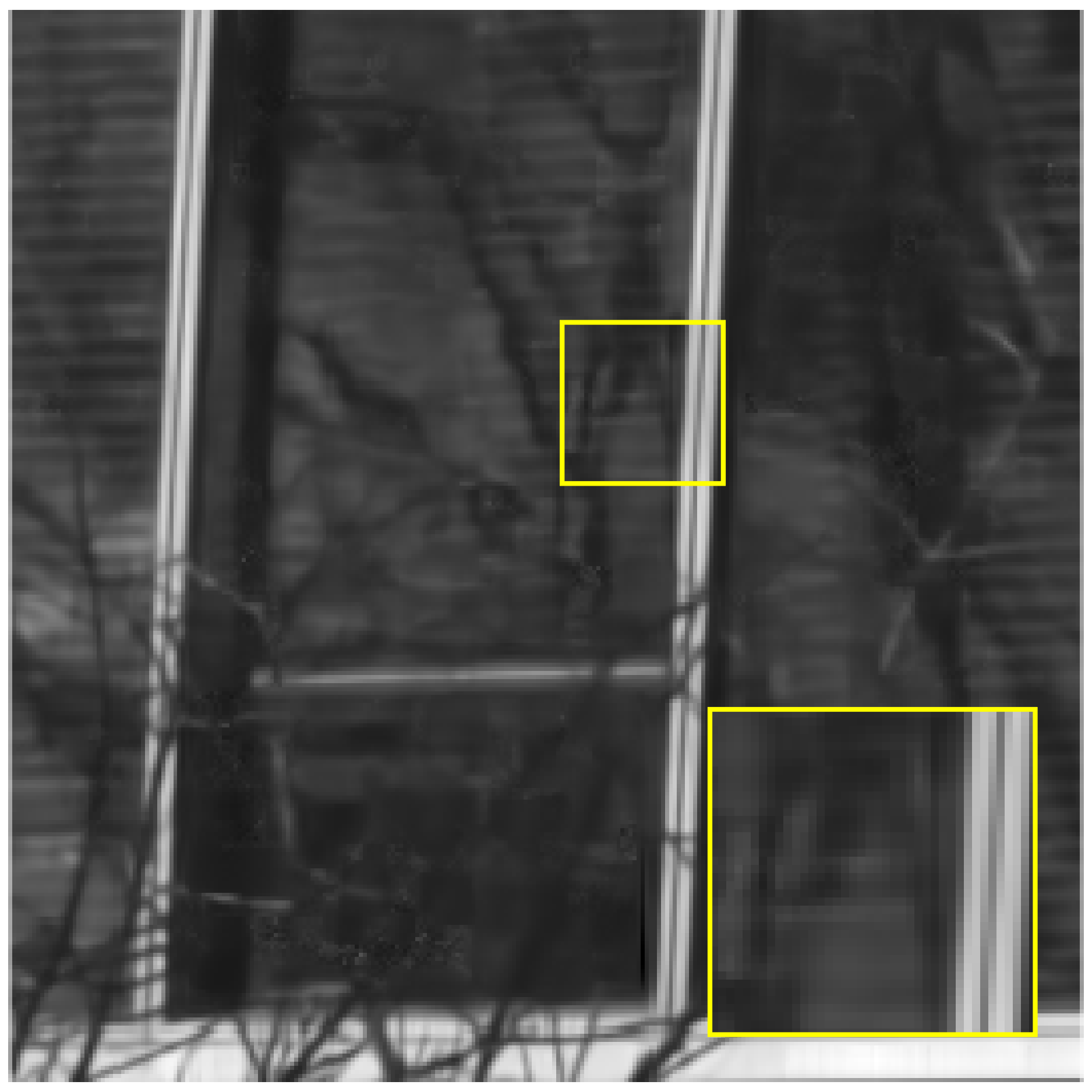} &
\includegraphics[width=0.132\textwidth]{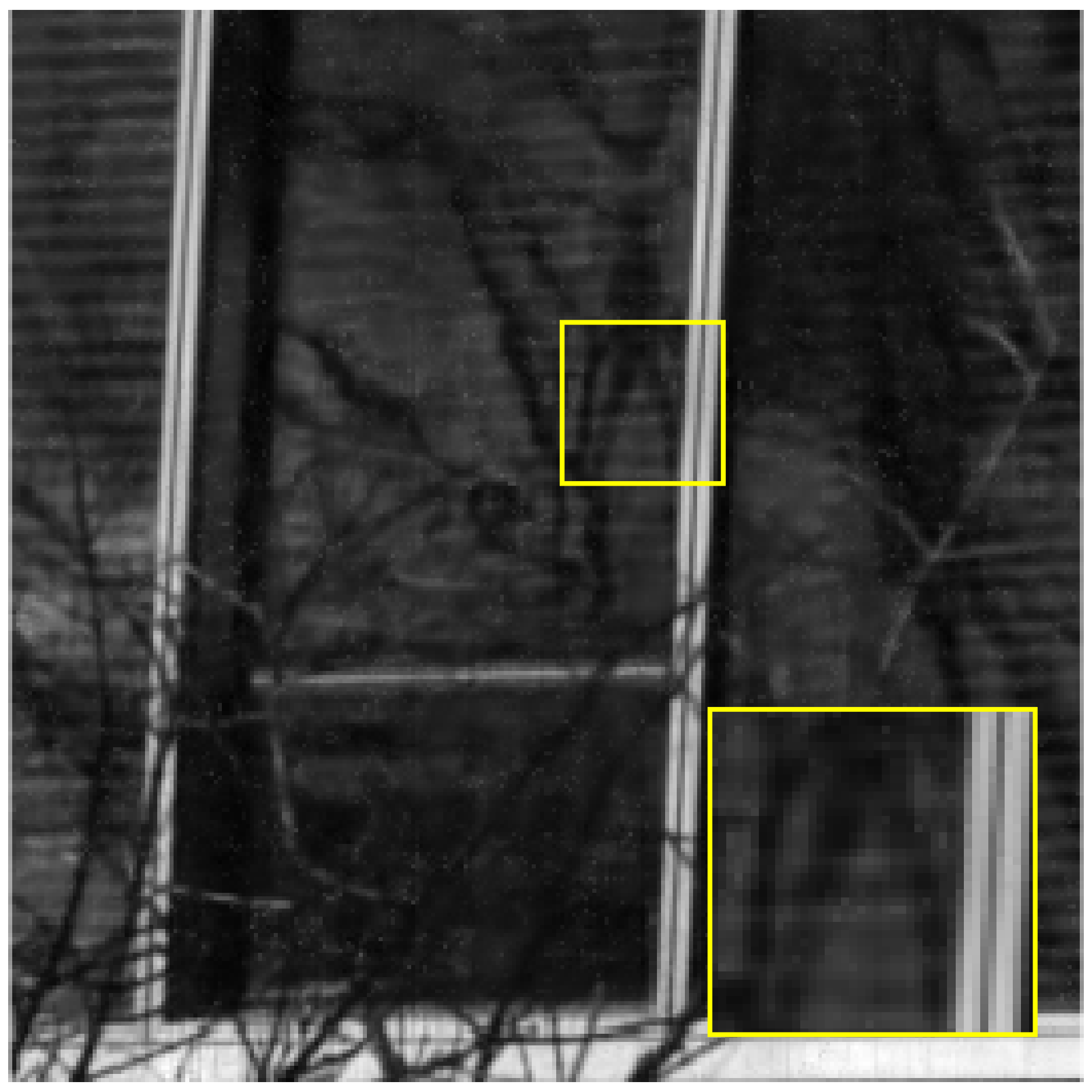} &
\includegraphics[width=0.132\textwidth]{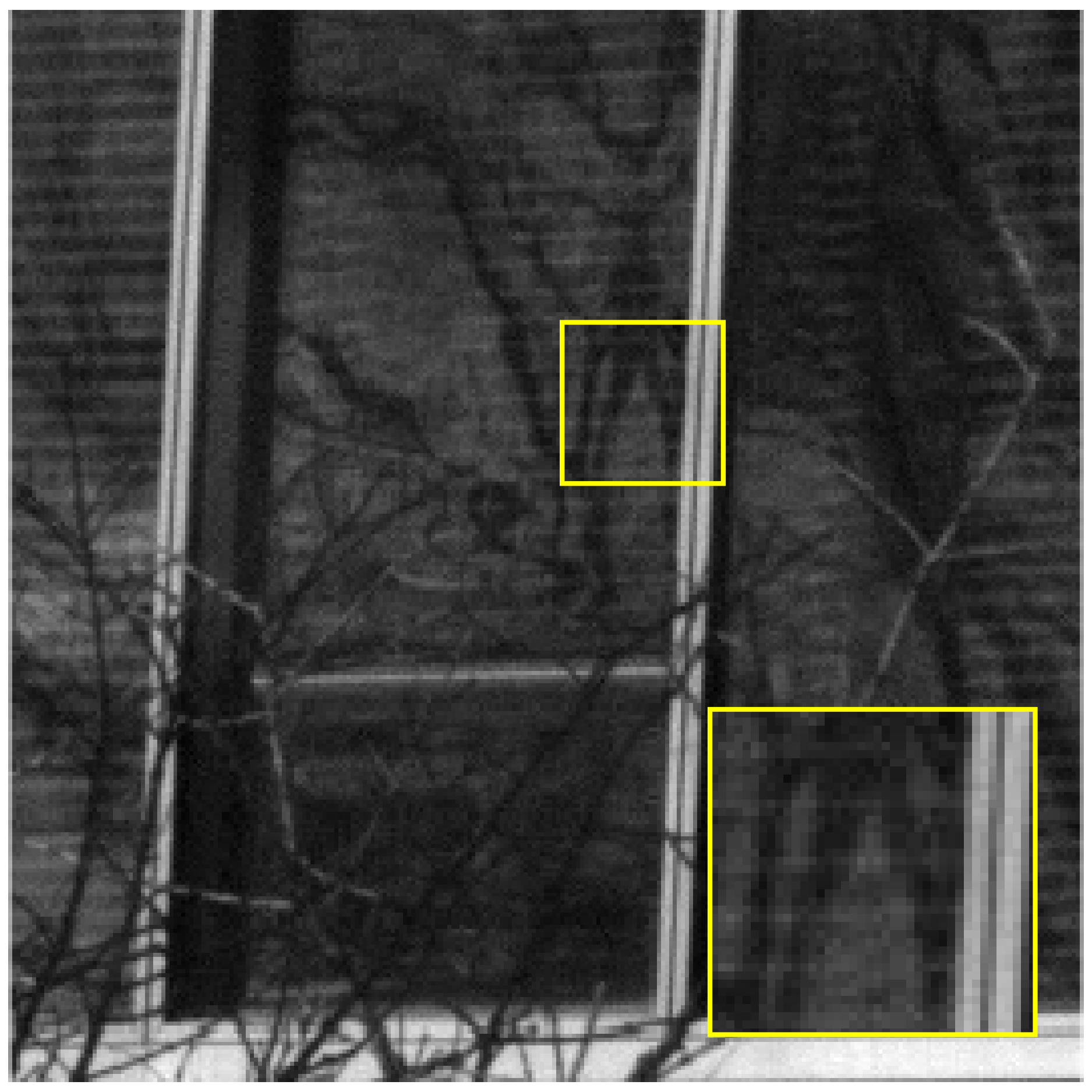} &
\includegraphics[width=0.132\textwidth]{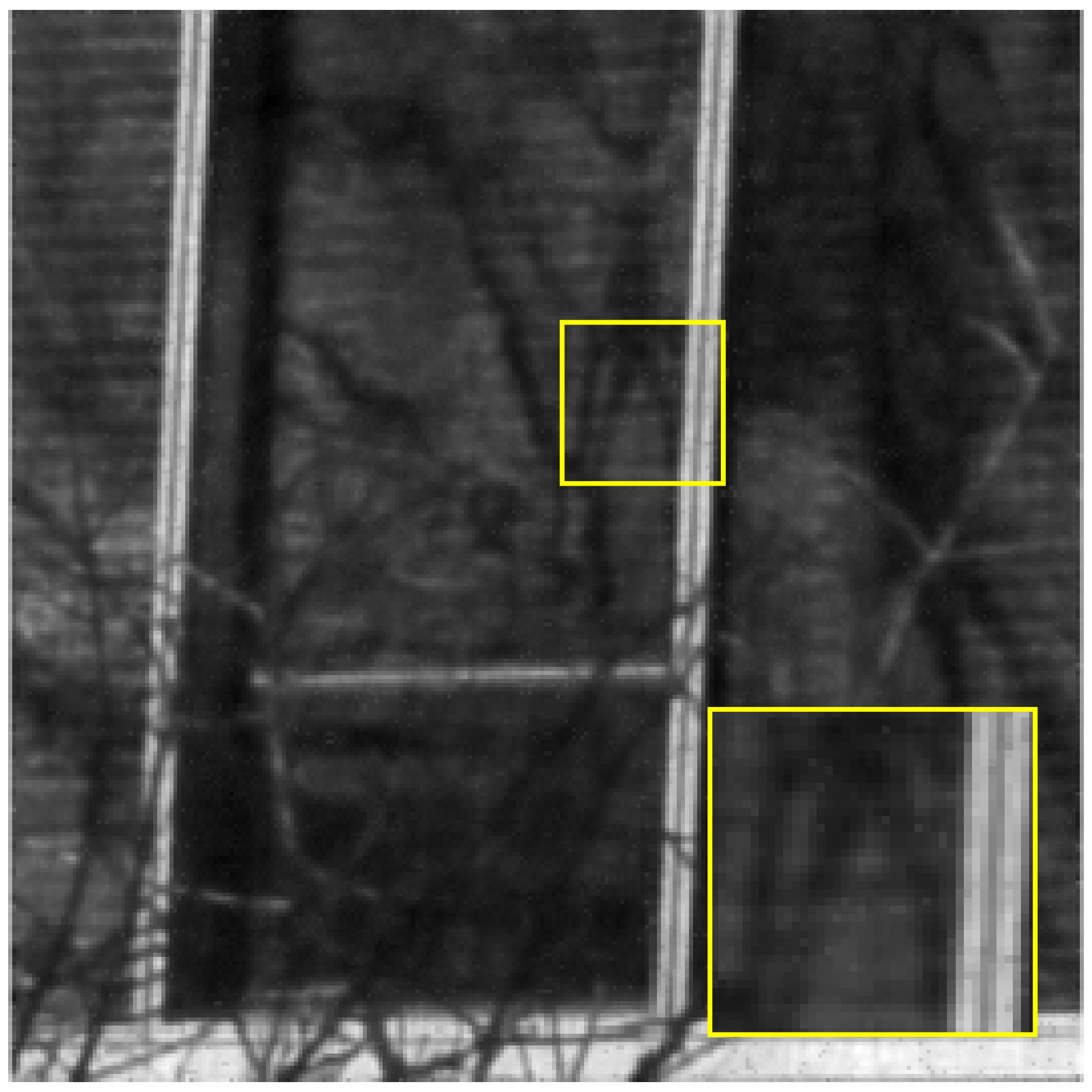} \\
{\scriptsize GT} & {\scriptsize BM4D} & {\scriptsize LRTDTV} & {\scriptsize KBR} & {\scriptsize NG-Meet} & {\scriptsize PCC-GLR} & {\scriptsize QRNN3D} \\[3pt]
\includegraphics[width=0.132\textwidth]{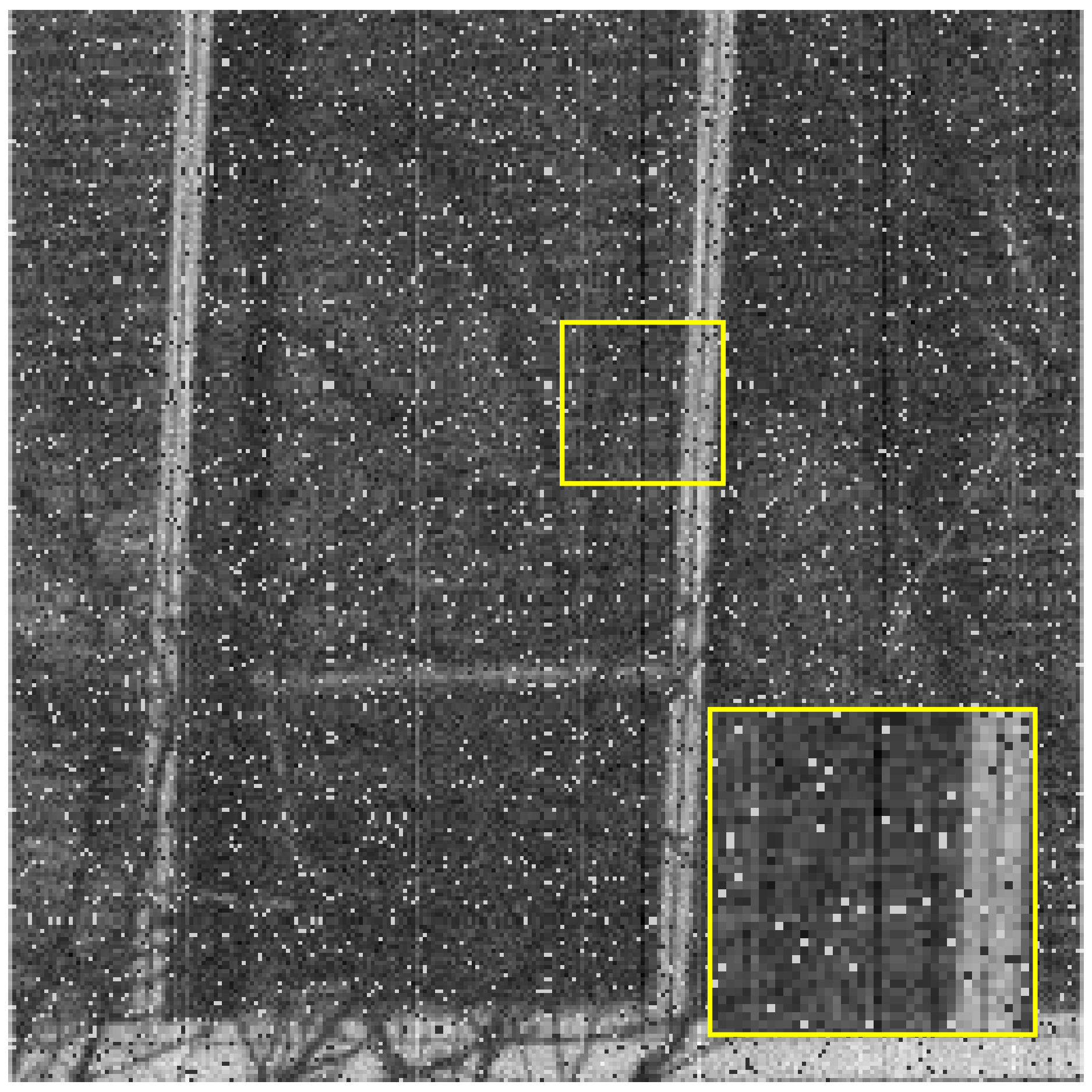} &
\includegraphics[width=0.132\textwidth]{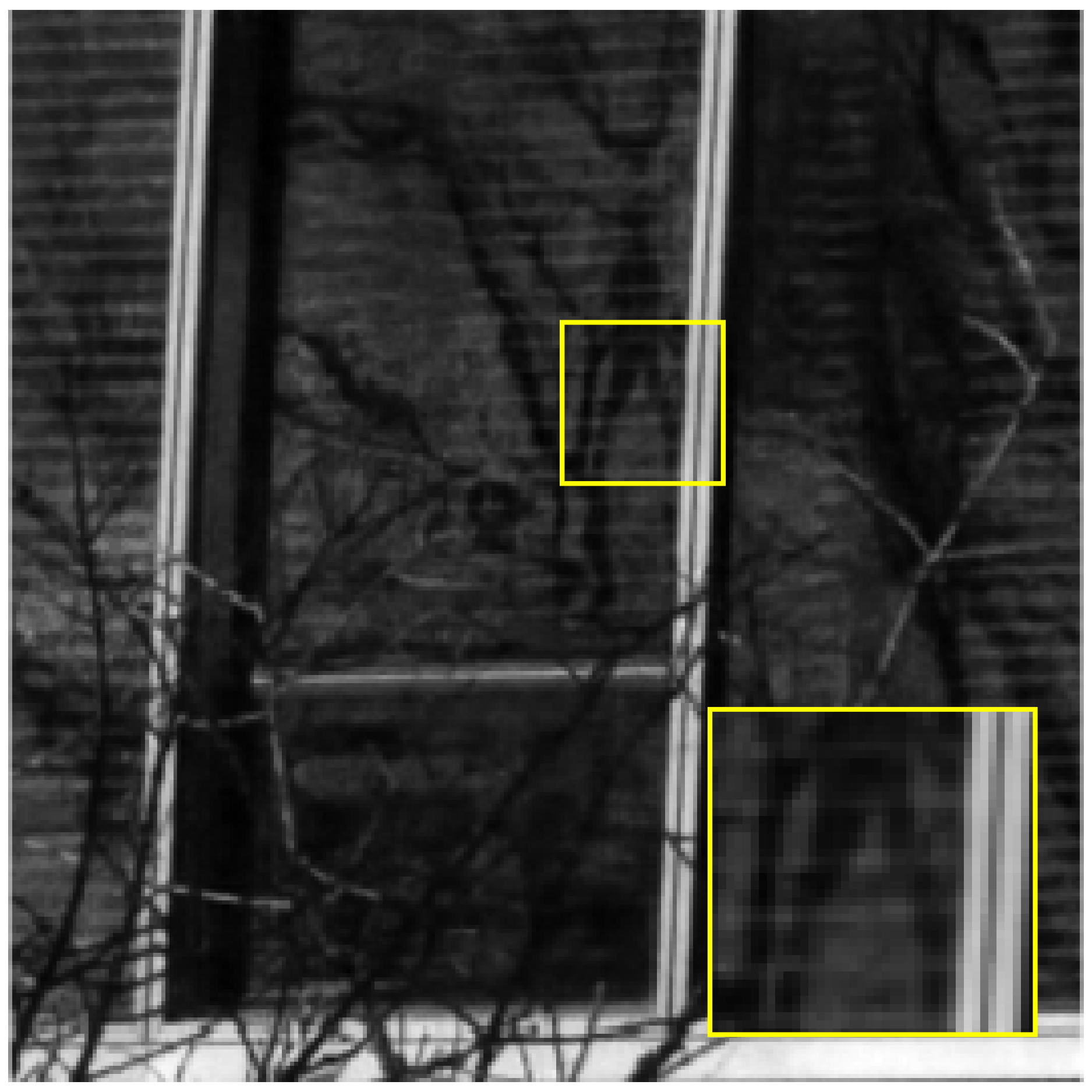} &
\includegraphics[width=0.132\textwidth]{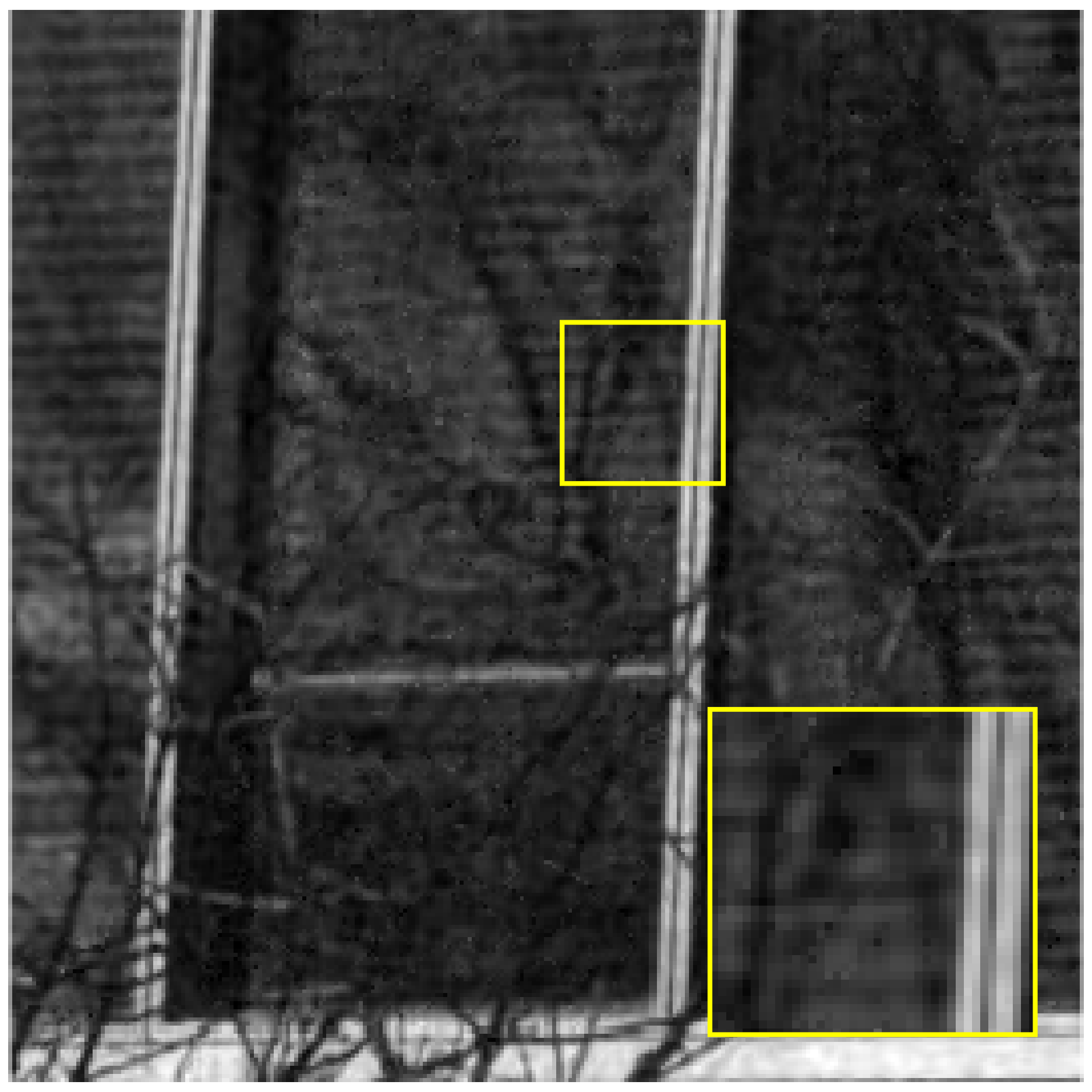} &
\includegraphics[width=0.132\textwidth]{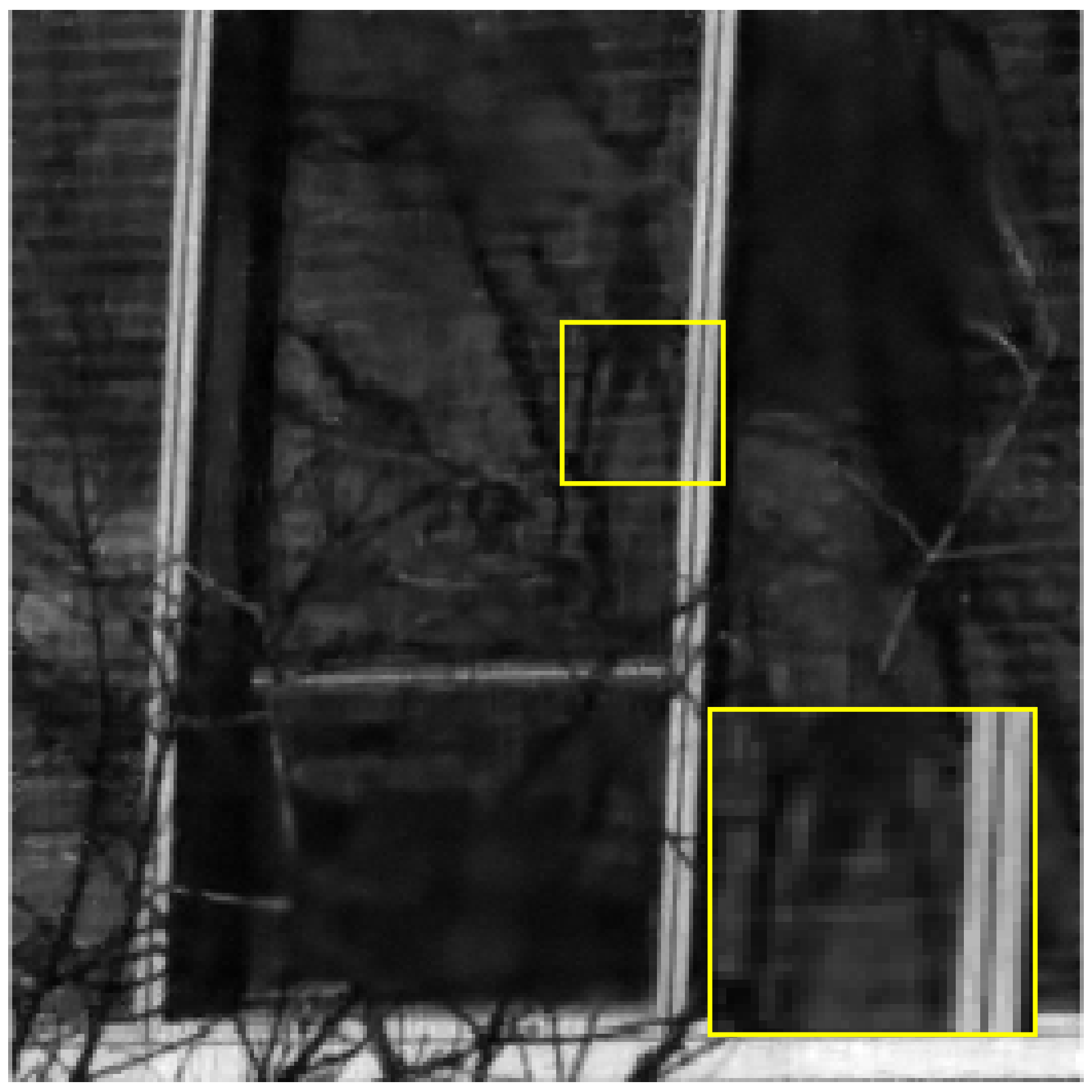} &
\includegraphics[width=0.132\textwidth]{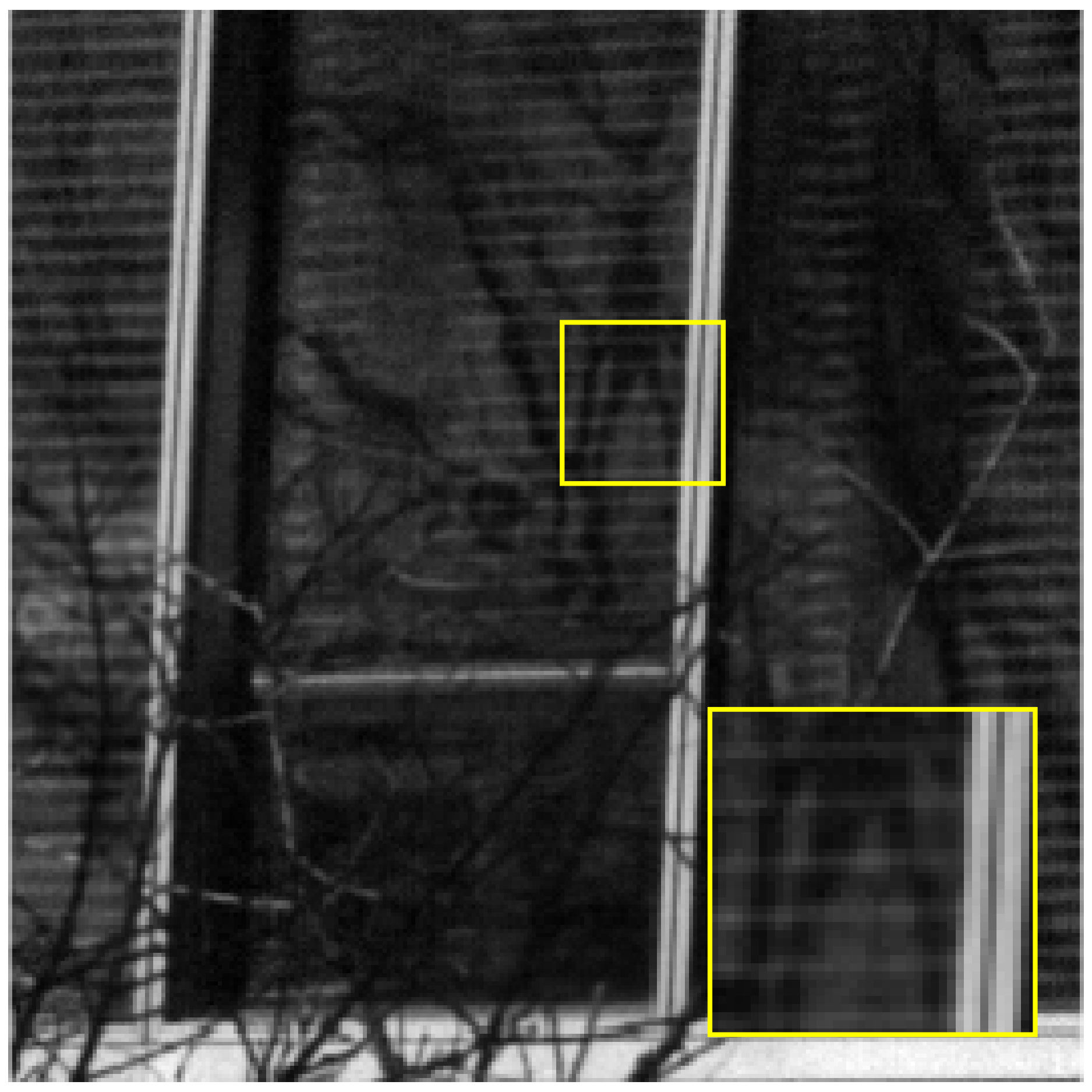} &
\includegraphics[width=0.132\textwidth]{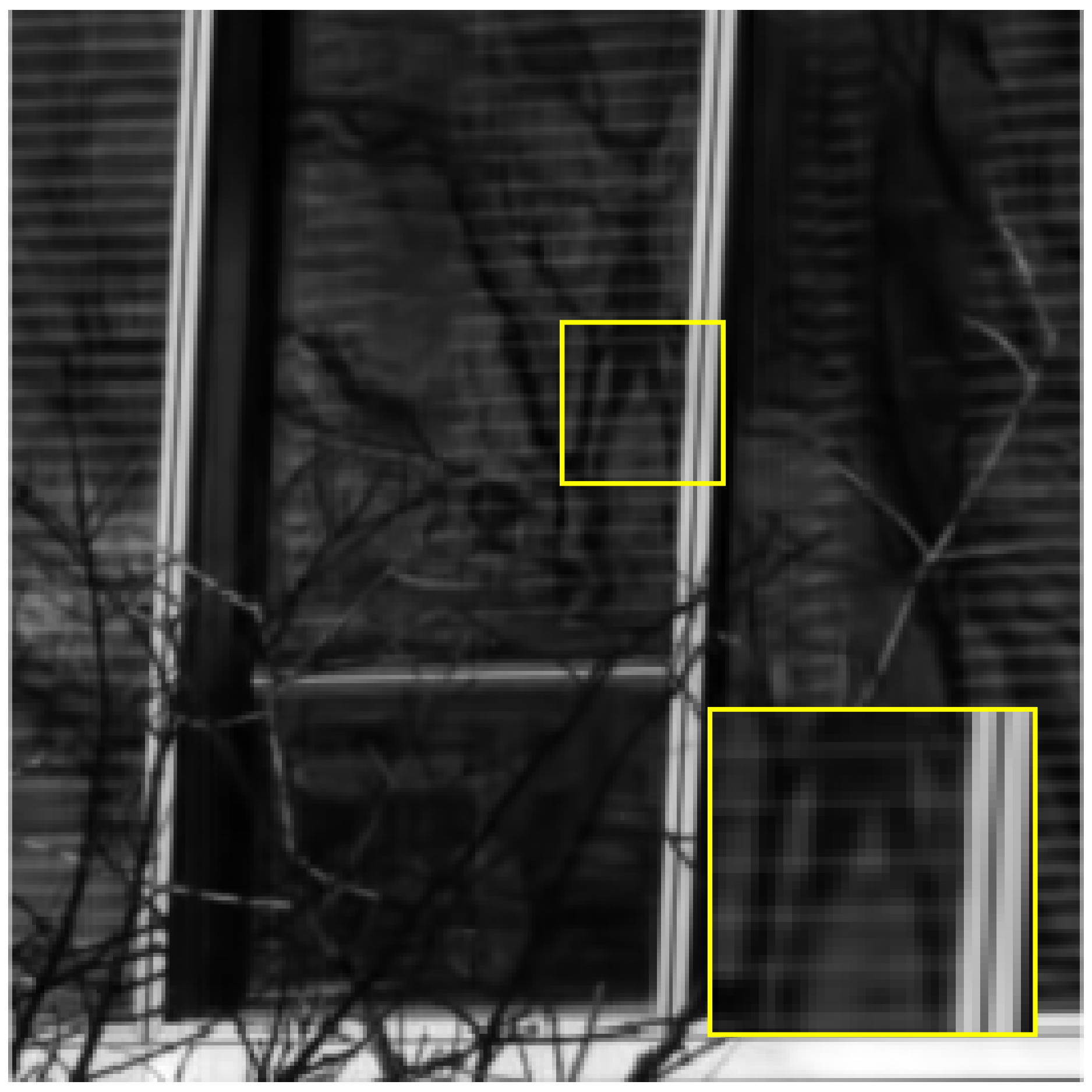} &
\includegraphics[width=0.132\textwidth]{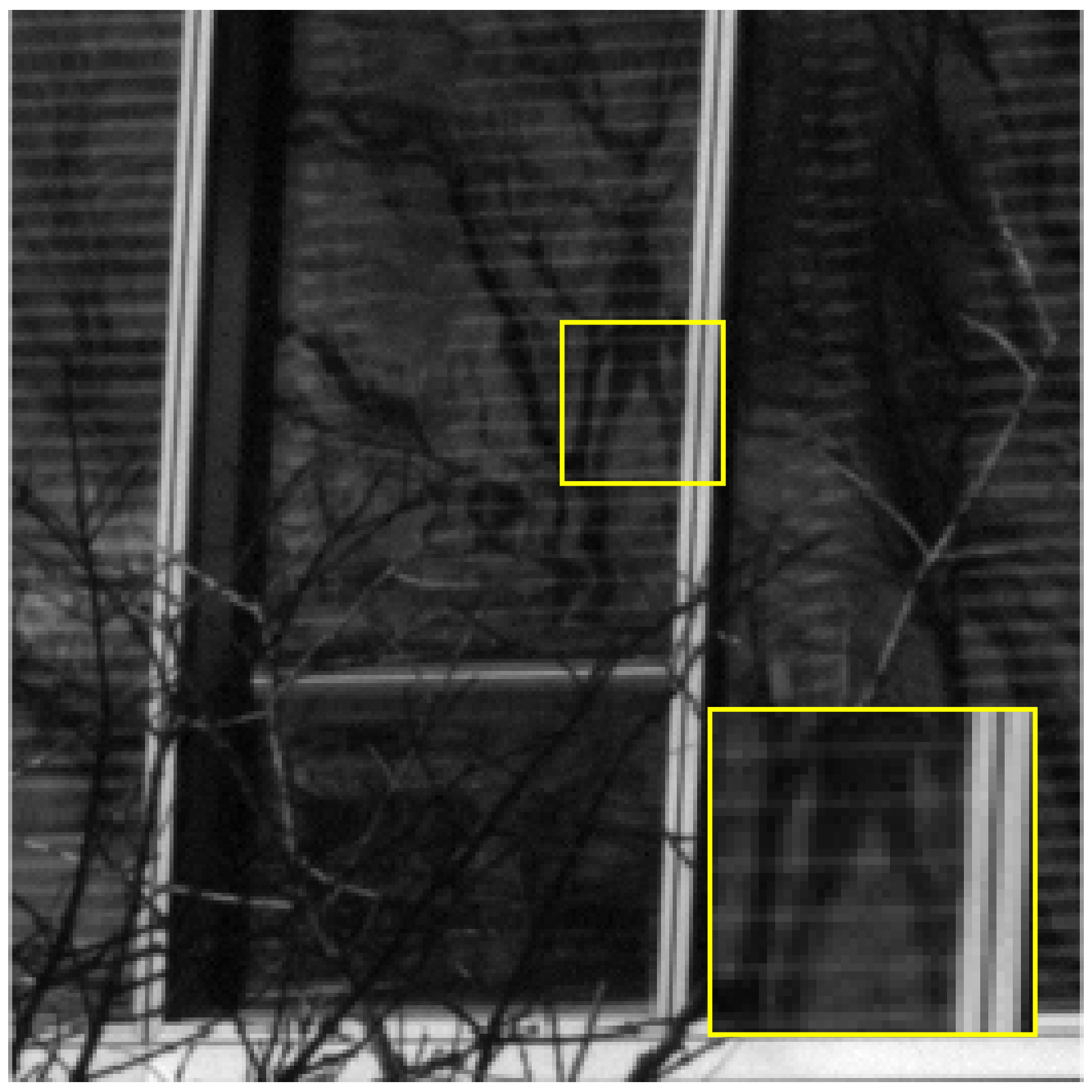} \\
{\scriptsize Noisy} & {\scriptsize SERT} & {\scriptsize DDS2M} & {\scriptsize HIR-DIFF} & {\scriptsize Flex-DLD} & {\scriptsize FastHyMix} & {\scriptsize FSD-AG\textsuperscript{2}S} \\
\end{tabular}
\endgroup
\caption{Visual comparison on Case 5 of Harvard (band 23). Yellow boxes mark the enlarged region.}
\label{fig:harvard_case5}
\end{figure*}

\begin{table*}[!t]
\begingroup
\centering
\caption{Quantitative comparison on Houston. The best and second-best results are highlighted in bold and underlined, respectively.}
\label{tab:houston_cases_0_5}
\footnotesize
\setlength{\tabcolsep}{2pt}
\begin{tabular}{@{}l*{18}{w{c}{21pt}}@{}}
\toprule
Method & \multicolumn{3}{c}{Case~0} & \multicolumn{3}{c}{Case~1} &
\multicolumn{3}{c}{Case~2} & \multicolumn{3}{c}{Case~3} &
\multicolumn{3}{c}{Case~4} & \multicolumn{3}{c}{Case~5} \\
\cmidrule(lr){2-4}\cmidrule(lr){5-7}\cmidrule(lr){8-10}
\cmidrule(lr){11-13}\cmidrule(lr){14-16}\cmidrule(lr){17-19}
 & PSNR & SSIM & SAM & PSNR & SSIM & SAM & PSNR & SSIM & SAM
 & PSNR & SSIM & SAM & PSNR & SSIM & SAM & PSNR & SSIM & SAM \\
\midrule
Noisy & 16.48 & 0.25 & 38.05 & 22.83 & 0.43 & 31.40 & 22.13 & 0.42 & 31.70 & 21.39 & 0.40 & 33.44 & 21.32 & 0.39 & 33.88 & 20.59 & 0.39 & 34.01 \\
BM4D & 30.64 & 0.74 & 6.68 & 31.28 & 0.75 & 8.38 & 30.72 & 0.73 & 9.00 & 29.15 & 0.68 & 12.81 & 28.85 & 0.64 & 13.72 & 28.78 & 0.67 & 13.80 \\
LRTDTV & 27.98 & 0.69 & 6.88 & 27.73 & 0.79 & 7.25 & 27.58 & 0.79 & 7.33 & 27.63 & 0.79 & 7.31 & 27.49 & 0.79 & 7.54 & 27.45 & 0.78 & 7.59 \\
KBR & 32.75 & 0.83 & 3.82 & 33.00 & 0.83 & \underline{4.83} & \underline{32.91} & 0.83 & \underline{4.86} & 32.16 & 0.81 & 5.53 & 31.65 & 0.80 & 5.94 & 31.63 & 0.80 & 5.93 \\
NG-Meet & 34.40 & \underline{0.89} & \underline{3.39} & 31.80 & 0.78 & 13.80 & 31.79 & 0.78 & 13.59 & 31.40 & 0.77 & 13.10 & 31.40 & 0.77 & 12.98 & 31.37 & 0.77 & 12.96 \\
PCC-GLR & 27.97 & 0.72 & 8.53 & 30.92 & 0.85 & 7.23 & 30.87 & 0.85 & 7.28 & 30.82 & 0.85 & 7.29 & 30.64 & 0.85 & 7.34 & 30.61 & \underline{0.85} & 7.36 \\
QRNN3D & 27.34 & 0.62 & 12.02 & 29.02 & 0.68 & 9.75 & 28.91 & 0.68 & 9.90 & 28.61 & 0.67 & 10.27 & 28.44 & 0.66 & 10.42 & 28.38 & 0.66 & 10.46 \\
SERT & 30.60 & 0.70 & 6.15 & 31.57 & 0.75 & 5.46 & 31.51 & 0.75 & 5.50 & 30.89 & 0.73 & 5.79 & 30.96 & 0.73 & \underline{5.82} & 30.97 & 0.72 & \underline{5.84} \\
DDS2M & 31.00 & 0.77 & 6.48 & 32.21 & 0.80 & 8.66 & 32.14 & 0.80 & 9.17 & 31.47 & 0.78 & 10.46 & 31.37 & 0.78 & 10.69 & 31.30 & 0.77 & 10.88 \\
HIR-DIFF & 31.21 & 0.83 & 5.68 & 32.85 & \underline{0.87} & 6.09 & 32.77 & \underline{0.87} & 6.11 & 31.81 & \underline{0.85} & 6.86 & 31.86 & \underline{0.85} & 6.69 & 31.85 & 0.85 & 6.67 \\
Flex-DLD & 27.57 & 0.62 & 15.68 & 31.64 & 0.74 & 15.14 & 31.39 & 0.74 & 15.00 & 31.18 & 0.73 & 15.58 & 31.21 & 0.73 & 15.46 & 31.45 & 0.74 & 15.57 \\
FastHyMix & \underline{34.52} & 0.88 & 3.66 & \underline{33.16} & 0.86 & 5.40 & 32.75 & 0.82 & 5.51 & \underline{32.86} & 0.81 & \underline{5.26} & \underline{32.87} & 0.83 & 8.69 & \underline{32.74} & 0.83 & 8.67 \\
\midrule
FSD-AG\textsuperscript{2}S & \textbf{35.78} & \textbf{0.89} & \textbf{3.08} & \textbf{35.96} & \textbf{0.91} & \textbf{3.11} & \textbf{35.76} & \textbf{0.90} & \textbf{3.28} & \textbf{35.22} & \textbf{0.89} & \textbf{4.15} & \textbf{34.86} & \textbf{0.88} & \textbf{4.57} & \textbf{35.31} & \textbf{0.88} & \textbf{4.61} \\
\bottomrule
\end{tabular}\par
\endgroup
\par\vspace{8pt}
\centering
\begingroup
\setlength{\tabcolsep}{1pt}
\begin{tabular}{@{}*{7}{c}@{}}
\includegraphics[width=0.132\textwidth]{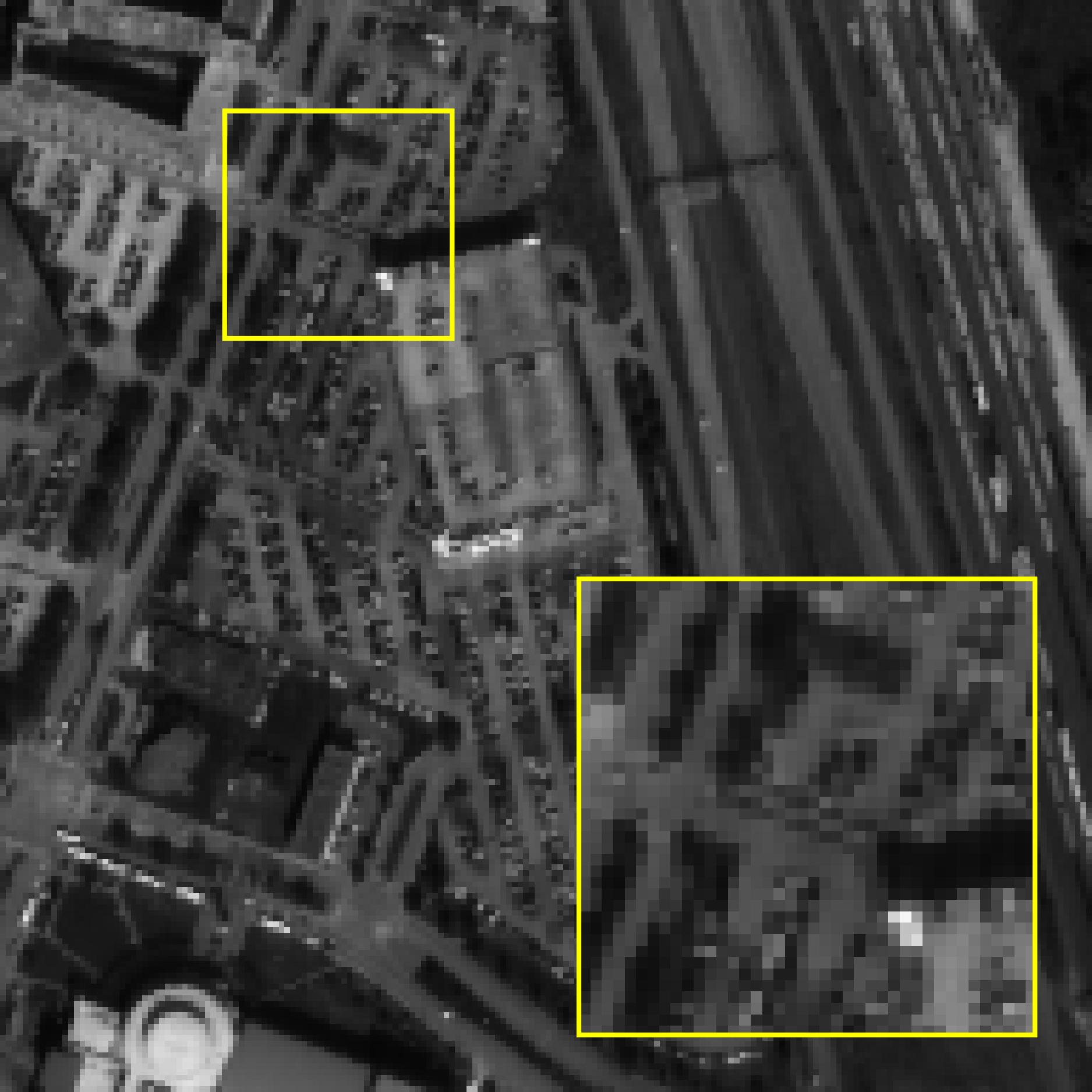} &
\includegraphics[width=0.132\textwidth]{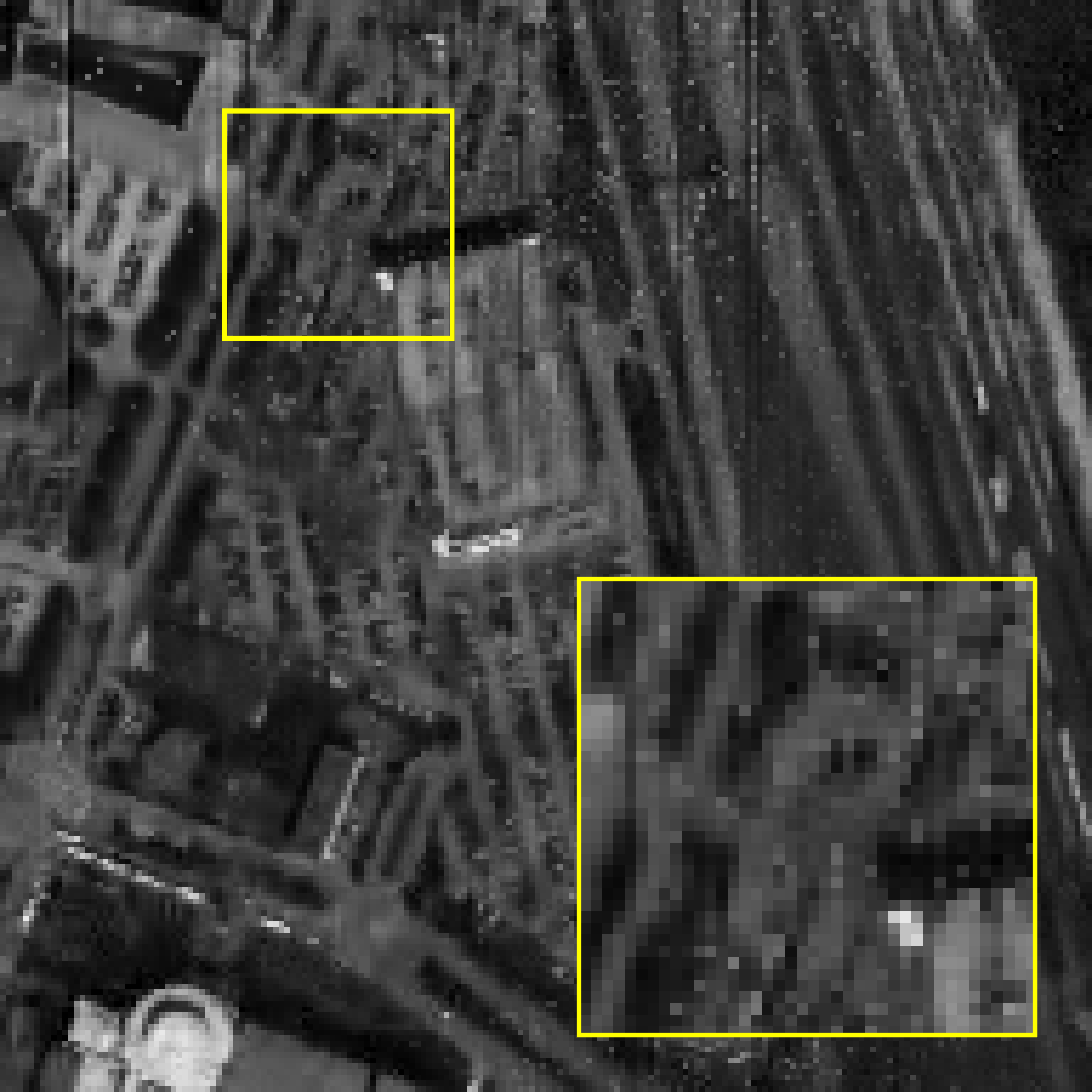} &
\includegraphics[width=0.132\textwidth]{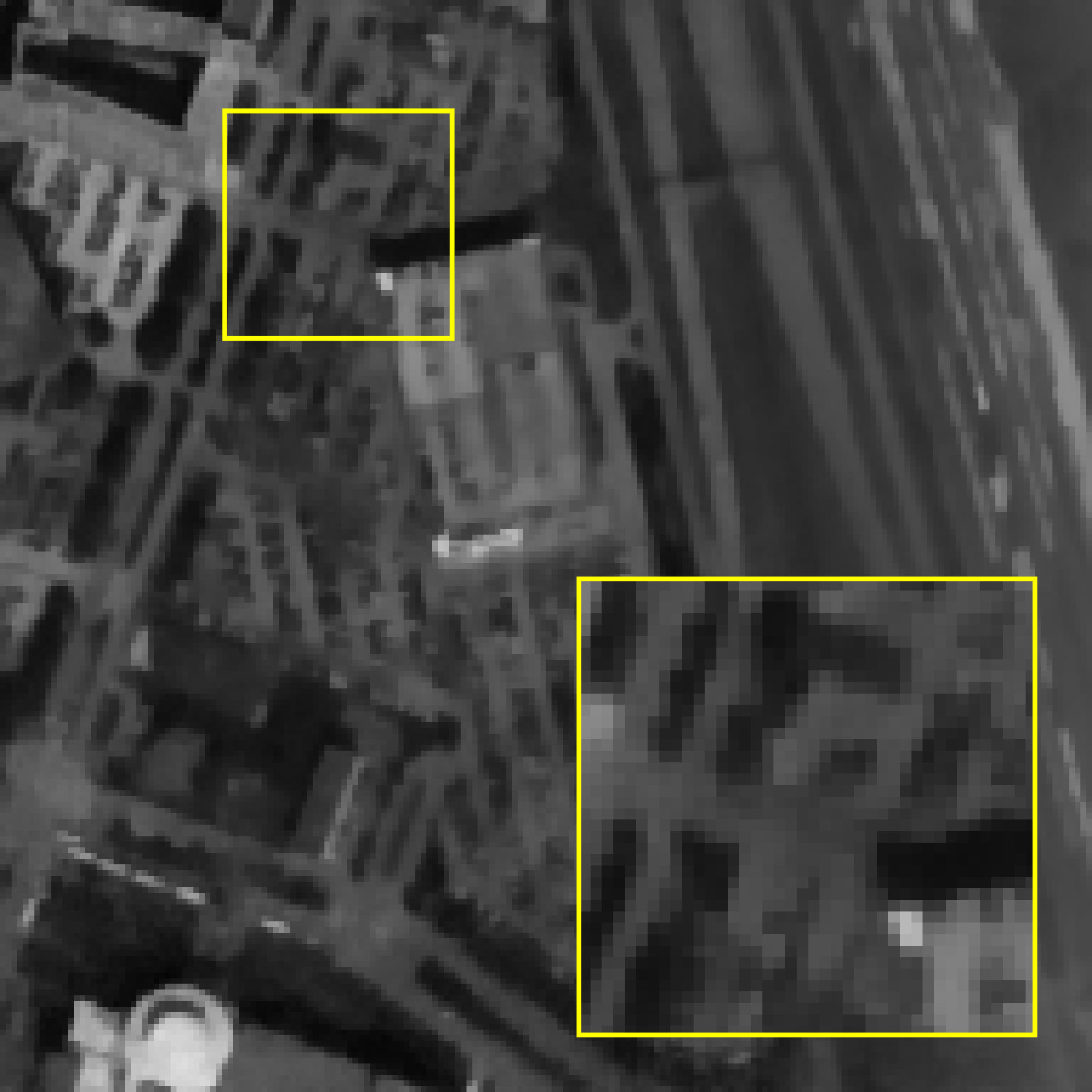} &
\includegraphics[width=0.132\textwidth]{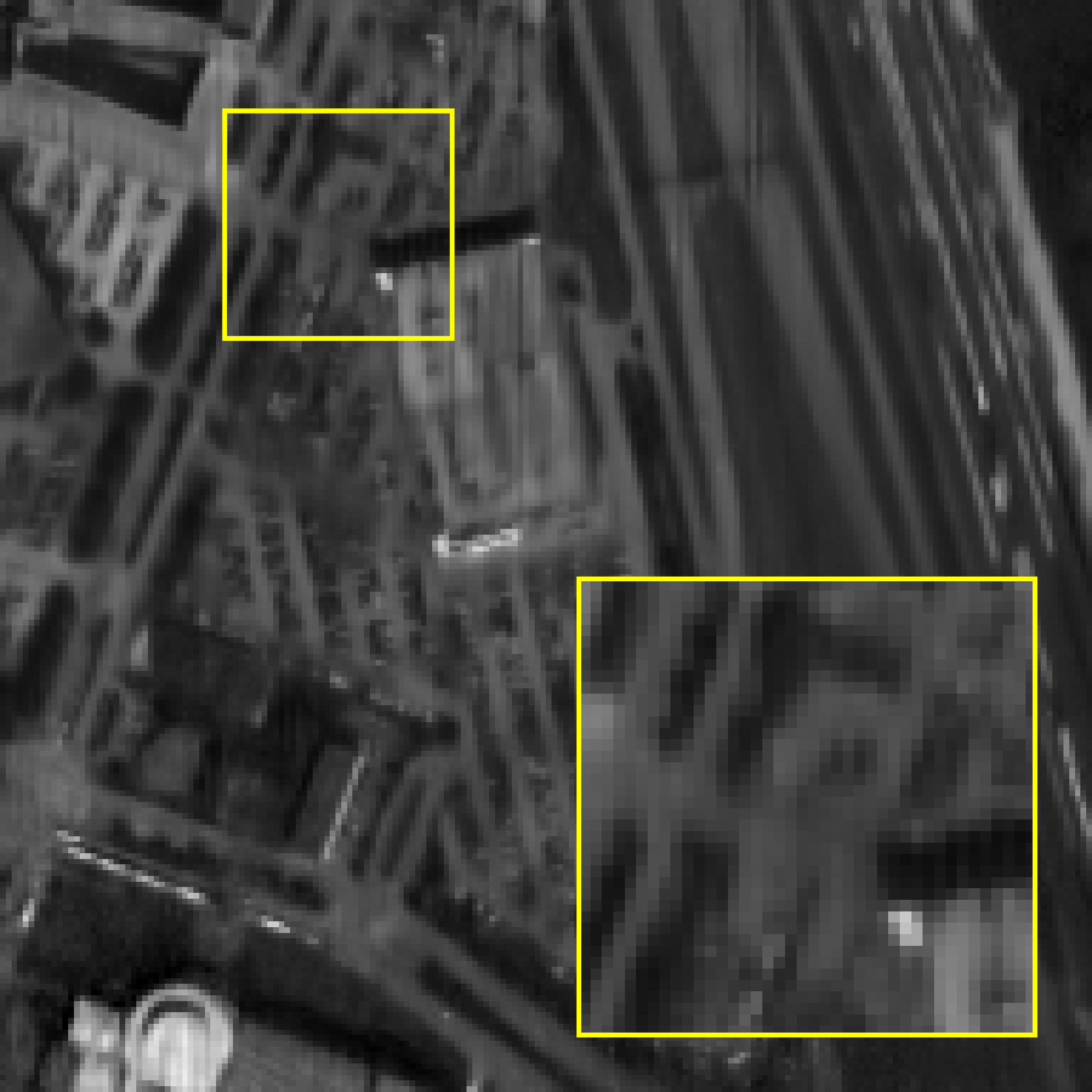} &
\includegraphics[width=0.132\textwidth]{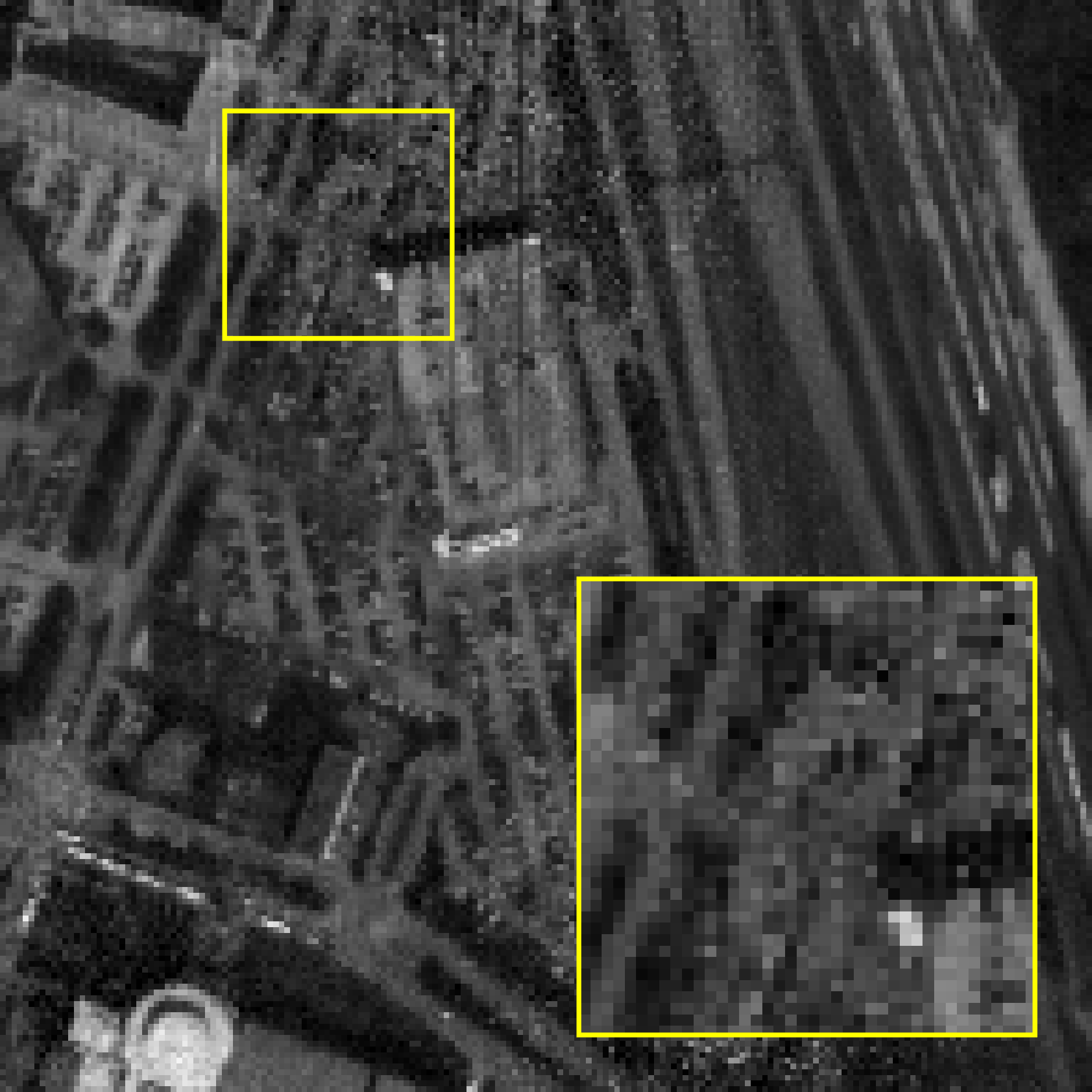} &
\includegraphics[width=0.132\textwidth]{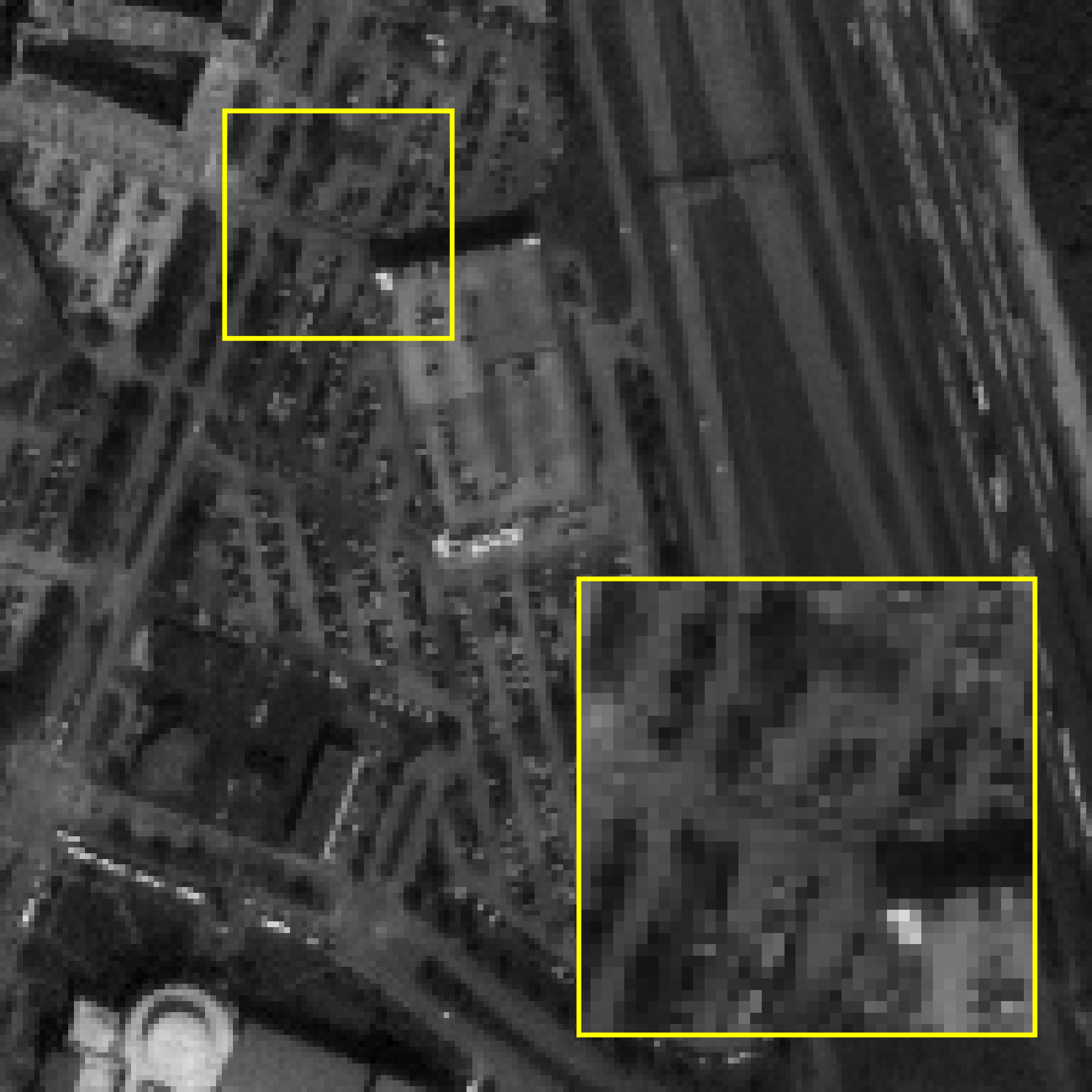} &
\includegraphics[width=0.132\textwidth]{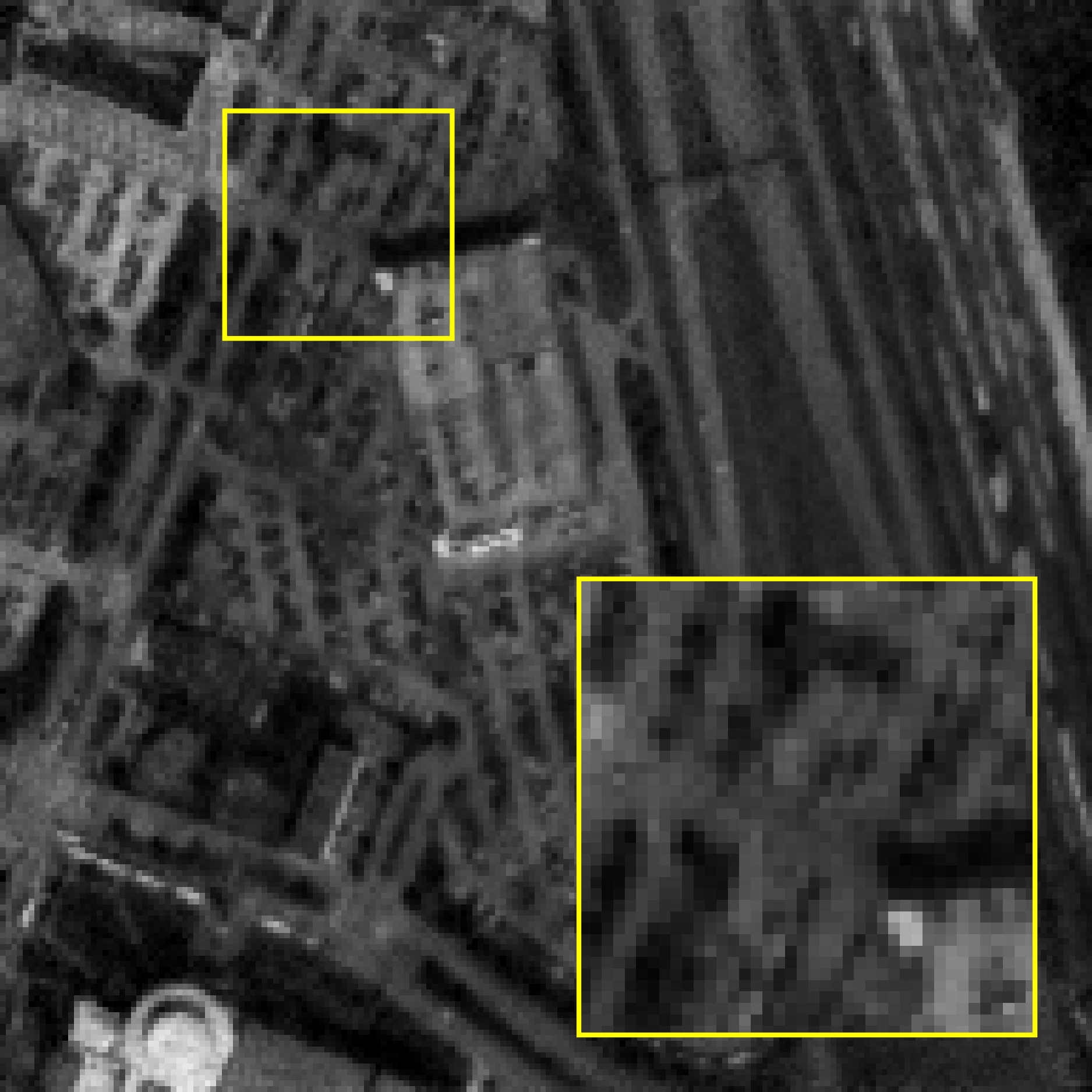} \\
{\scriptsize GT} & {\scriptsize BM4D} & {\scriptsize LRTDTV} & {\scriptsize KBR} & {\scriptsize NG-Meet} & {\scriptsize PCC-GLR} & {\scriptsize QRNN3D} \\[3pt]
\includegraphics[width=0.132\textwidth]{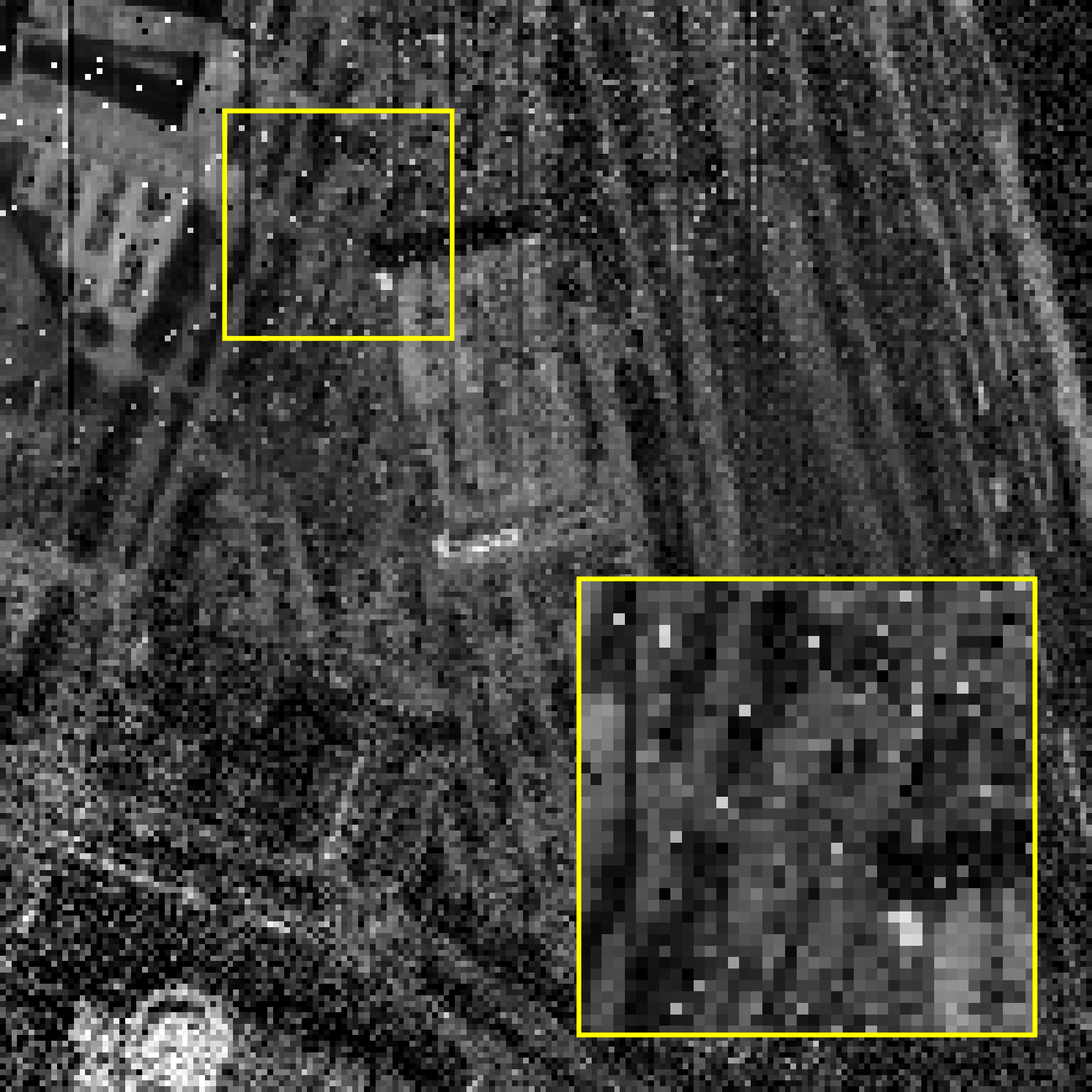} &
\includegraphics[width=0.132\textwidth]{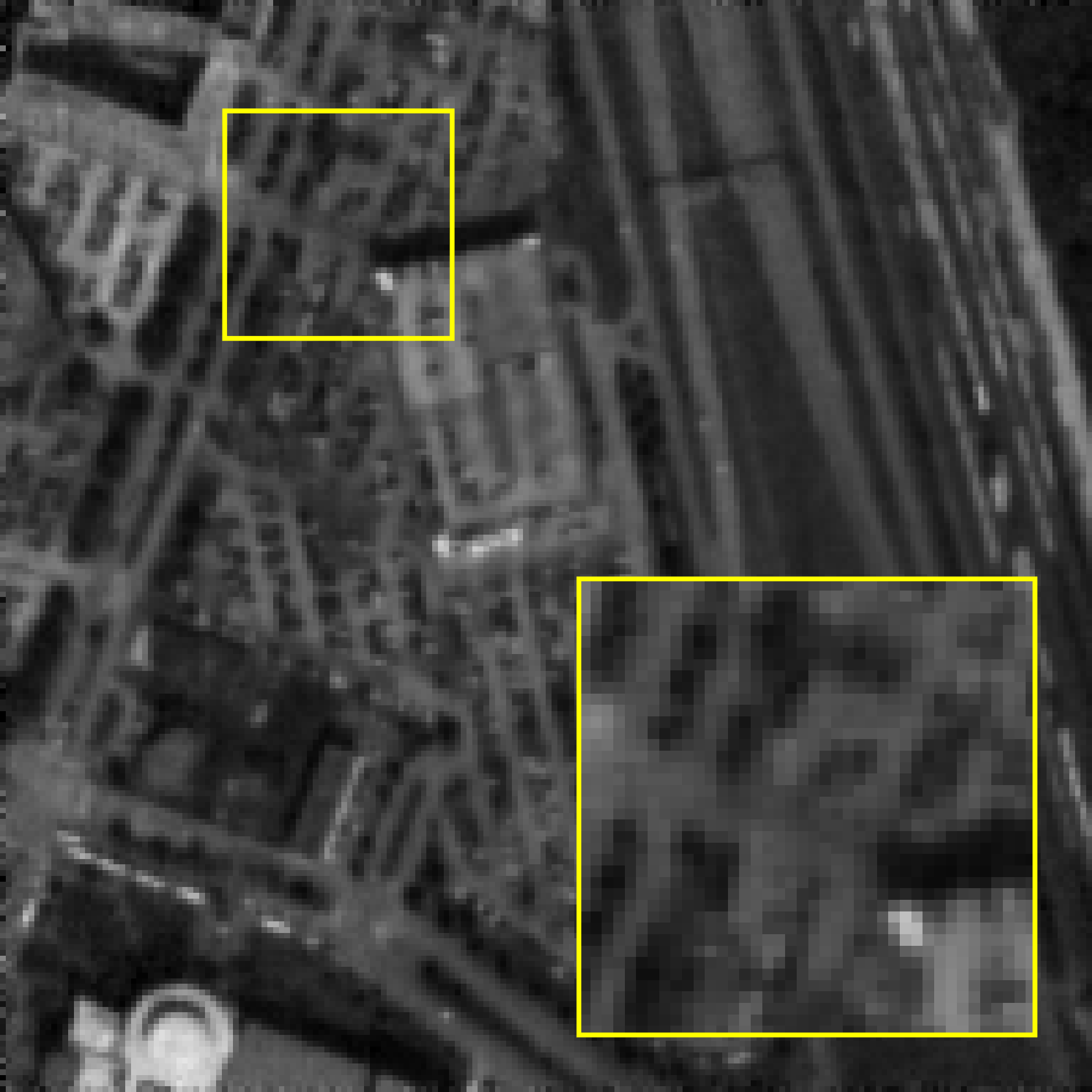} &
\includegraphics[width=0.132\textwidth]{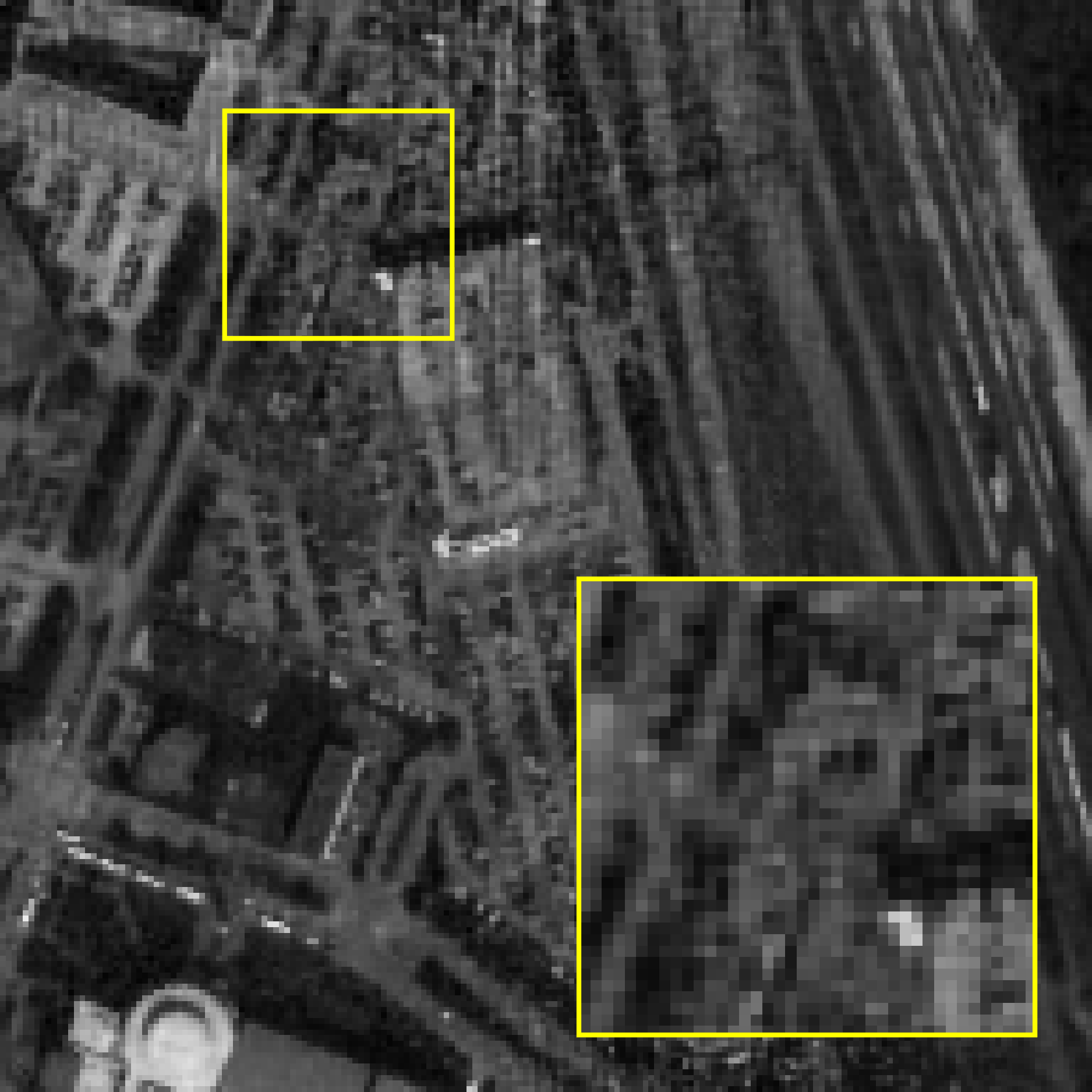} &
\includegraphics[width=0.132\textwidth]{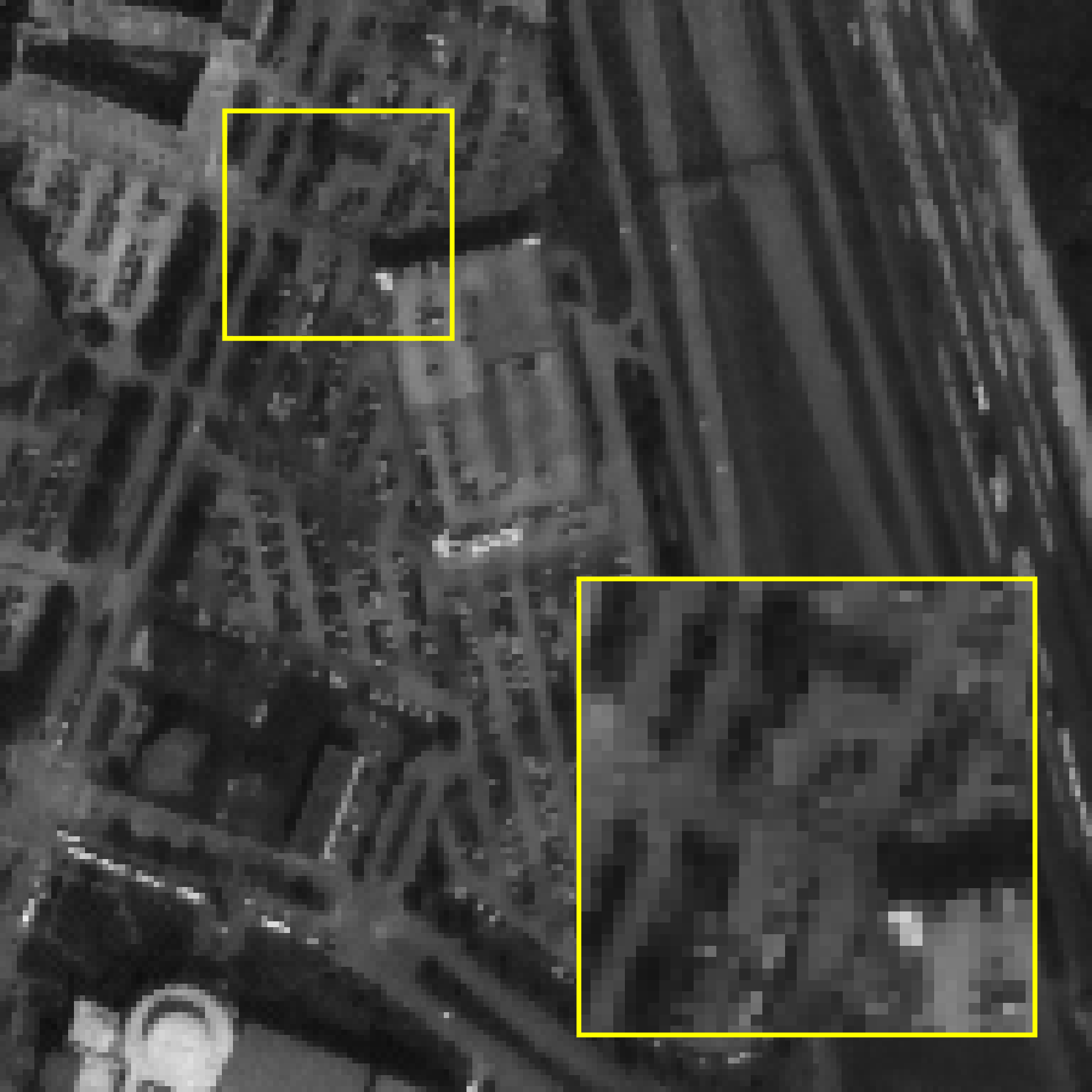} &
\includegraphics[width=0.132\textwidth]{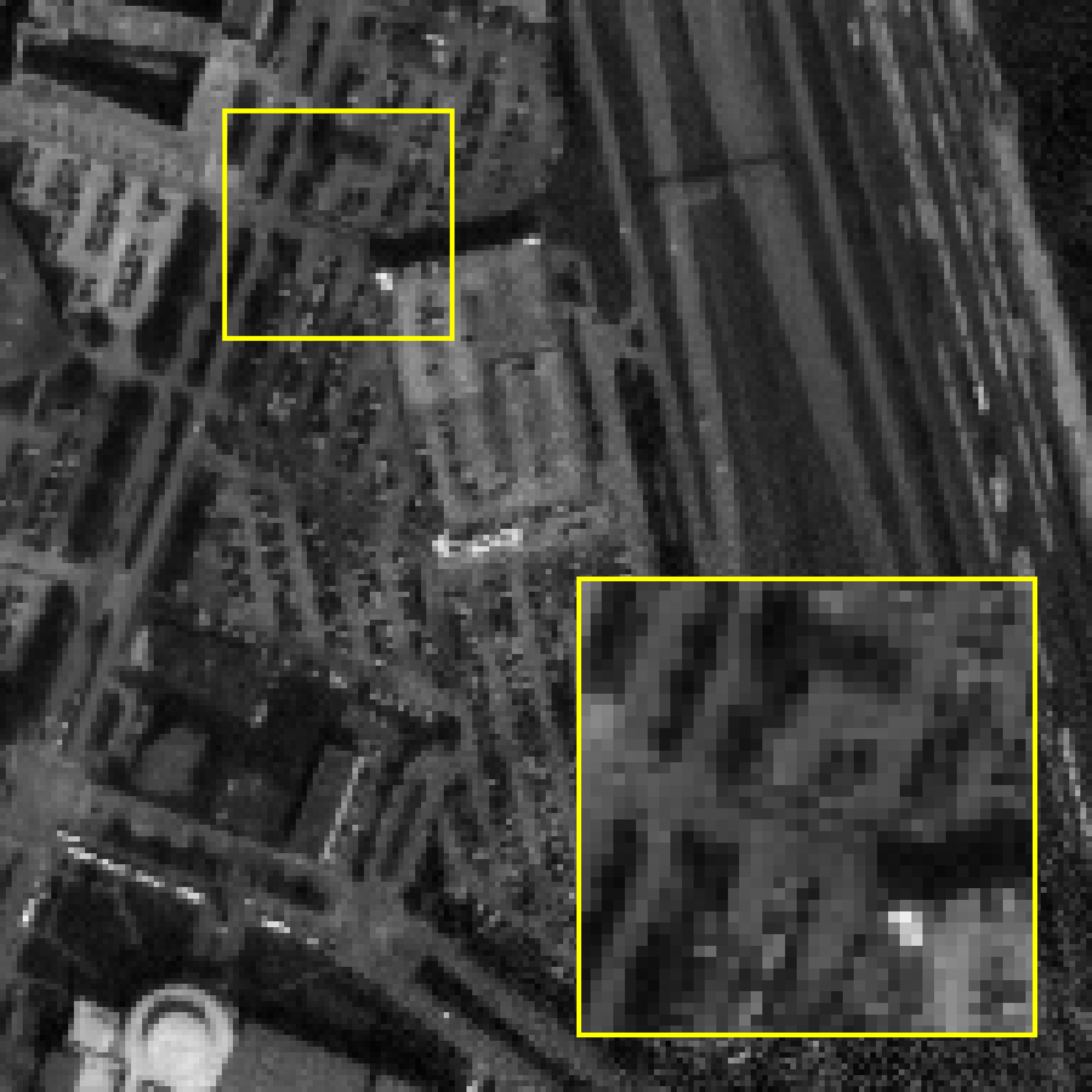} &
\includegraphics[width=0.132\textwidth]{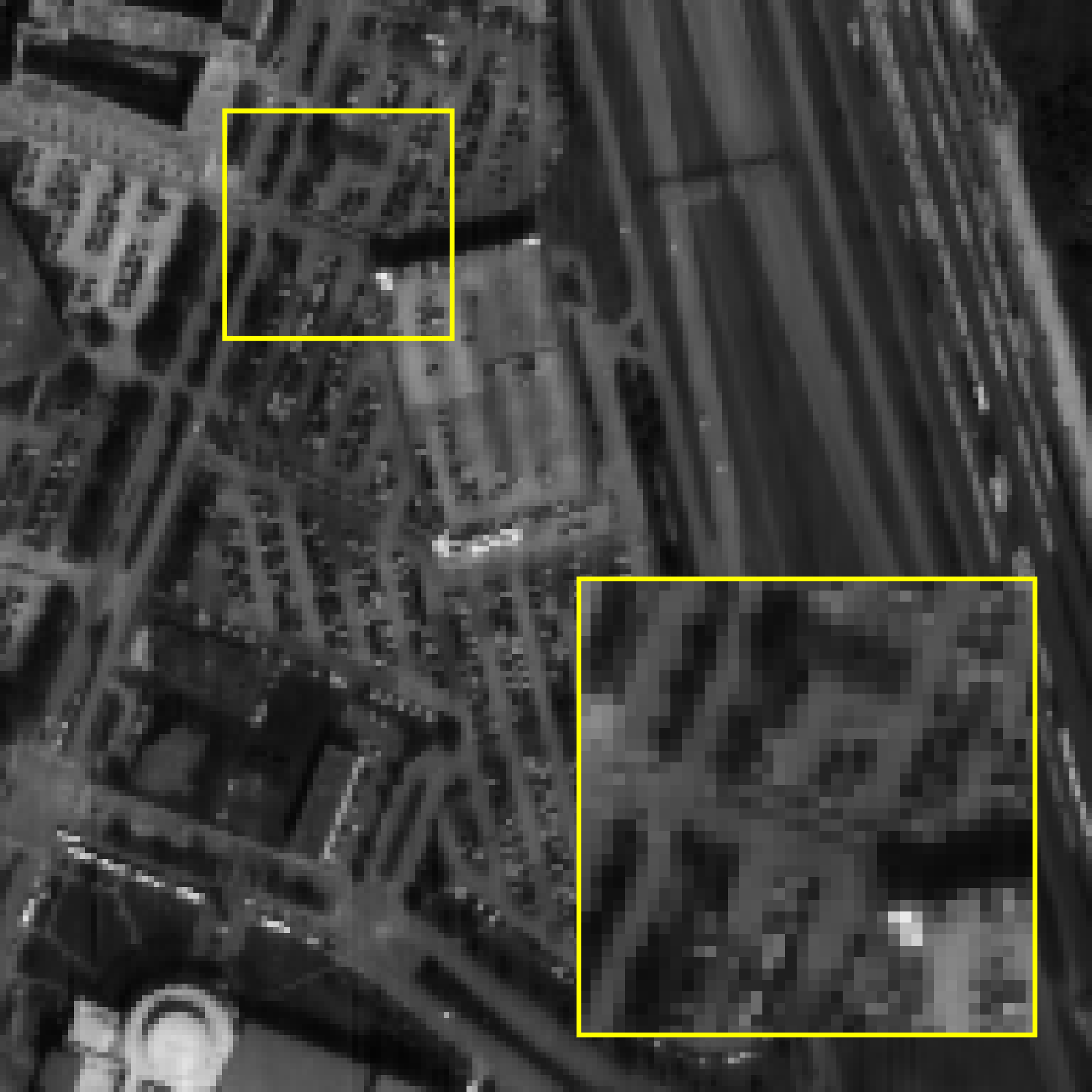} &
\includegraphics[width=0.132\textwidth]{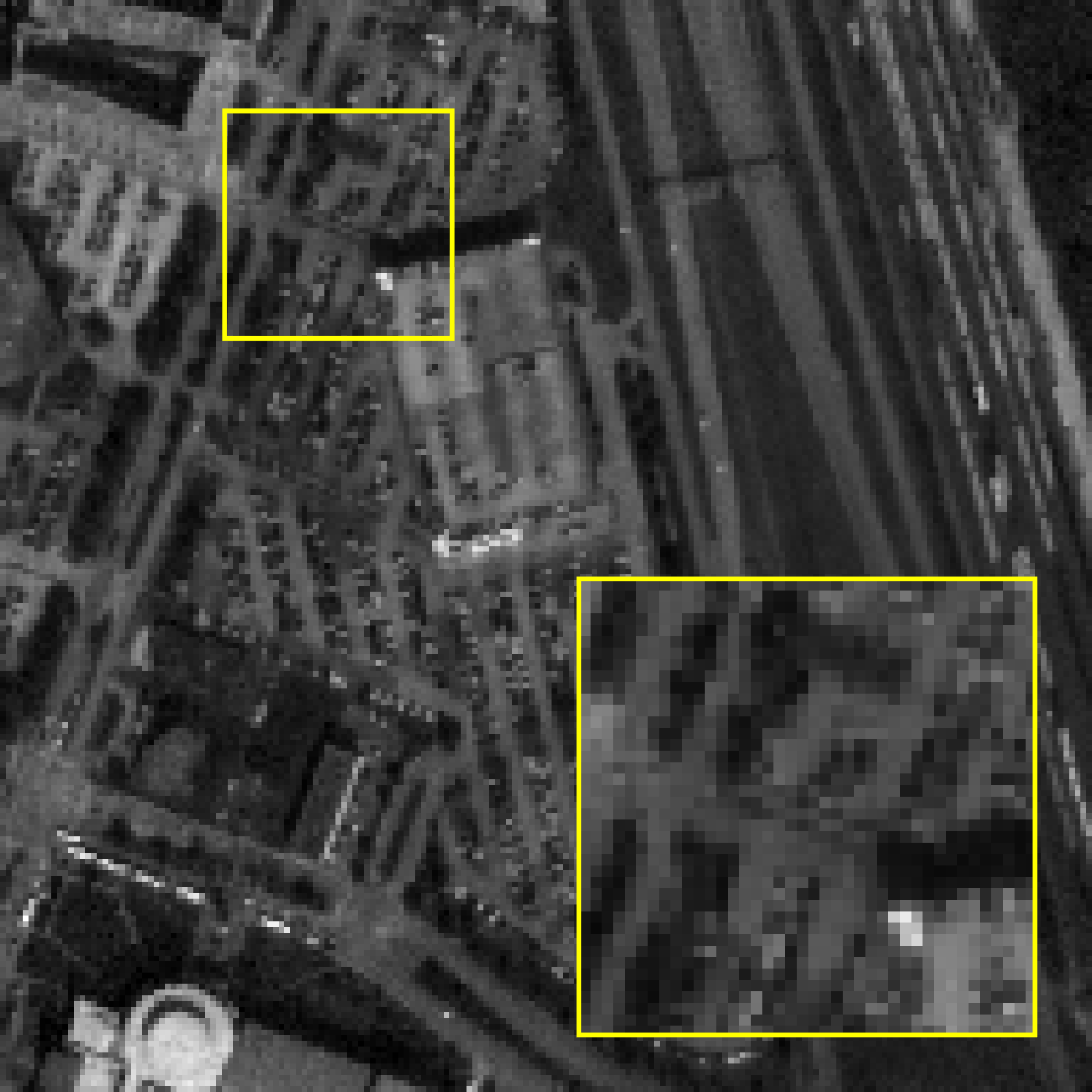} \\
{\scriptsize Noisy} & {\scriptsize SERT} & {\scriptsize DDS2M} & {\scriptsize HIR-DIFF} & {\scriptsize Flex-DLD} & {\scriptsize FastHyMix} & {\scriptsize FSD-AG\textsuperscript{2}S} \\
\end{tabular}
\endgroup
\captionof{figure}{Visual comparison on Case 5 of Houston (band 20). Yellow boxes mark the enlarged region.}
\label{fig:houston_case5}
\end{table*}

Quantitative results are reported in Tables~\ref{tab:harvard_cases_0_5} and \ref{tab:houston_cases_0_5} to compare all considered methods on the Harvard and Houston datasets under six noise cases, respectively. The learning-based methods QRNN3D and SERT can undoubtedly achieve fast denoising because the computational burden is transferred to the training phase. However, they are both revealed unstable generalization. Specifically, simulated noises that are added to training and testing datasets, are of random intensity and location, which might be the inducement for poor generalization of QRNN3D to both testing datasets. For SERT, competitive performance on Harvard but significant degradation on Houston in which more complex texture is covered, is generated. Comprehensively, modeling-based methods are demonstrated with stable restoration effect, although the best one KBR is inferior to SERT when processing Harvard. Since the characterization ability of handcrafted priors is possibly insufficient, the performance weakness is shown for them when compared with modeling-learning-based methods. For example, FastHyMix is superior to KBR, especially for complex noise cases, where the former is the best except our FSD-AG\textsuperscript{2}S among modeling-learning-based methods, while the latter is the best among modeling-based methods.

As to the proposed FSD-AG\textsuperscript{2}S, almost the best metrics are generated on both datasets under all noise cases. For
	instance, its PSNR, SAM averaged over the six cases of Harvard, individually are 38.71 dB, 4.18, which is better than those (38.23 dB, 4.84) of the second-best method SERT. More apparently, FSD-AG\textsuperscript{2}S produces average PSNR and SAM of 35.48 dB and 3.80 on Houston, respectively. Corresponding performance gains of 2.33 dB and 1.35 are acquired compared to the second-best metrics which are generated by FastHyMix and KBR, respectively, of 33.15 dB and 5.15. It is worth noting that DDS2M and HIR-DIFF also perform subspace-based diffusion denoising, but they are not as excellent as the proposed FSD-AG\textsuperscript{2}S. In terms of the possible cause, no handcrafted regularizer is integrated by DDS2M while no denoising strategy is executed on subspace by HIR-DIFF. Hence, our frequency-specialized diffusion and adaptive group sparsity regularizer what integrated into FSD-AG\textsuperscript{2}S in a PnP way, are demonstrated with effectiveness and superiority to HSI restoration.

For the further qualitative comparison, denoising results on Harvard and Houston are illustrated in Figs.~\ref{fig:harvard_case5} and \ref{fig:houston_case5}, respectively. Modeling-based methods show noise residue (BM4D and NG-Meet) and image over-smoothness (LRTDTV, KBR and PCC-GLR) of different degrees. Despite the support of deep nets, noise is processed incompletely by QRNN3D, while fine structure is restored insufficiently by SERT. Among modeling-learning-based methods, FastHyMix performs relatively well towards noise removal and texture restoration. Nevertheless, fine texture is restored by the proposed FSD-AG\textsuperscript{2}S. Meanwhile, negligible noise can be observed from its results. These visual phenomena further show the superiority of our method.

\subsubsection{Experiments on real dataset}

\begin{figure*}[!t]
\centering
\begingroup
\scriptsize
\setlength{\tabcolsep}{0.5pt}
\begin{tabular}{@{}*{12}{c}@{}}
\includegraphics[width=0.081\textwidth]{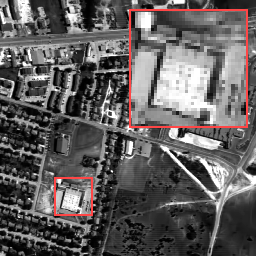} &
\includegraphics[width=0.081\textwidth]{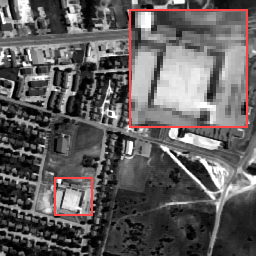} &
\includegraphics[width=0.081\textwidth]{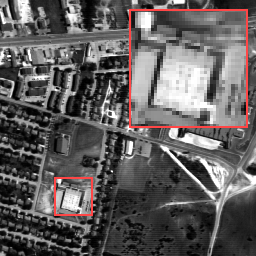} &
\includegraphics[width=0.081\textwidth]{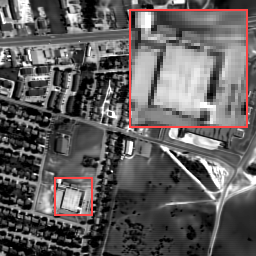} &
\includegraphics[width=0.081\textwidth]{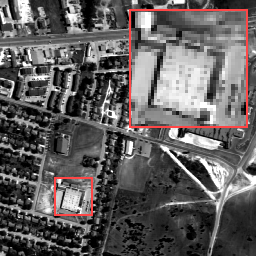} &
\includegraphics[width=0.081\textwidth]{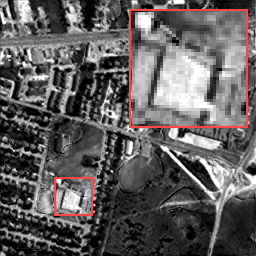} &
\includegraphics[width=0.081\textwidth]{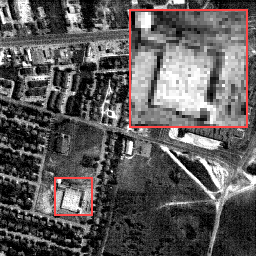} &
\includegraphics[width=0.081\textwidth]{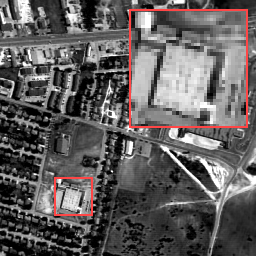} &
\includegraphics[width=0.081\textwidth]{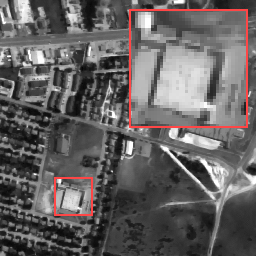} &
\includegraphics[width=0.081\textwidth]{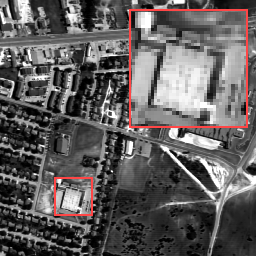} &
\includegraphics[width=0.081\textwidth]{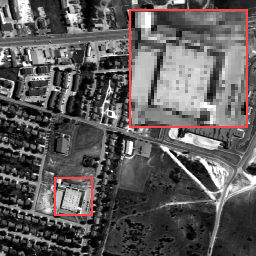} &
\includegraphics[width=0.081\textwidth]{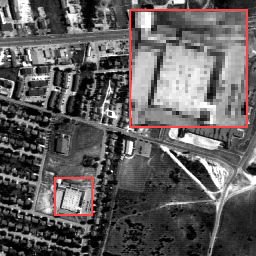} \\
\includegraphics[width=0.081\textwidth]{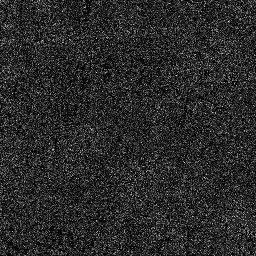} &
\includegraphics[width=0.081\textwidth]{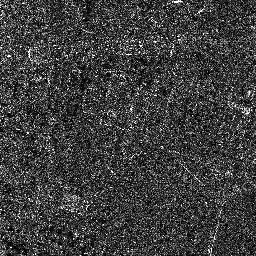} &
\includegraphics[width=0.081\textwidth]{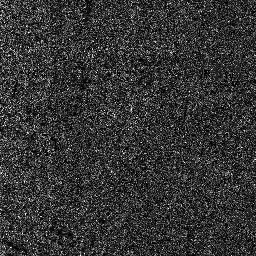} &
\includegraphics[width=0.081\textwidth]{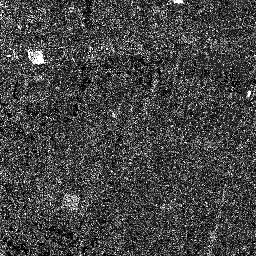} &
\includegraphics[width=0.081\textwidth]{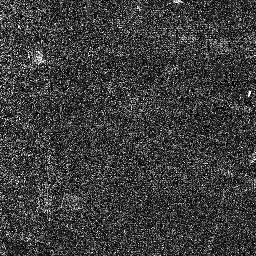} &
\includegraphics[width=0.081\textwidth]{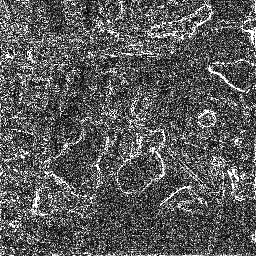} &
\includegraphics[width=0.081\textwidth]{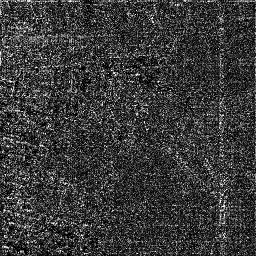} &
\includegraphics[width=0.081\textwidth]{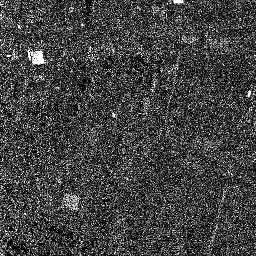} &
\includegraphics[width=0.081\textwidth]{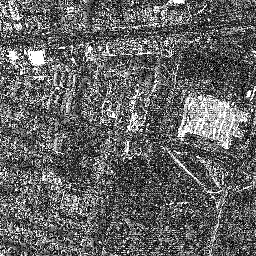} &
\includegraphics[width=0.081\textwidth]{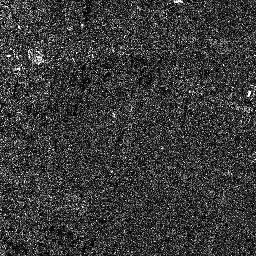} &
\includegraphics[width=0.081\textwidth]{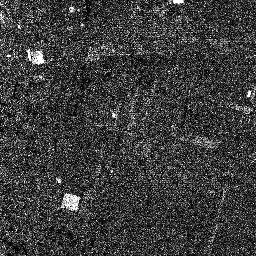} &
\includegraphics[width=0.081\textwidth]{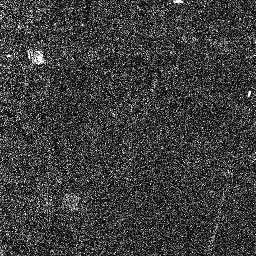} \\
BM4D & LRTDTV & KBR & NG-Meet & PCC-GLR & QRNN3D &
SERT & DDS2M & HIR-DIFF & Flex-DLD & FastHyMix & FSD-AG\textsuperscript{2}S \\
\end{tabular}
\endgroup
\caption{Visual comparison on Urban (band 200), with restored images above their corresponding residual maps.}
\label{fig:urban_real}
\end{figure*}

\begin{table}[!t]
\centering
\caption{Ablation study of frequency-specialized diffusion on Case~5 of Houston. The best results are shown in bold.}
\label{tab:wavelet_ablation}
\footnotesize
\setlength{\tabcolsep}{2pt}
\begin{tabularx}{\columnwidth}{@{}>{\raggedright\arraybackslash}Xccc@{}}
\toprule
Method & PSNR & SSIM & SAM \\
\midrule
Noisy & 20.59 & 0.39 & 34.01 \\
Spatial-based FSD-AG\textsuperscript{2}S & 32.45 & 0.78 & 15.87 \\
db2-based \cite{https://doi.org/10.1002/cpa.3160410705} FSD-AG\textsuperscript{2}S & 30.94 & 0.76 & 5.34 \\
sym2-based \cite{doi:10.1137/1.9781611970104} FSD-AG\textsuperscript{2}S & 31.82 & 0.75 & 5.20 \\
Haar-based FSD-AG\textsuperscript{2}S & \textbf{35.31} & \textbf{0.88} & \textbf{4.61} \\
\bottomrule
\end{tabularx}
\end{table}

In order to compare all considered methods towards practicality, images restored from real-noise Urban are given in Fig.~\ref{fig:urban_real}, and residual maps what the differences between the noisy input and restored images, are displayed simultaneously. Following previous study~\cite{Li_Fu_Zhang_2023}, all deep learning-based methods are trained on the APEX dataset~\cite{SCHAEPMAN2015207} and evaluated on Urban. Visible noise can be found from results of BM4D and SERT. Much noise is effectively suppressed by LRTDTV, NG-Meet, FastHyMix, DDS2M, and HIR-DIFF, but sacrificing many image details. In addition, noticeable artifacts are introduced by QRNN3D. Although relatively clear structures are retained by KBR, Flex-DLD and PCC-GLR, their fine textures appear less distinct than those recovered by FSD-AG\textsuperscript{2}S. Overall, our method provides a favorable balance between noise removal and structure preservation for the real-noise image.

\subsection{Ablation Study}

\subsubsection{wavelet transform}

Different frequency decompositions could be produced by different wavelet transforms, then resulting in different diffusion priors for denoising. Although prior studies have demonstrated the effectiveness of Haar wavelets for image restoration~\cite{8575273,10420512}, it is further quantitatively compared with db2 and sym2. Denoising metrics are listed in Table~\ref{tab:wavelet_ablation} to compare diffusion effect in spatial domain, and db2, sym2, and Haar wavelet domains. The best metrics are achieved by Haar-based DWT, which is then applied in the proposed method.

\subsubsection{Subspace regularizer}

\begin{figure}[!t]
	\centering
	\includegraphics[width=\columnwidth]{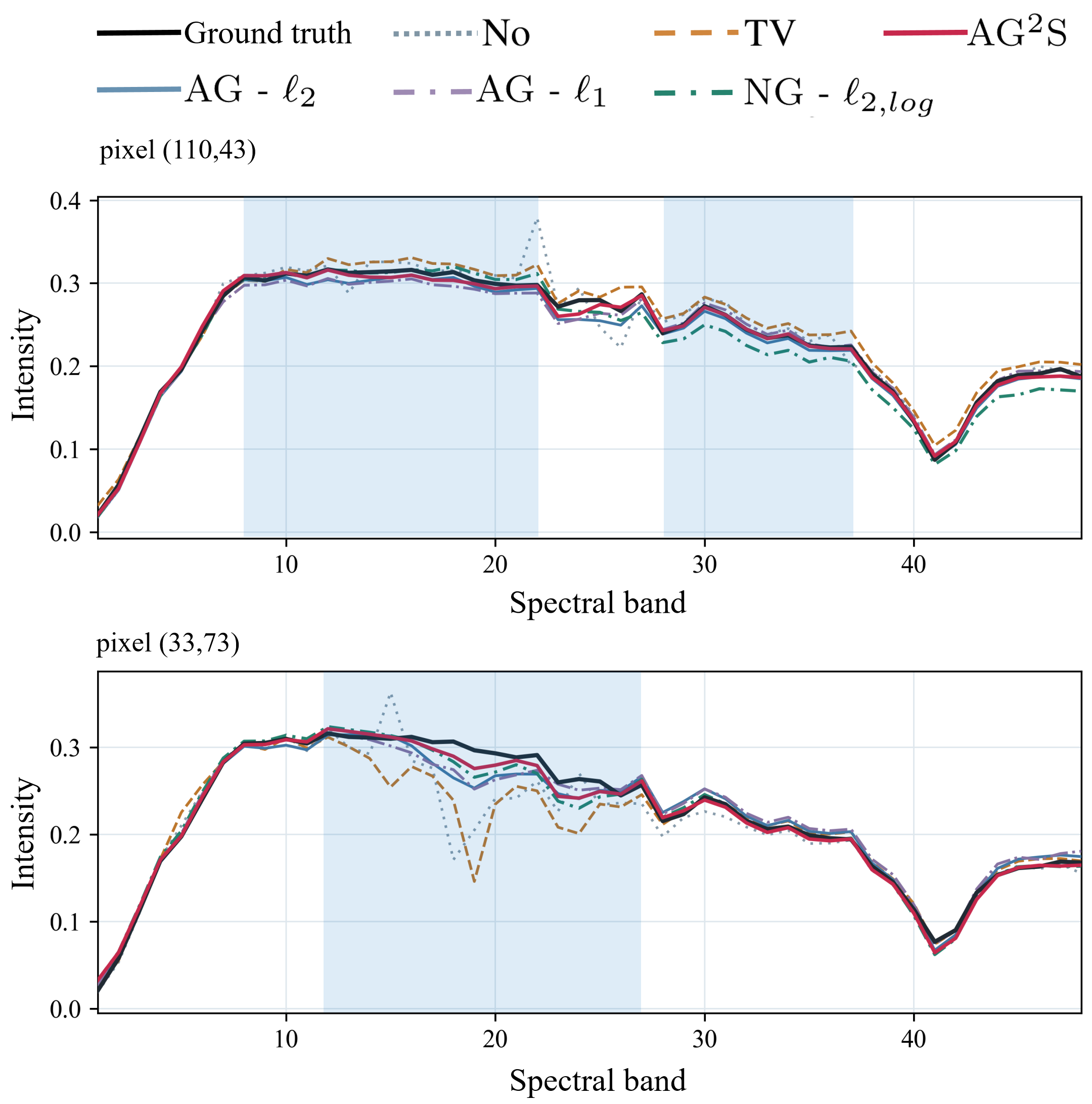}
	\caption{Spectrums at pixels $(110,43)$ and
		$(33,73)$ on Houston Case~5.}
	\label{fig:e_prior_visual}
\end{figure}

In order to demonstrate effectiveness and superiority for the proposed subspace regularizer, FSD-AG\textsuperscript{2}S is compared to its variants of which the native subspace regularizer is replaced by no subspace regularization, TV strategy~\cite{9989343}, the proposed adaptive graph with either an $\ell_1$ penalty~\cite{9834326} ($\mathrm{AG}$-$\ell_1$) or an $\ell_2$ penalty~\cite{10115319} ($\mathrm{AG}$-$\ell_2$), or a graph constructed from neighbour index-depended graph with the $\ell_{2,\log}$ penalty ($\mathrm{NG}$-$\ell_{2,\log}$). For convenience, AG\textsuperscript{2}S denotes the adaptive graph group sparsity regularizer. As shown in Table~\ref{tab:e_prior_ablation}, all regularized configurations, including TV, better metrics are obtained with all regularized configurations, including TV, than with the variant no subspace regularization, demonstrating the benefit of subspace denoising. With the same $\ell_{2,\log}$ penalty, $\mathrm{AG^{2}S}$ outperforms $\mathrm{NG}$-$\ell_{2,\log}$, supporting the effectiveness of the proposed adaptive graph construction. Under the same adaptive graph construction rule, $\mathrm{AG^{2}S}$ outperforms both $\mathrm{AG}$-$\ell_1$ and $\mathrm{AG}$-$\ell_2$, supporting the effectiveness of the $\ell_{2,\log}$ group sparsity penalty. In addition, two representative spectrums are presented in Fig.~\ref{fig:e_prior_visual} for a visual comparison. Spectral curves produced by $\mathrm{AG^{2}S}$ are much closer to the ground truth, particularly within the blue highlighted intervals. Thus, the superiority of our $\mathrm{AG^{2}S}$ is further demonstrated.

\begin{table}[!t]
	\centering
	\caption{Ablation study for the subspace regularizer on Case~5 of Houston. The best results are shown in bold.}
	\label{tab:e_prior_ablation}
	\footnotesize
	\setlength{\tabcolsep}{2pt}
	\begin{tabular*}{\columnwidth}{@{\extracolsep{\fill}}l*{6}{c}@{}}
		\toprule
		Metric & No & TV & $\mathrm{AG}$-$\ell_1$ & $\mathrm{AG}$-$\ell_2$ & $\mathrm{NG}$-$\ell_{2,log}$ & $\mathrm{AG^{2}S}$ \\
		\midrule
		PSNR & 31.10 & 33.40 & 34.87 & 34.52 & 35.01 & \textbf{35.31} \\
		SAM & 7.34 & 5.10 & 4.68 & 4.93 & 4.78 & \textbf{4.61} \\
		\bottomrule
	\end{tabular*}
\end{table}

\subsection{Computational efficiency}

\begin{table}[!t]
\centering
\caption{Running time (s) of iterative denoising methods. The shortest and second-shortest times for each dataset are shown in bold and underlined, respectively.}
\label{tab:runtime_comparison}
\footnotesize
\begin{tabularx}{\columnwidth}{@{}>{\raggedright\arraybackslash}Xrrr@{}}
\toprule
& \multicolumn{2}{c}{Simulated noise (Case~5)} & \multicolumn{1}{c}{Real noise} \\
\cmidrule(lr){2-3}\cmidrule(lr){4-4}
Method & Harvard & Houston & Urban \\
\midrule
LRTDTV & 21.46 & 7.29 & 125.35 \\
KBR & 166.04 & 29.56 & 1417.46 \\
NG-Meet & 44.33 & 15.59 & 74.10 \\
PCC-GLR & 23.25 & 5.33 & 42.92 \\
DDS2M & 3567.81 & 2890.40 & 13595.08 \\
HIR-DIFF & \underline{3.67} & \underline{2.99} & \underline{8.68} \\
Flex-DLD & 1204.49 & 865.86 & 1353.29 \\
FSD-AG\textsuperscript{2}S & \textbf{2.46} & \textbf{1.66} & \textbf{5.97} \\
\bottomrule
\end{tabularx}
\end{table}
To fairly evaluate the computational efficiency of the proposed FSD-AG\textsuperscript{2}S, its runtime is compared with those of the other iterative methods listed in Table~\ref{tab:runtime_comparison}. Network optimization for DDS2M and Flex-DLD is performed during iterative denoising rather than training phase, so their running time is relatively longer. Since part of complex explicit computation is substituted by trained nets, HIR-DIFF and the proposed FSD-AG\textsuperscript{2}S are much faster than modeling-based methods including LRTDTV, KBR, NG-Meet, and PCC-GLR. However, HIR-DIFF is less efficient than the proposed FSD-AG\textsuperscript{2}S, possibly because of its computational cost when executing the inverse subspace decomposition iteratively for guided diffusion.

\section{Conclusion}
In this paper, a novel restoration framework co-regularized by parallel frequency-specialized diffusion and adaptive graph $\ell_{2, log}$ minimization, was proposed for HSI denoising. Given the inter-frequency difference inherent in noisy coefficient, a frequency-specialized diffusion model was designed to perform frequency-specialized diffusion on all wavelet components in parallel. An adaptive graph $\ell_{2, log}$ regularizer was further proposed to denoise subspace using group sparsity of its inter-row difference calculated via its Pearson-based adaptive graph. The final restoration model was schemed by incorporating parallel frequency-specialized diffusion and adaptive graph $\ell_{2, log}$ regularizer in a PnP way, which was further effectively and fastly optimized in an alternating iterative method. Experimental analysis on both simulated and real data demonstrated that the proposed FSD-AG\textsuperscript{2}S outperformed over ten state-of-the-art methods in terms of image preservation, mixed noise removal, and computation efficiency.

\FloatBarrier
\bibliographystyle{IEEEtran}
\bibliography{references}

\clearpage
\input{supplement}

\end{document}

%% file: supplement.tex
\twocolumn[{\centering\Large Supplementary Material\par\vspace{1em}}]
\graphicspath{{Figures/}}
\setcounter{figure}{0}
\setcounter{table}{0}
\setcounter{equation}{0}
\setcounter{section}{0}
\renewcommand{\thesection}{S\Roman{section}}
\renewcommand{\thefigure}{S\arabic{figure}}
\renewcommand{\thetable}{S\arabic{table}}
\renewcommand{\theequation}{S\arabic{equation}}

\section{Overview}
This supplement provides experimental settings, parameter values, additional quantitative results and visual comparisons.

\section{Supplementary Experimental Details}
\subsection{Simulated Noise Settings}

Six noise cases were simulated to evaluate denoising robustness under
different combinations of Gaussian and structured or sparse noise. All
hyperspectral images (HSIs) were normalized to $[0,1]$ before corruption.
Cases~0 and~1 were generated using Gaussian noise alone. Cases~2--5 were
generated by successively adding other noise types to Case~1.

\smallskip
\noindent\textbf{Case 0 (i.i.d. Gaussian noise).}
Zero-mean Gaussian noise with standard deviation $\sigma=0.15$ was added
independently to the pixels in each spectral band.

\smallskip
\noindent\textbf{Case 1 (non-i.i.d. Gaussian noise).}
Zero-mean Gaussian noise was added to each band with a band-specific
standard deviation. For spectral band $i$, the standard deviation was
sampled independently as $\sigma_i \sim \mathcal{U}(0,0.2)$.

\smallskip
\noindent\textbf{Case 2 (Gaussian and stripe noise).}
Stripe noise was added to Case~1. A block of ten consecutive spectral
bands was selected at random, and 10--20 stripes were placed at randomly
selected column positions in each band in the block.

\smallskip
\noindent\textbf{Case 3 (Gaussian, impulse, and stripe noise).}
Impulse noise was added to Case~2. For each band affected by impulse
noise, the fraction of corrupted pixels was sampled from $[0,0.1]$.

\smallskip
\noindent\textbf{Case 4 (Gaussian, impulse, stripe, and dead-line noise).}
Dead lines were added to Case~3. In each affected band, 3--8 columns were
selected at random, and all pixels in those columns were set to zero.

\smallskip
\noindent\textbf{Case 5 (Gaussian, impulse, stripe, dead-line, and dead-pixel noise).}
Dead pixels were added to Case~4. A random selection of $0.3\%$ of all
HSI entries was set to zero.

\newpage
\subsection{Parameter settings}
\begin{figure}[!ht]
  \centering
  \begin{minipage}[b]{0.49\columnwidth}
    \centering
    \includegraphics[width=\linewidth]{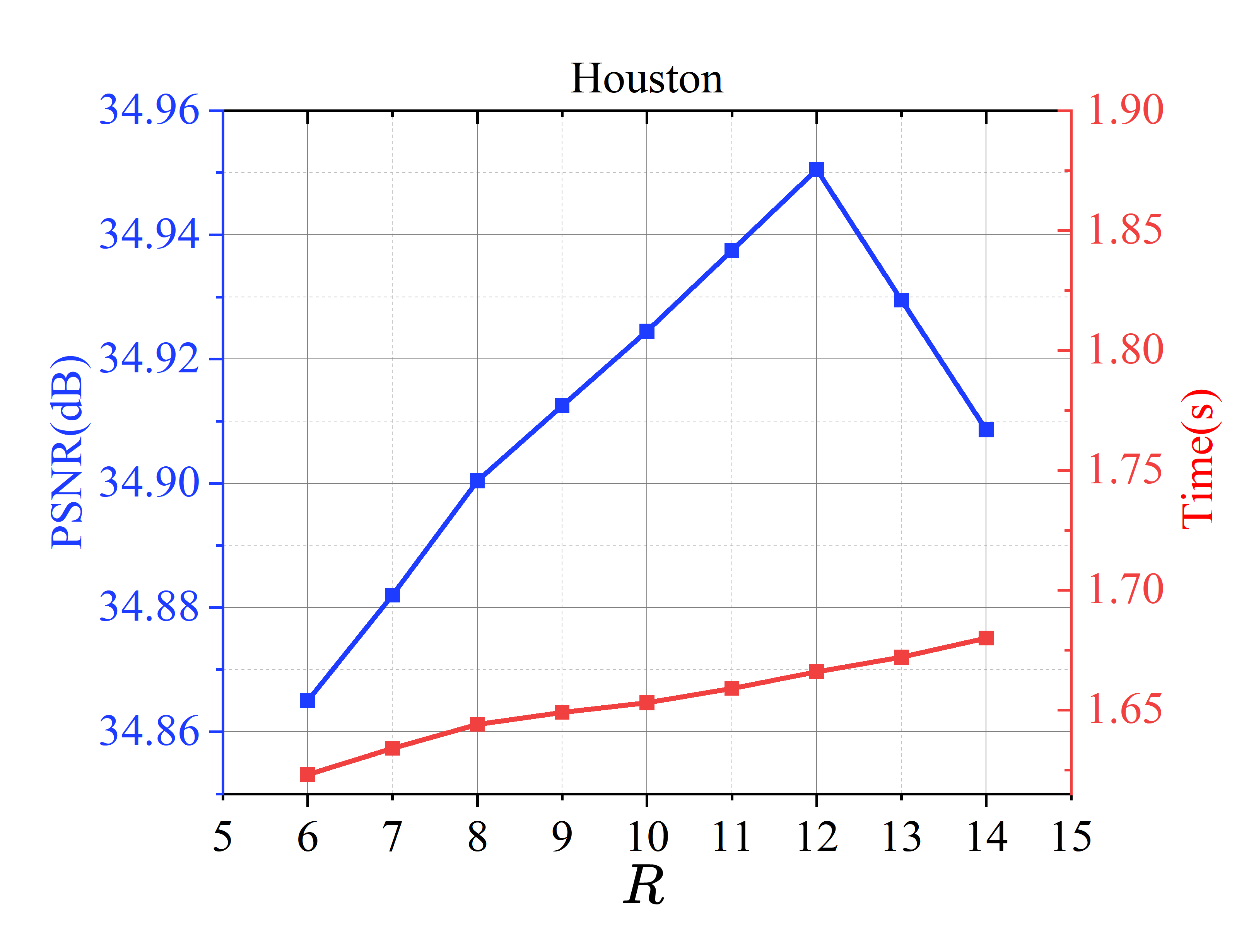}\par
    \footnotesize (a)
  \end{minipage}\hfill
  \begin{minipage}[b]{0.49\columnwidth}
    \centering
    \includegraphics[width=\linewidth]{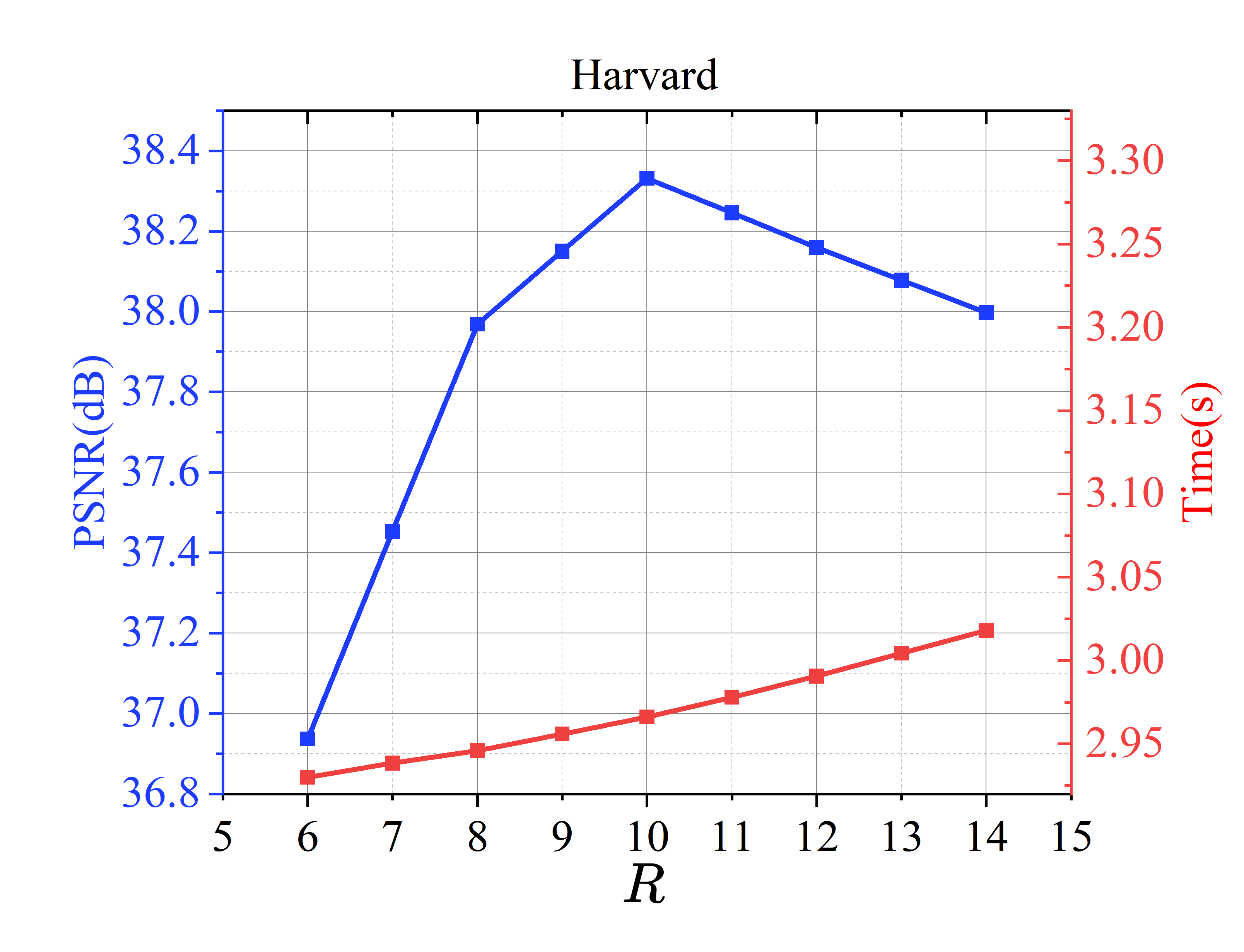}\par
    \footnotesize (b)
  \end{minipage}

  \smallskip
  \includegraphics[width=\columnwidth]{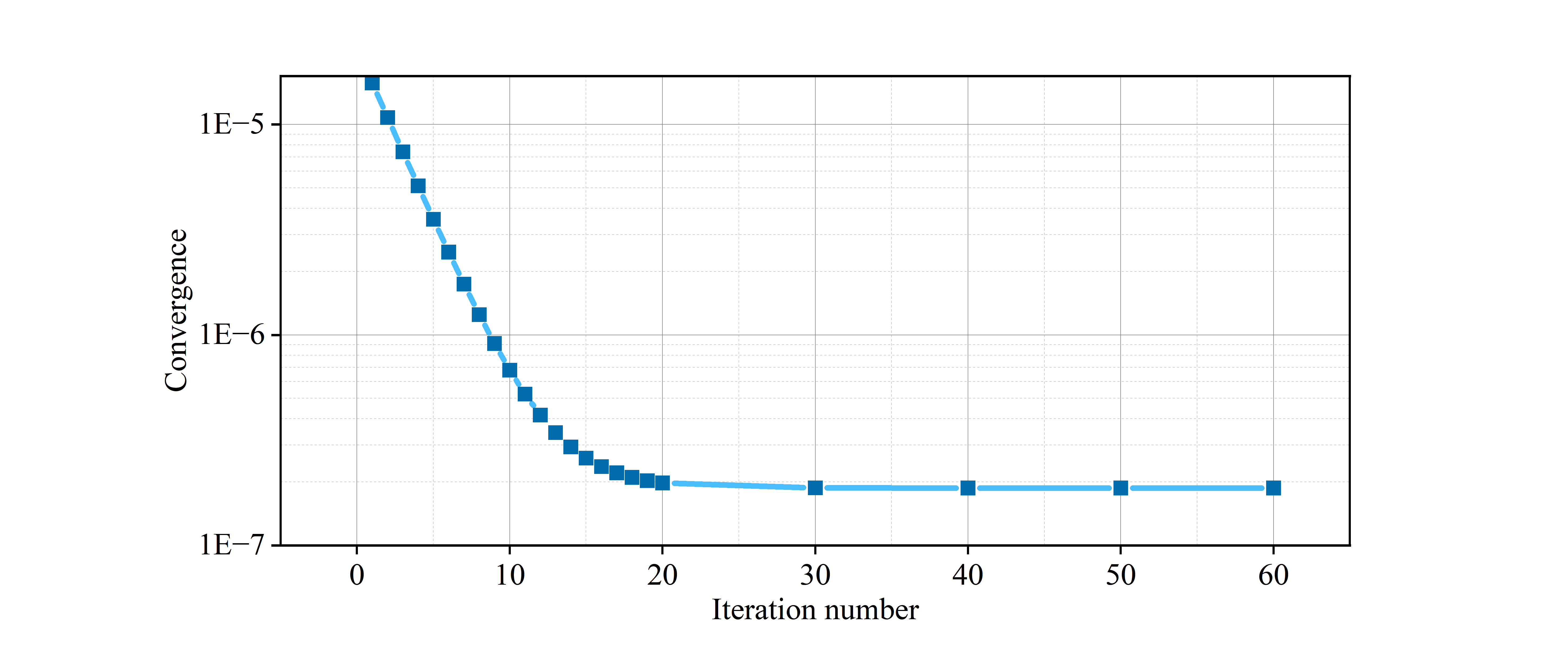}\par
  {\footnotesize (c)\par}
  \caption{Study for parameter sensitivity and algorithm convergence on Houston Case~5.}
  \label{sup:fig:subspace_dimension}
\end{figure}

Influence of dimension $R$ on the proposed FSD-AG\textsuperscript{2}S are discussed in Fig.~\ref{sup:fig:subspace_dimension}. Unsurprisingly, running time gradually rises with larger dimension. The performance is first grown and then down as $R$ increases because more spectrum, noise, and redundancy are preserved in the low-dimensional subspace. Empirically, $R$ is set as $10$ and $12$ for Harvard and Houston, respectively.

As shown in Fig.~\ref{sup:fig:subspace_dimension}(c), the relative squared change
in the coefficient tensor decreased to about $2\times10^{-7}$ by iteration~20
and remained nearly constant through iteration~60.

\onecolumn
\section{Supplementary Experimental Results}

\subsection{Quantitative Results on Simulated Noise}

Denoising results for six simulated noise cases on the Harvard and
Houston datasets are reported in Tables~\ref{sup:tab:harvard_cases_0_5}
and \ref{sup:tab:houston_cases_0_5}, respectively. UIQI and ERGAS are
included alongside the metrics reported in the main paper. All
numerical results are reported to four decimal places so that small
differences between methods can be distinguished.

The best scores on all five metrics were obtained by
FSD-AG\textsuperscript{2}S in all six Harvard cases and in Cases~1--5
on Houston. In Houston Case~0, FSD-AG\textsuperscript{2}S was ranked
first in MPSNR, MSSIM, and SAM and second in UIQI and ERGAS.

\begin{table}[H]
	\centering
	\caption{Quantitative comparison on Cases 0--5 of Harvard. Best and second-best results among denoising methods are shown in bold and underlined, respectively.}
	\label{sup:tab:harvard_cases_0_5}
	\footnotesize
	\setlength{\tabcolsep}{1.5pt}
	\renewcommand{\arraystretch}{1.16}
	\begin{tabular*}{\linewidth}{@{\extracolsep{\fill}}l*{15}{r}@{}}
		\toprule
			Method & \multicolumn{5}{c}{Case 0} & \multicolumn{5}{c}{Case 1} & \multicolumn{5}{c}{Case 2} \\
			\cmidrule(lr){2-6}\cmidrule(lr){7-11}\cmidrule(lr){12-16}
			& MPSNR & MSSIM & UIQI & SAM & ERGAS & MPSNR & MSSIM & UIQI & SAM & ERGAS & MPSNR & MSSIM & UIQI & SAM & ERGAS \\
		\midrule
			Noisy & 16.4780 & 0.1129 & 0.3466 & 50.5531 & 436.9101 & 22.6343 & 0.2408 & 0.5226 & 45.0625 & 321.2893 & 21.9383 & 0.2253 & 0.5125 & 45.3457 & 321.7252 \\
			BM4D & 32.5701 & 0.5805 & 0.7635 & 27.9311 & 46.4083 & 31.2545 & 0.5695 & 0.6750 & 33.4894 & 58.6099 & 30.8596 & 0.5262 & 0.6632 & 28.4483 & 55.7843 \\
			LRTDTV & 30.9451 & 0.5766 & 0.8100 & 8.8235 & 84.7355 & 33.0614 & 0.6737 & 0.8534 & 8.1277 & 63.0370 & 32.9432 & 0.6697 & 0.8536 & 8.2829 & 63.1671 \\
			KBR & 38.3851 & 0.7529 & 0.9328 & 5.3829 & 18.6250 & 37.1064 & 0.6668 & 0.9154 & 7.1384 & 23.3177 & 36.9802 & 0.6627 & 0.9152 & 7.2072 & 22.8232 \\
			NG-Meet & \underline{39.4240} & \underline{0.7939} & \underline{0.9477} & \underline{4.0873} & \underline{15.2729} & 33.0831 & 0.5738 & 0.8217 & 26.9564 & 116.7317 & 33.0536 & 0.5713 & 0.8228 & 26.7752 & 111.6515 \\
			PCC-GLR & 30.5742 & 0.5743 & 0.7532 & 14.6120 & 102.7853 & 31.2478 & 0.5588 & 0.8464 & 11.3352 & 82.8171 & 31.1646 & 0.5575 & 0.8456 & 11.1748 & 82.1527 \\
			QRNN3D & 28.6145 & 0.5087 & 0.5945 & 35.5383 & 155.4102 & 30.3811 & 0.5736 & 0.6606 & 26.8605 & 158.4037 & 30.2669 & 0.5675 & 0.6589 & 26.9487 & 159.2595 \\
			SERT & 38.4484 & 0.7687 & 0.9445 & 4.7041 & 16.9384 & 39.3206 & \underline{0.8195} & \underline{0.9566} & 4.2555 & 14.4843 & \underline{39.0934} & \underline{0.8155} & \underline{0.9554} & \underline{4.3349} & \underline{14.8965} \\
			DDS2M & 32.8777 & 0.5763 & 0.8821 & 11.1646 & 30.6155 & 34.8030 & 0.6188 & 0.8841 & 10.9281 & 39.8544 & 34.6040 & 0.6459 & 0.9294 & 12.3000 & 28.3539 \\
			HIR-DIFF & 32.1153 & 0.6862 & 0.8436 & 7.7872 & 44.5694 & 32.9835 & 0.7350 & 0.8659 & 8.1747 & 61.7970 & 32.9319 & 0.7237 & 0.8649 & 8.1120 & 61.9133 \\
			Flex-DLD & 33.6853 & 0.4463 & 0.7883 & 17.0824 & 31.4794 & 36.2777 & 0.6482 & 0.8359 & 17.4865 & 32.7914 & 36.4899 & 0.6558 & 0.8395 & 17.1273 & 30.6786 \\
			FastHyMix & 38.2722 & 0.7227 & 0.9285 & 4.4041 & 17.6531 & \underline{39.5834} & 0.7862 & 0.9507 & \underline{3.9220} & \underline{12.4990} & 38.7245 & 0.7164 & 0.9340 & 5.4636 & 17.2856 \\
		\midrule
			FSD-AG\textsuperscript{2}S & \textbf{39.6688} & \textbf{0.7994} & \textbf{0.9554} & \textbf{3.9623} & \textbf{12.7597} & \textbf{39.6692} & \textbf{0.8257} & \textbf{0.9686} & \textbf{3.5472} & \textbf{10.9314} & \textbf{39.2109} & \textbf{0.8508} & \textbf{0.9599} & \textbf{3.6958} & \textbf{11.0848} \\
		\midrule
			Method & \multicolumn{5}{c}{Case 3} & \multicolumn{5}{c}{Case 4} & \multicolumn{5}{c}{Case 5} \\
			\cmidrule(lr){2-6}\cmidrule(lr){7-11}\cmidrule(lr){12-16}
			& MPSNR & MSSIM & UIQI & SAM & ERGAS & MPSNR & MSSIM & UIQI & SAM & ERGAS & MPSNR & MSSIM & UIQI & SAM & ERGAS \\
		\midrule
			Noisy & 15.5568 & 0.1413 & 0.3126 & 49.2197 & 551.8385 & 15.4770 & 0.1393 & 0.3086 & 49.4783 & 551.7452 & 15.4489 & 0.1377 & 0.3071 & 49.5748 & 550.9782 \\
			BM4D & 29.2817 & 0.4355 & 0.6971 & 23.9600 & 112.5393 & 31.4523 & 0.5009 & 0.7764 & 13.3937 & 88.4964 & 31.3551 & 0.4454 & 0.6031 & 21.4424 & 74.7865 \\
			LRTDTV & 32.6423 & 0.6577 & 0.8482 & 8.9143 & 64.0517 & 32.5126 & 0.6544 & 0.8478 & 9.0806 & 63.7177 & 32.4639 & 0.6527 & 0.8462 & 9.1151 & 63.5163 \\
			KBR & 33.5400 & 0.6326 & 0.8876 & 6.4850 & 43.8523 & 31.8095 & 0.6020 & 0.8477 & 7.1601 & 45.9129 & 31.8458 & 0.6042 & 0.8478 & 7.1523 & 45.6276 \\
			NG-Meet & 30.3412 & 0.5807 & 0.7913 & 15.7337 & 130.4802 & 30.2884 & 0.5806 & 0.7901 & 15.5957 & 129.4199 & 30.3122 & 0.5814 & 0.7905 & 15.5316 & 128.7981 \\
			PCC-GLR & 30.9991 & 0.5565 & 0.8427 & 11.0834 & 81.1253 & 30.7655 & 0.5541 & 0.8423 & 10.9335 & 79.8662 & 30.7492 & 0.5539 & 0.8422 & 10.9341 & 79.6603 \\
			QRNN3D & 28.1332 & 0.4795 & 0.5824 & 38.3414 & 120.0270 & 27.9868 & 0.4756 & 0.5757 & 38.6893 & 120.2997 & 27.9669 & 0.4745 & 0.5744 & 38.7563 & 120.4480 \\
			SERT & \underline{37.5762} & \underline{0.7714} & \underline{0.9371} & \underline{5.1964} & \underline{26.0470} & \underline{37.4546} & \underline{0.7700} & \underline{0.9357} & \underline{5.2782} & \underline{27.1235} & \underline{37.4872} & 0.7094 & \underline{0.9358} & \underline{5.2846} & \underline{26.9813} \\
			DDS2M & 30.0954 & 0.4945 & 0.8090 & 12.5521 & 86.7633 & 29.8443 & 0.4784 & 0.7979 & 12.5760 & 83.7190 & 29.8666 & 0.4739 & 0.7991 & 12.6478 & 82.4193 \\
			HIR-DIFF & 30.4101 & 0.6172 & 0.7992 & 11.2239 & 76.0312 & 30.2187 & 0.6078 & 0.7900 & 11.5958 & 83.0068 & 30.2038 & 0.6081 & 0.7896 & 11.5348 & 82.2750 \\
			Flex-DLD & 35.2099 & 0.6471 & 0.8268 & 18.0528 & 35.3879 & 35.8021 & 0.6733 & 0.8413 & 17.2266 & 31.8502 & 34.6449 & 0.5619 & 0.8408 & 16.9624 & 31.0677 \\
			FastHyMix & 37.3694 & 0.7448 & 0.9265 & 7.5850 & 28.7804 & 36.4991 & 0.7240 & 0.9110 & 7.8704 & 30.1069 & 36.4761 & \underline{0.7245} & 0.9109 & 7.8789 & 29.6741 \\
		\midrule
			FSD-AG\textsuperscript{2}S & \textbf{38.1041} & \textbf{0.7983} & \textbf{0.9412} & \textbf{4.0516} & \textbf{23.1768} & \textbf{37.9555} & \textbf{0.7876} & \textbf{0.9358} & \textbf{4.6445} & \textbf{19.9542} & \textbf{37.6611} & \textbf{0.7352} & \textbf{0.9428} & \textbf{5.1865} & \textbf{20.0061} \\
		\bottomrule
	\end{tabular*}
\end{table}

\newpage
\begin{table}[H]
	\centering
	\caption{Quantitative comparison on Cases 0--5 of Houston. Best and second-best results among denoising methods are shown in bold and underlined, respectively.}
	\label{sup:tab:houston_cases_0_5}
	\footnotesize
	\setlength{\tabcolsep}{1.5pt}
	\renewcommand{\arraystretch}{1.16}
	\begin{tabular*}{\linewidth}{@{\extracolsep{\fill}}l*{15}{r}@{}}
		\toprule
			Method & \multicolumn{5}{c}{Case 0} & \multicolumn{5}{c}{Case 1} & \multicolumn{5}{c}{Case 2} \\
			\cmidrule(lr){2-6}\cmidrule(lr){7-11}\cmidrule(lr){12-16}
			& MPSNR & MSSIM & UIQI & SAM & ERGAS & MPSNR & MSSIM & UIQI & SAM & ERGAS & MPSNR & MSSIM & UIQI & SAM & ERGAS \\
		\midrule
			Noisy & 16.4790 & 0.2468 & 0.4183 & 38.0450 & 190.9219 & 22.8290 & 0.4309 & 0.6164 & 31.3988 & 142.6932 & 22.1271 & 0.4168 & 0.6064 & 31.6968 & 143.0625 \\
			BM4D & 30.6441 & 0.7368 & 0.9063 & 6.6822 & 26.9802 & 31.2779 & 0.7532 & 0.9060 & 8.3763 & 40.6125 & 30.7246 & 0.7308 & 0.8980 & 8.9987 & 41.9670 \\
			LRTDTV & 27.9819 & 0.6871 & 0.8451 & 6.8796 & 68.2842 & 27.7288 & 0.7945 & 0.8322 & 7.2527 & 62.9406 & 27.5764 & 0.7916 & 0.8280 & 7.3263 & 65.3021 \\
			KBR & 32.7482 & 0.8341 & 0.9443 & 3.8242 & 14.7033 & 33.0043 & 0.8321 & 0.9426 & \underline{4.8250} & 17.8890 & \underline{32.9108} & 0.8317 & \underline{0.9422} & \underline{4.8618} & 17.5765 \\
			NG-Meet & 34.3964 & \underline{0.8856} & \textbf{0.9651} & \underline{3.3906} & \textbf{12.0250} & 31.8024 & 0.7761 & 0.9030 & 13.7972 & 49.4482 & 31.7902 & 0.7769 & 0.9052 & 13.5894 & 48.3906 \\
			PCC-GLR & 27.9703 & 0.7160 & 0.8739 & 8.5296 & 104.5037 & 30.9234 & 0.8532 & 0.9127 & 7.2346 & 104.8986 & 30.8734 & 0.8519 & 0.9122 & 7.2766 & 104.5563 \\
			QRNN3D & 27.3356 & 0.6203 & 0.8568 & 12.0167 & 49.1642 & 29.0221 & 0.6838 & 0.8918 & 9.7540 & 39.9747 & 28.9116 & 0.6805 & 0.8899 & 9.8984 & 40.2147 \\
			SERT & 30.5956 & 0.6961 & 0.9114 & 6.1467 & 27.4187 & 31.5698 & 0.7534 & 0.9268 & 5.4598 & 24.3054 & 31.5107 & 0.7502 & 0.9260 & 5.5000 & 24.3815 \\
			DDS2M & 30.9987 & 0.7670 & 0.9244 & 6.4781 & 19.6358 & 32.2061 & 0.8008 & 0.9282 & 8.6605 & 25.6982 & 32.1352 & 0.7978 & 0.9253 & 9.1674 & 27.9478 \\
			HIR-DIFF & 31.2115 & 0.8296 & 0.9255 & 5.6790 & 58.1567 & 32.8459 & \underline{0.8692} & 0.9426 & 6.0884 & 42.6824 & 32.7689 & \underline{0.8677} & 0.9420 & 6.1134 & 42.7131 \\
			Flex-DLD & 27.5711 & 0.6164 & 0.8476 & 15.6829 & 28.8813 & 31.6359 & 0.7436 & 0.8750 & 15.1372 & 31.2115 & 31.3892 & 0.7394 & 0.8731 & 14.9968 & 31.4971 \\
			FastHyMix & \underline{34.5231} & 0.8755 & 0.9591 & 3.6615 & 14.0155 & \underline{33.1584} & 0.8562 & \underline{0.9429} & 5.3968 & \underline{14.9393} & 32.7533 & 0.8197 & 0.9403 & 5.5130 & \underline{14.7384} \\
		\midrule
			FSD-AG\textsuperscript{2}S & \textbf{35.7792} & \textbf{0.8933} & \underline{0.9634} & \textbf{3.0779} & \underline{13.9720} & \textbf{35.9576} & \textbf{0.9063} & \textbf{0.9690} & \textbf{3.1053} & \textbf{11.7451} & \textbf{35.7557} & \textbf{0.9034} & \textbf{0.9694} & \textbf{3.2764} & \textbf{11.4261} \\
		\midrule
			Method & \multicolumn{5}{c}{Case 3} & \multicolumn{5}{c}{Case 4} & \multicolumn{5}{c}{Case 5} \\
			\cmidrule(lr){2-6}\cmidrule(lr){7-11}\cmidrule(lr){12-16}
			& MPSNR & MSSIM & UIQI & SAM & ERGAS & MPSNR & MSSIM & UIQI & SAM & ERGAS & MPSNR & MSSIM & UIQI & SAM & ERGAS \\
		\midrule
			Noisy & 21.3890 & 0.3972 & 0.5668 & 33.4375 & 146.9184 & 21.3205 & 0.3938 & 0.5616 & 33.8771 & 147.0499 & 20.5902 & 0.3878 & 0.5582 & 34.0146 & 146.9947 \\
			BM4D & 29.1540 & 0.6795 & 0.8538 & 12.8122 & 47.1804 & 28.8514 & 0.6418 & 0.6694 & 13.7237 & 48.1222 & 28.7807 & 0.6683 & 0.8406 & 13.8040 & 48.1071 \\
			LRTDTV & 27.6308 & 0.7898 & 0.8315 & 7.3062 & 62.7573 & 27.4894 & 0.7861 & 0.8297 & 7.5389 & 72.3638 & 27.4525 & 0.7847 & 0.8286 & 7.5873 & 72.6816 \\
			KBR & 32.1558 & 0.8095 & \underline{0.9349} & 5.5272 & 17.6915 & 31.6451 & 0.7953 & 0.9253 & 5.9404 & 19.0854 & 31.6302 & 0.7952 & 0.9252 & 5.9251 & 18.9997 \\
			NG-Meet & 31.3998 & 0.7702 & 0.9045 & 13.0988 & 39.5917 & 31.4022 & 0.7696 & 0.9041 & 12.9826 & 38.7529 & 31.3717 & 0.7691 & 0.9041 & 12.9615 & 38.4478 \\
			PCC-GLR & 30.8223 & 0.8503 & 0.9118 & 7.2856 & 104.3594 & 30.6358 & 0.8494 & 0.9109 & 7.3440 & 102.9903 & 30.6065 & \underline{0.8492} & 0.9107 & 7.3636 & 102.9994 \\
			QRNN3D & 28.6122 & 0.6653 & 0.8826 & 10.2661 & 40.4477 & 28.4369 & 0.6602 & 0.8790 & 10.4158 & 40.6290 & 28.3832 & 0.6587 & 0.8781 & 10.4582 & 40.6614 \\
			SERT & 30.8932 & 0.7278 & 0.9189 & 5.7910 & 25.7919 & 30.9595 & 0.7252 & 0.9175 & \underline{5.8213} & 25.6594 & 30.9699 & 0.7246 & 0.9171 & \underline{5.8387} & 25.6256 \\
			DDS2M & 31.4719 & 0.7810 & 0.9189 & 10.4628 & 23.4990 & 31.3707 & 0.7762 & 0.9174 & 10.6918 & 22.4692 & 31.2995 & 0.7737 & 0.9146 & 10.8752 & 23.5046 \\
			HIR-DIFF & 31.8111 & \underline{0.8521} & 0.9342 & 6.8615 & 43.5351 & 31.8576 & \underline{0.8497} & \underline{0.9328} & 6.6931 & 43.3949 & 31.8513 & 0.8485 & \underline{0.9325} & 6.6697 & 43.2172 \\
			Flex-DLD & 31.1801 & 0.7321 & 0.8692 & 15.5766 & 31.9413 & 31.2091 & 0.7330 & 0.8730 & 15.4600 & 29.9071 & 31.4518 & 0.7404 & 0.8769 & 15.5669 & 29.8892 \\
			FastHyMix & \underline{32.8585} & 0.8076 & 0.9294 & \underline{5.2589} & \underline{15.0117} & \underline{32.8661} & 0.8335 & 0.9130 & 8.6910 & \underline{15.7768} & \underline{32.7379} & 0.8324 & 0.9236 & 8.6660 & \underline{15.9025} \\
		\midrule
			FSD-AG\textsuperscript{2}S & \textbf{35.2205} & \textbf{0.8871} & \textbf{0.9632} & \textbf{4.1458} & \textbf{13.0179} & \textbf{34.8612} & \textbf{0.8784} & \textbf{0.9581} & \textbf{4.5736} & \textbf{12.9453} & \textbf{35.3100} & \textbf{0.8763} & \textbf{0.9603} & \textbf{4.6097} & \textbf{14.6152} \\
		\bottomrule
	\end{tabular*}
\end{table}

\subsection{Running Time Comparison}

Running times (in seconds) for the iterative denoising methods are
reported in Table~\ref{sup:tab:runtime_comparison} for all six simulated
noise cases on Harvard and Houston. The shortest running time in each
case was recorded for FSD-AG\textsuperscript{2}S, with times of
2.45--2.62~s on Harvard and 1.65--1.72~s on Houston. Compared with
HIR-DIFF, which was ranked second in every case, the running time was
reduced by 28.6--33.2\% on Harvard and 42.3--44.5\% on Houston.

\begin{table}[H]
	\centering
	\caption{Running time (s) of iterative denoising methods on Cases~0--5 of Harvard and Houston. The lowest and second-lowest values in each column are shown in bold and underlined, respectively.}
	\label{sup:tab:runtime_comparison}
	\footnotesize
	\setlength{\tabcolsep}{1.5pt}
	\renewcommand{\arraystretch}{1.16}
	\begin{tabular*}{\linewidth}{@{\extracolsep{\fill}}l*{12}{r}@{}}
		\toprule
			Method & \multicolumn{2}{c}{Case~0} & \multicolumn{2}{c}{Case~1} & \multicolumn{2}{c}{Case~2} & \multicolumn{2}{c}{Case~3} & \multicolumn{2}{c}{Case~4} & \multicolumn{2}{c}{Case~5} \\
			\cmidrule(lr){2-13}
			& Harvard & Houston & Harvard & Houston & Harvard & Houston & Harvard & Houston & Harvard & Houston & Harvard & Houston \\
		\midrule
			LRTDTV & 20.96 & 7.24 & 21.24 & 7.34 & 21.07 & 7.31 & 21.07 & 7.27 & 21.06 & 7.27 & 21.46 & 7.29 \\
			KBR & 167.15 & 53.38 & 65.48 & 29.09 & 65.03 & 29.20 & 166.68 & 29.23 & 166.29 & 29.24 & 166.04 & 29.56 \\
			NG-Meet & 43.87 & 15.30 & 44.78 & 16.01 & 44.76 & 15.86 & 44.18 & 15.68 & 44.38 & 15.56 & 44.33 & 15.59 \\
			PCC-GLR & 24.88 & 5.58 & 24.61 & 5.57 & 24.87 & 5.45 & 24.48 & 5.46 & 24.27 & 5.51 & 23.25 & 5.33 \\
			DDS2M & 2969.82 & 2867.73 & 2944.05 & 2807.96 & 3107.02 & 3000.09 & 3101.02 & 2699.96 & 3943.32 & 2971.11 & 3567.81 & 2890.40 \\
			HIR-DIFF & \underline{3.67} & \underline{2.98} & \underline{3.67} & \underline{2.98} & \underline{3.67} & \underline{2.97} & \underline{3.68} & \underline{2.97} & \underline{3.67} & \underline{2.97} & \underline{3.67} & \underline{2.99} \\
			Flex-DLD & 899.98 & 820.25 & 1161.68 & 755.46 & 1198.83 & 795.01 & 1185.55 & 811.86 & 1185.65 & 802.29 & 1204.49 & 865.86 \\
			FSD-AG\textsuperscript{2}S & \textbf{2.62} & \textbf{1.72} & \textbf{2.47} & \textbf{1.67} & \textbf{2.45} & \textbf{1.65} & \textbf{2.49} & \textbf{1.66} & \textbf{2.48} & \textbf{1.67} & \textbf{2.46} & \textbf{1.66} \\
		\bottomrule
	\end{tabular*}
\end{table}